\documentclass[11pt,a4paper]{article}

\usepackage[T1]{fontenc}
\usepackage[utf8]{inputenc}
\usepackage{lmodern}
\usepackage[a4paper,margin=3cm]{geometry}
\usepackage{microtype}
\usepackage{graphicx}
\usepackage{cancel}

\usepackage[round]{natbib}
\usepackage{booktabs}
\usepackage{amsmath,amsthm}
\usepackage{thm-restate}
\usepackage{amssymb}
\usepackage{subcaption} 
\usepackage{comment}

\usepackage{dsfont}
\usepackage{adjustbox}
\usepackage{pifont} 
\usepackage{needspace}
\newcommand{\cmark}{\ding{51}}\newcommand{\xmark}{\ding{55}}
\theoremstyle{definition}
\newtheorem{definition}{Definition}
\theoremstyle{plain}

\theoremstyle{remark}
\newtheorem{remark}{Remark} 
\usepackage{algorithm}
\usepackage{algorithmic}

\usepackage{xcolor}
\definecolor{cbblue}{HTML}{0072B2} %
\definecolor{cbpurple}{HTML}{CC79A7}
\usepackage{tikz}
\usetikzlibrary{positioning}
\usepackage{bm}
\usepackage{ifthen} 
\usepackage{csvsimple,siunitx,pifont}
\usepackage[most]{tcolorbox}
\newtcolorbox{myboxsmall}[1]{colback=lightgray!30,colframe=darkgray}
\newcommand{\Indep}{\mathop{\perp\!\!\!\perp}\nolimits}

\usepackage[hidelinks]{hyperref}
\usepackage{parskip}

\title{%
  Causal Fairness under Distribution Shifts:\\
  Invariance Classes%
}

\author{%
  Alexander Kichutkin\textsuperscript{1,2}
  \qquad
  Alexander Marx\textsuperscript{1,2}\\[0.6em]
  {\small \textsuperscript{1} Department of Statistics, TU Dortmund University, Dortmund, Germany}\\[0.2em]
  {\small \textsuperscript{2} Research Center for Trustworthy AI, University Alliance Ruhr, Germany}
}

\date{December 2026}

\usepackage{titling}
\begin{document}

\maketitle

\begin{abstract}
Fairness guarantees in machine learning are typically established in a fixed data-generating environment. Yet models are deployed across organizations, regions and time with possibly changing data-generating mechanisms. We ask when a predictor that is causally fair in a source environment remains fair under distribution shift. In the standard fairness model, we formalize the absence of disparate treatment and disparate impact, under business necessity considerations, as vanishing direct and indirect causal effects of a sensitive attribute on the prediction. We show that every admissible linear predictor either discards the mediator or removes the average effect of the sensitive attribute on it, and introduce causal invariance classes to characterize which shifts preserve admissibility. The former remain admissible under every shift, the latter exactly when this average effect is preserved, failing linearly otherwise. Since this average depends on the composition of the population, a change in composition alone can break fairness. Relaxing exact admissibility to a tolerance, we derive an invariance-accuracy frontier connecting the two forms, with the exact price of full invariance and a computable invariance radius. Experiments support these claims.
\end{abstract}

\section{Introduction}
Machine learning systems have moved from low-stakes recommendation to consequential decisions in credit, hiring, and healthcare. With that, the fairness of their predictions has become a central issue. Because these systems are often trained on data that reflect historical and societal inequalities, they can reproduce or amplify discriminatory patterns \citep{hurley2016credit,dastin2022amazon,angwin2022machine}.

These concerns have motivated a substantial body of work that operationalizes algorithmic fairness through formal criteria, drawing on normative principles \citep{mittelstadt2016ethics} and legal doctrines \citep{barocas_big_2016,wachter2021fairness}. Many approaches constrain observable relationships between sensitive attributes, predictions, and outcomes. Such criteria can control aggregate disparities \citep{dwork_fairness_2012,zemel2013learning,NIPS2016_6a9659fe,zafar2017fairness,agarwal2018reductions}, but they do not by themselves identify the causal mechanisms that generate them. In particular, an observed association between a sensitive attribute $X$ and a prediction $\hat{Y}$ does not reveal whether $X$ affects $\hat{Y}$ directly, through a mediator, or through confounding variables. Causal approaches address this limitation by modeling the data-generating process and reasoning about the causal pathways through which $X$ influences $\hat{Y}$ \citep{kusner_counterfactual_2017,zhang2018fairness,plecko_causal_2024}.

The legal doctrines of \emph{disparate treatment} and \emph{disparate impact} provide a useful motivation for this path-specific perspective \citep{barocas_big_2016}. Following \citet{plecko_causal_2024}, we operationalize disparate treatment as a direct causal effect of $X$ on $\hat{Y}$, and disparate impact as disparities transmitted along indirect and spurious paths. Which of these are prohibited is a business necessity (BN) consideration. We prohibit the indirect path through descendants of $X$ and permit the spurious association between $X$ and $\hat{Y}$. Causal methods consequently aim to construct predictors for which specified path-specific discrimination vanishes \citep{kilbertus2017avoiding,nabi2018fair,chiappa2019path,plecko2025fairness}. These guarantees, however, are generally established in a \emph{fixed} data-generating environment, where a predictor is fair relative to the mechanisms under which it was trained.

This assumption is unrealistic in practice. A salary model trained in one labor market may be deployed in another, or a policy change may alter how sex affects access to educational qualifications. More generally, models may be reused across organizations, regions, or time periods in which the causal mechanisms generating the data differ. Such mechanism shifts need not merely change predictive accuracy. They may also alter the causal pathways through which a sensitive attribute affects a fixed predictor.

A substantial body of the literature studies invariant \emph{predictive performance} under distribution shift \citep{peters2016causal,arjovsky2019invariant,rojas2018invariant,subbaswamy2019preventing}. Related work also examines the transferability of \emph{statistical} fairness criteria across environments \citep{singh2021fairness,schrouff2022diagnosing,giguere2022fairness}. Yet it remains unclear under which mechanism shifts a \emph{causal} fairness guarantee, defined through path-specific effects, transfers from a source environment to a target environment. Building on the causal fairness analysis (CFA) framework \citep{plecko_causal_2024}, we extend the study of path-specific causal fairness to distribution shifts. Analogous to transportability, which asks when causal relations identified in one domain carry over to another~\citep{pearl_transportability_2011,bareinboim_transportability_2012},~we~ask:
\begin{quote}
~\emph{If~a predictor is causally fair in a source environment, under which mechanism shifts does it remain fair in a target~environment?}
\end{quote}
We answer this question for linear predictors in the standard fairness model (SFM), formalizing fairness as \emph{admissibility}, which is the removal of the direct and indirect $x$-specific effects of $X$ on $\hat{Y}.
$%
Our contributions are as follows.
\begin{enumerate}
    \item Since answering the question requires knowledge of the full space of admissible predictors, we characterize all admissible linear predictors in the SFM
    (Theorem~\ref{thm:characterization}). Up to affine reparameterization, they either discard the mediator (\emph{s-FTU}) or remove the average effect of $X$ on it (\emph{residualization}). Representative causal methods, including a causal penalty method in its strong-penalty limit, instantiate one of these two forms, while purely statistical methods generally do not.
    \item We introduce causal invariance classes (Theorem~\ref{thm:fic}) to specify admissibility-preserving shifts. Of the admissible predictors, s-FTU remains admissible under every mechanism shift, while residualization does so exactly when the average effect of $X$ on the mediator is preserved, failing linearly otherwise. Since this average depends on the composition of the sensitive group, a change in composition alone can break fairness.
    \item Relaxing exact admissibility to a tolerance, we derive the invariance-accuracy frontier between the two forms, with the exact price of full invariance and a computable invariance radius (Proposition~\ref{prop:frontier}, Corollary~\ref{cor:radius}).
\end{enumerate}

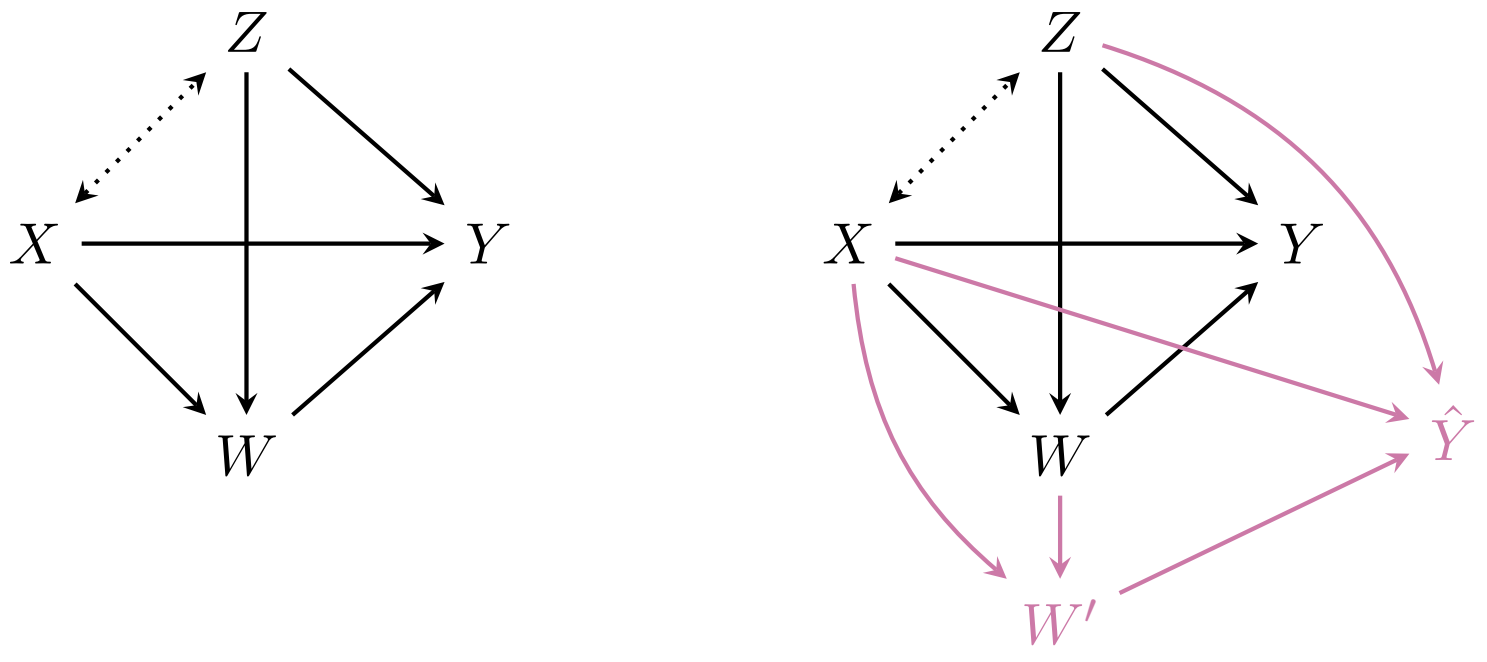
\begin{figure}[t]
    \centering
    \begin{tikzpicture}[
        baseline=(X.base),
        >=stealth,
        scale=1.0,
        transform shape,
        every node/.style={minimum size=3mm},
    ]
    \node (X) at (0,0) {$X$};
    \node (W) at (1.4,-1.4) {$W$};
    \node (Z) at (1.4,1.4) {$Z$};
    \node (Y) at (3.0,0) {$Y$};
    \draw[->,thick] (X) -- (W);
    \draw[->,thick] (W) -- (Y);
    \draw[<->,dotted,thick] (X) -- (Z);
    \draw[->,thick] (Z) -- (Y);
    \draw[->,thick] (X) -- (Y);
    \draw[->,thick] (Z) -- (W);
    \path (0,-2.5); %
    \end{tikzpicture}
    \hspace{4em}
    \begin{tikzpicture}[
        baseline=(X.base),
        >=stealth,
        scale=1.0,
        transform shape,
        every node/.style={minimum size=3mm},
        scm/.style={->, thick},
        pred/.style={->, thick, draw=cbpurple},
        predtext/.style={text=cbpurple}
    ]
    \node (X) at (0,0) {$X$};
    \node (Z) at (1.4,1.4) {$Z$};
    \node (W) at (1.4,-1.4) {$W$};
    \node (Y) at (3.0,0) {$Y$};
    \node[predtext] (Wp) at (1.4,-2.5) {$W'$};
    \node[predtext] (Yhat) at (4.0,-1.25) {$\hat{Y}$};
    \draw[scm] (X) -- (W);
    \draw[scm] (X) -- (Y);
    \draw[scm] (Z) -- (W);
    \draw[scm] (Z) -- (Y);
    \draw[scm] (W) -- (Y);
    \draw[<->, dotted, thick] (X) -- (Z);
    \draw[pred] (W) -- (Wp);
    \draw[pred] (X) to[bend right=22] (Wp);
    \draw[pred] (Wp) -- (Yhat);
    \draw[pred] (X) -- (Yhat);
    \draw[pred] (Z) to[bend left=28] (Yhat);
    \end{tikzpicture}
    \caption{Left: $\mathcal{G}_{\textit{SFM}}$. Right: Augmented SFM with the Predictor in Purple.}
    \label{fig:sfm_both}
\end{figure}
All proofs and derivations are deferred to the appendix. Experiments on synthetic and census data support these claims empirically.

\section{Preliminaries}
\paragraph{Causal Inference}
We represent data-generating processes using structural causal models (SCMs). An SCM is a 4-tuple $\mathcal{M}=\langle V, U, F, P(U)\rangle$ where $V$ is a set of endogenous variables, $U$ a set of exogenous variables with joint distribution $P(U)$, and $F=\{f_i\}$ is a set of structural functions. Each endogenous variable is assigned a value according to $V_i := f_i(pa(V_i), U_i)$, where $pa(V_i)\subseteq V\setminus\{V_i\}$ \citep{pearl_causality_2009,peters2017elements} denotes the parents of $V_i$. 

Interventions are expressed using submodel notation \citep{pearl_causality_2009}. For a subset of endogenous variables $X\subseteq V$ and a corresponding realization $x$, the submodel $\mathcal{M}_x$ replaces the structural mechanism for $X$ with the constant assignment $X:=x$, leaving all other mechanisms unchanged. This corresponds to the intervention $do(X=x)$.

The variable $Y_x$ denotes the potential outcome of $Y$ in $\mathcal{M}_x$. For instance, for binary treatment $X\in\{x_0,x_1\}$, the average treatment effect is $\mathbb{E}\big[Y_{x_1}\big]-\mathbb{E}\big[Y_{x_0}\big]$, the difference in expected outcomes under the two interventions. Nested counterfactuals such as $Y_{x_1,W_{x_0}}$ denote the outcome when $X$ is set to $x_1$ and $W$ is set to the value it would attain under $X:=x_0$. Conditioning on the observed value of $X$ restricts such quantities to a group, e.g., $\mathbb{E}\big[Y_{x_1,W_{x_0}}\mid X=x_0\big]$ is the expected nested counterfactual among units observed with $X=x_0$.

\paragraph{Causal Fairness}
We build on the CFA framework and assume
that the data-generating process follows its SFM, represented by the causal diagram
$\mathcal{G}_{\textit{SFM}}$ over $V=\{X,Z,W,Y\}$
(Figure~\ref{fig:sfm_both}) \citep{plecko_causal_2024}, where:
\begin{itemize}
    \item $X$ is the sensitive attribute (e.g., sex).
    \item $Z$ is a confounder not causally influenced by $X$
    (e.g., age).
    \item $W$ is a mediator possibly influenced by $X$
    (e.g., education).
    \item $Y$ is the outcome (e.g., salary).
\end{itemize}
\begin{figure*}[t]
\centering
\hspace*{6.5mm}%
\begin{subfigure}[b]{0.47\textwidth}
\centering
\begin{tikzpicture}[>=stealth, scale=0.62, transform shape, every node/.style={minimum size=3mm}]
\node (X0) at (-1.1,0) {$X{=}x_0$};
\node (X)  at (0.4,0)  {$X{=}x_1$};
\node (Z) at (1.6,1.4) {$Z$};
\node (W) at (1.6,-1.4) {$W$};
\node (Y) at (3.0,0) {$Y$};
\draw[->,thick] (X0) -- (W);
\draw[->,thick,blue] (X) -- (Y);
\draw[<->,dotted,thick] (X0) -- (Z);
\draw[->,thick] (Z) -- (Y);
\draw[->,thick] (Z) -- (W);
\draw[->,thick] (W) -- (Y);
\node at (1.6,-2.3) {$\mathbb{E}[Y_{x_1,W_{x_0}}\mid x_0]$};
\node at (3.75,0) {$-$};
\begin{scope}[xshift=5.3cm]
\node (X2) at (-0.4,0) {$X{=}x_0$};
\node (Z2) at (1.6,1.4) {$Z$};
\node (W2) at (1.6,-1.4) {$W$};
\node (Y2) at (3.0,0) {$Y$};
\draw[->,thick] (X2) -- (W2);
\draw[->,thick,red] (X2) -- (Y2);
\draw[<->,dotted,thick] (X2) -- (Z2);
\draw[->,thick] (Z2) -- (Y2);
\draw[->,thick] (Z2) -- (W2);
\draw[->,thick] (W2) -- (Y2);
\node at (1.6,-2.3) {$\mathbb{E}[Y_{x_0}\mid x_0]$};
\end{scope}
\end{tikzpicture}
\caption{$x\textit{-DE}_{x_0,x_1}(y \mid x_0)$}
\end{subfigure}
\hfill
\begin{tikzpicture}\draw[dashed, gray] (0,0) -- (0,3.2);\end{tikzpicture}
\hfill
\begin{subfigure}[b]{0.47\textwidth}
\centering
\begin{tikzpicture}[>=stealth, scale=0.62, transform shape, every node/.style={minimum size=3mm}]
\node (X0) at (-1.1,0) {$X{=}x_0$};
\node (X)  at (0.4,0)  {$X{=}x_1$};
\node (Z)  at (1.6,1.4) {$Z$};
\node (W)  at (1.6,-1.4) {$W$};
\node (Y)  at (3.0,0) {$Y$};
\draw[->,thick,blue] (X0) -- (W);
\draw[->,thick] (X) -- (Y);
\draw[<->,dotted,thick] (X0) -- (Z);
\draw[->,thick] (Z) -- (Y);
\draw[->,thick] (Z) -- (W);
\draw[->,thick,blue] (W) -- (Y);
\node at (1.6,-2.3) {$\mathbb{E}[Y_{x_1,W_{x_0}}\mid x_0]$};
\node at (3.75,0) {$-$};
\begin{scope}[xshift=5.9cm]
\node (X0b) at (-1.1,0) {$X{=}x_0$};
\node (X2)  at (0.4,0)  {$X{=}x_1$};
\node (Z2)  at (1.6,1.4) {$Z$};
\node (W2)  at (1.6,-1.4) {$W$};
\node (Y2)  at (3.0,0) {$Y$};
\draw[->,thick,red] (X2) -- (W2);
\draw[->,thick] (X2) -- (Y2);
\draw[<->,dotted,thick] (X0b) -- (Z2);
\draw[->,thick] (Z2) -- (Y2);
\draw[->,thick] (Z2) -- (W2);
\draw[->,thick,red] (W2) -- (Y2);
\node at (1.6,-2.3) {$\mathbb{E}[Y_{x_1}\mid x_0]$};
\end{scope}
\end{tikzpicture}
\caption{$x\textit{-IE}_{x_1,x_0}(y \mid x_0)$}
\end{subfigure}

\vspace{1em}
\begin{subfigure}[b]{0.47\textwidth}
\centering
\begin{tikzpicture}[>=stealth, scale=0.62, transform shape, every node/.style={minimum size=3mm}]
\node (X0) at (-1.1,0) {$X{=}x_0$};
\node (X)  at (0.4,0)  {$X{=}x_1$};
\node (Z)  at (1.6,1.4) {$Z$};
\node (W)  at (1.6,-1.4) {$W$};
\node (Y)  at (3.0,0) {$Y$};
\draw[->,thick] (X) -- (W);
\draw[->,thick] (X) -- (Y);
\draw[<->,dotted,thick,blue] (X0) -- (Z);
\draw[->,thick] (Z) -- (Y);
\draw[->,thick] (Z) -- (W);
\draw[->,thick] (W) -- (Y);
\node at (1.6,-2.3) {$\mathbb{E}[Y_{x_1}\mid x_0]$};
\node at (3.75,0) {$-$};
\begin{scope}[xshift=5.3cm]
\node (X2) at (-0.4,0) {$X{=}x_1$};
\node (Z2) at (1.6,1.4) {$Z$};
\node (W2) at (1.6,-1.4) {$W$};
\node (Y2) at (3.0,0) {$Y$};
\draw[->,thick] (X2) -- (W2);
\draw[->,thick] (X2) -- (Y2);
\draw[<->,dotted,thick,red] (X2) -- (Z2);
\draw[->,thick] (Z2) -- (Y2);
\draw[->,thick] (Z2) -- (W2);
\draw[->,thick] (W2) -- (Y2);
\node at (1.6,-2.3) {$\mathbb{E}[Y_{x_1}\mid x_1]$};
\end{scope}
\end{tikzpicture}
\caption{$x\textit{-SE}_{x_1,x_0}(y)$}
\end{subfigure}
\caption{Visualizations of the $x$-Specific Effects wrt.\ $\mathcal{G}_{SFM}$ and Binary $X$.}
\label{fig:xspecific}
\end{figure*}
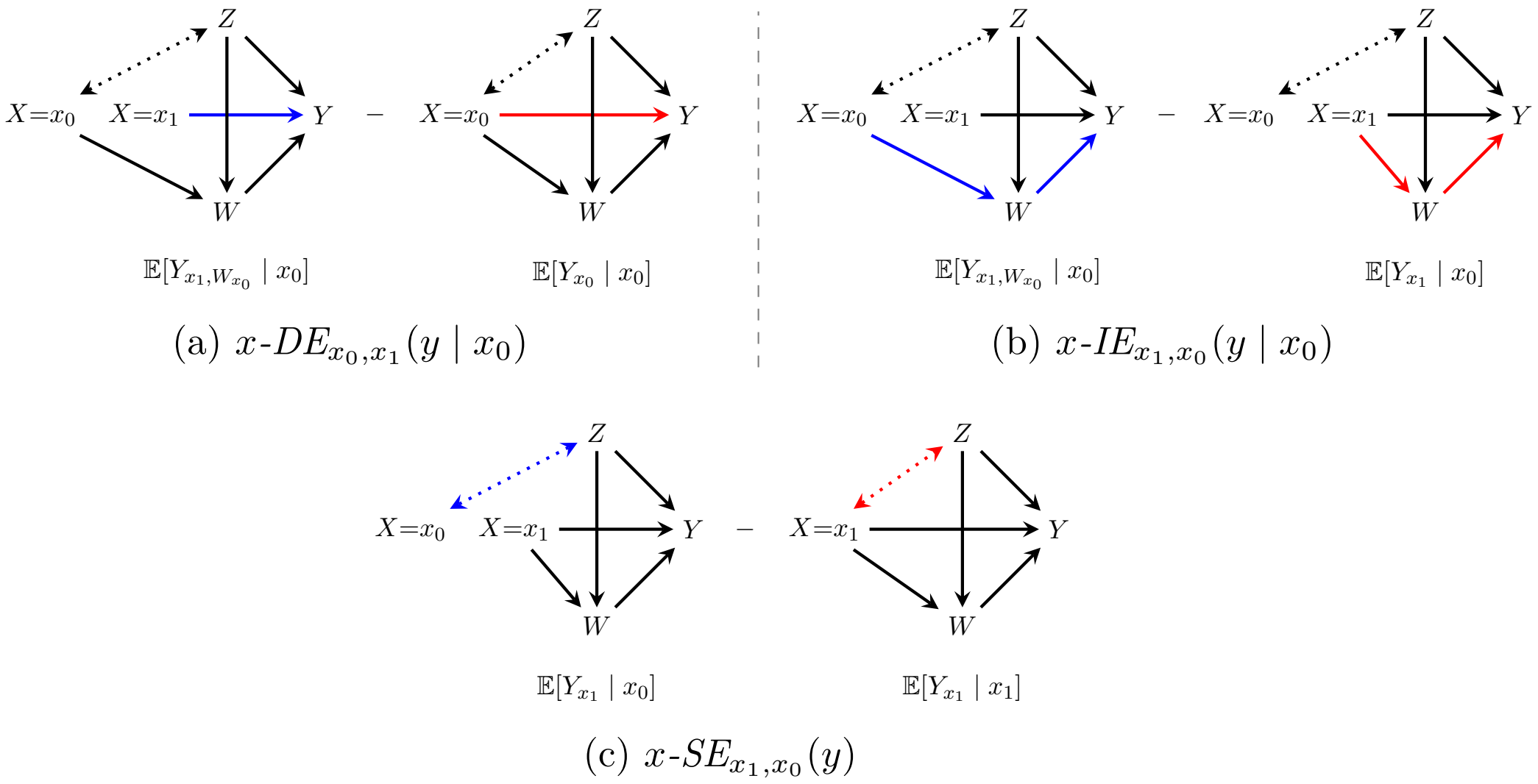
While the SFM allows multivariate $W$ and $Z$, we take all four variables to be univariate. The SFM decomposes the influence of $X$ on $Y$ into three paths: 
\begin{itemize}    
    \item The direct path $X \rightarrow Y$, 
    \item The indirect path $X \rightarrow W \rightarrow Y$, 
    \item The spurious path $X \leftarrow \cdots \rightarrow Z \rightarrow \cdots \rightarrow Y$. 
\end{itemize}     
The aggregate influence along all paths can be quantified by the total variation (TV) measure \citep{zhang2018fairness}, which is equivalent to the demographic parity violation. For a binary sensitive attribute $X\in\{x_0,x_1\}$ and a continuous outcome $Y$, we write it as:  
\begin{equation*}
    \textit{TV}_{x_0,x_1}(y) = \mathbb{E}[Y \mid x_1] - \mathbb{E}[Y \mid x_0].
\end{equation*}
For instance, if $Y$ denotes salary and $X$ sex, the TV measure is the difference in expected salary between men and women. However, as the TV is an aggregate quantity it cannot distinguish between the contributions of the direct, indirect and spurious path. The $x$-specific effects of the TV family \citep{plecko_causal_2024} provide such a decomposition.
\medskip
\begin{restatable}[$x$-specific effects]{definition}{defxspecificeffects}
\label{def:x_specific_effects}
The $x$-specific direct, indirect, and spurious effects are defined as
\begin{align*}
x\textit{-DE}_{x_0,x_1}(y \mid x_0) &= \mathbb{E}[Y_{x_1, W_{x_0}} \mid x_0] - \mathbb{E}[Y_{x_0} \mid x_0], \\
x\textit{-IE}_{x_1,x_0}(y \mid x_0) &= \mathbb{E}[Y_{x_1, W_{x_0}} \mid x_0] - \mathbb{E}[Y_{x_1} \mid x_0], \\
x\textit{-SE}_{x_1,x_0}(y) &= \mathbb{E}[Y_{x_1} \mid x_0] - \mathbb{E}[Y_{x_1} \mid x_1],
\end{align*}
which yield the decomposition of the TV measure
\begin{align*}
\textit{TV}_{x_0,x_1}(y) &= x\textit{-DE}_{x_0,x_1}(y \mid x_0) - x\textit{-IE}_{x_1,x_0}(y \mid x_0)\\
&\quad - x\textit{-SE}_{x_1,x_0}(y).
\end{align*}
\end{restatable}
Readers may recognize this decomposition as the causal explanation formula \citep{zhang2018fairness}. Under the SFM, these measures are identifiable from observational data \citep{plecko_causal_2024}. Figure~\ref{fig:xspecific} illustrates them.
\paragraph{Formalizing Legal Doctrines}
Finally, we connect the formalism to the legal doctrines of disparate treatment and impact, following \citet{plecko_causal_2024}. \citet{barocas_big_2016} describe disparate treatment as recognizing liability for explicit formal classification and intentional discrimination. An example is using a sensitive attribute as input to a model, for instance, using the sex $X$ as a direct input to determine the salary $Y$. Thus, one can formalize \emph{disparate treatment} as the x-specific direct effect $x\textit{-DE}_{x_0,x_1}(y \mid x_0)$.

Disparate impact, on the other hand, describes a facially neutral practice that nonetheless disadvantages a group defined by the sensitive attribute, not necessarily with discriminatory intent. Thus, this translates to disparities between groups transmitted along all paths except the direct one (i.e. $X\rightarrow  Y$). In the SFM, this formalizes into the x-specific indirect effect $x\textit{-IE}_{x_1,x_0}(y \mid x_0)$ and the x-specific spurious effect $x\textit{-SE}_{x_1,x_0}( y)$. The former measures the disparity transmitted along $X\rightarrow W\rightarrow  Y$ (i.e. $W$ being the level of education), while the latter measures the disparity due to $X$ and $Z$ sharing a common cause (i.e. $Z$ being age). Which, if any, of these paths is considered prohibited depends on the prediction problem itself and falls under so-called BN considerations.

We define admissibility in terms of these criteria and discuss the BN choices with respect to disparate impact in the next section.

\section{Setting}
We consider data-generating mechanisms that are additive noise models following the SFM (Figure~\ref{fig:sfm_both}), i.e., an SCM $\mathcal{M}$ with mutually independent exogenous variables $\mathbf{U}=\{U_{XZ},U_Z,U_W,U_Y\}$ of arbitrary distribution with finite second moments, and structural mechanisms
\medskip
\begin{equation}
    \label{eq:fairness-scm}
    \begin{aligned}
        X &:= \mathds{1}\{U_{XZ} > \xi\},\\
        Z &:= U_{XZ} + U_Z,\\
        W &:= g(X,Z) + U_W,\\
        Y &:= h(X,Z,W) + U_Y,
    \end{aligned}
\end{equation}
where $g$ and $h$ are measurable functions with $\mathbb{E}[g(X,Z)^2]<\infty$, and $\xi$ is such that both groups have positive probability. Thus $X \in \{x_0,x_1\}=\{0,1\}$, with baseline $x_0$, and $U_{XZ}$ induces the spurious association between $X$ and $Z$. Since we study affine linear predictors, we assume throughout that the outcome is linear, 
\begin{align*}
h(x,z,w)=\beta_X x+\beta_Z z+\beta_W w,
\end{align*} 
so that the hypothesis class is well specified. The fully linear SFM additionally has 
\begin{align*}
g(x,z)=\alpha_X x+\alpha_Z z.    
\end{align*}
We collect the structural components in $\psi = (g, \beta_X, \beta_Z, \beta_W, P_{\mathbf{U}}, \xi)$, writing $\mathcal{M}_\psi$, and assume that $X$ has a nonzero average effect on $W$ in the baseline group, 
\begin{align*}
\mathbb{E}[g(x_1,Z)-g(x_0,Z)\mid x_0]\neq 0
\end{align*}
(i.e., $\alpha_X \neq 0$ in the linear case) such that the path $X\rightarrow W$ is active.

Our goal is to learn a predictor $\hat{Y} := f_\theta$ that complies with the doctrines of disparate treatment and disparate impact. Disparate treatment rules out the direct path, while which of the remaining paths disparate impact prohibits is a business necessity (BN) choice. We permit the spurious path via $Z$ and prohibit the indirect path via $W$. Since a disparity arising only from group differences in $Z$ is not caused by $X$, the causal structure allows it to be treated differently from the indirect effect. Whether it should be permitted is a normative choice that the causal structure alone does not settle. In the salary example, pay differences due to age, which may reflect experience, are legitimate, while the sex gap in education is not accepted as a justification. The choice is inappropriate if $Z$ itself results from discrimination or if using $Z$ is considered discriminatory, as in redlining (see \citealp[Sec.~4.4.1]{plecko_causal_2024}, and references therein), and admissibility does not imply a small aggregate disparity, since disparities through $Z$ remain. Accordingly, $\hat{Y}$ is called \emph{admissible} if and only if the following holds:
\begin{enumerate}
   \item[(i)] \textbf{No disparate treatment:} no direct effect of $X$ on $\hat{Y}$, i.e., ${x\textit{-DE}_{x_0,x_1}(\hat{y}\mid x_0)=0}$;
    \item[(ii)] \textbf{No disparate impact via $\mathbf{W}$:} no indirect effect of $X$ on $\hat{Y}$ through $W$, i.e., $x\textit{-IE}_{x_1,x_0}(\hat{y}\mid x_0)=0$.
\end{enumerate}
We collect these two criteria in the set
\begin{equation*}
    \Phi = \big\{\, x\textit{-DE}_{x_0,x_1}(\hat{y}\mid x_0),\; x\textit{-IE}_{x_1,x_0}(\hat{y}\mid x_0) \,\big\}.
\end{equation*}

Next, we consider the hypothesis class $\mathcal{F}$ of \emph{affine-mediator linear predictors}
\begin{equation}
    \label{eq:y_hat_general_form}
    \begin{aligned}
        \hat{Y} &:= f_\theta(X, Z, W') = \hat{\beta}_0+\hat{\beta}_X X + \hat{\beta}_Z Z + \hat{\beta}_{W'} W',\\
        W' &:= aW + bX + c,
    \end{aligned}
\end{equation}
where $W'$ is an affine transformation of the mediator, and $\theta$ collects the coefficients $(\hat{\beta}_0,\hat{\beta}_X, \hat{\beta}_Z, \hat{\beta}_{W'})$ and the transformation parameters $(a, b, c)$. The raw mediator is the special case $a=1$, $b=c=0$. The class also covers debiasing transforms that subtract from $W$ the average effect of $X$ on $W$ in the baseline group (i.e., $W-\alpha_X X$ in the linear case). The parameters $(a,b,c)$ are fixed before fitting $(\hat{\beta}_0,\hat{\beta}_X, \hat{\beta}_Z, \hat{\beta}_{W'})$ on the source data. Figure~\ref{fig:sfm_both} contains the augmented $G_{\text{SFM}}$ visualizing $\mathcal{F}$.

\section{Admissible Predictors}
Before considering distribution shifts, predictors must be admissible in their source environment. We define admissibility as follows.
\medskip
\begin{restatable}[Admissible Predictor]{definition}{defadmissiblepredictor}
\label{def:admissible_predictor}
Let $\Phi$ be a set of causal effect measures. A predictor $f_{\theta}$ is \emph{admissible} with respect to $\Phi$ iff every effect measure in $\Phi$ vanishes for $\hat{Y} = f_\theta$. We write $f_{\theta} \in \mathcal{A}_\Phi$ if $f_{\theta}$ is admissible, and $f_{\theta} \notin \mathcal{A}_\Phi$ otherwise.
\end{restatable}
Here, the $x$-specific effects with respect to $\hat{Y}$ are
\begin{align}
    x\textit{-DE}_{x_0,x_1}(\hat{y}\mid x_0) &= \hat{\beta}_X, \label{eq:de_yhat}\\
    x\textit{-IE}_{x_1,x_0}(\hat{y}\mid x_0) &= -\hat{\beta}_{W'}\,(a\bar\alpha_X + b), \label{eq:ie_yhat}\\
    x\textit{-SE}_{x_1,x_0}(\hat{y}) &= -\big(\hat{\beta}_Z\,\Delta_Z + \hat{\beta}_{W'}\,a\,\Delta_g\big), \label{eq:se_yhat}
\end{align}
where $W'$ is the new mediator node and
\begin{align*}
\bar\alpha_X &:= \mathbb{E}\big[g(x_1,Z)-g(x_0,Z)\mid x_0\big],\\
\Delta_Z &:= \mathbb{E}[Z\mid x_1]-\mathbb{E}[Z\mid x_0],\\
\Delta_g &:= \mathbb{E}\big[g(x_1,Z)\mid x_1\big]-\mathbb{E}\big[g(x_1,Z)\mid x_0\big].
\end{align*}
That is, $\bar\alpha_X$ is the average effect of $X$ on $W$ in the baseline group, $\Delta_Z$ is the difference in mean $Z$ between the groups, and $\Delta_g$ is the group difference in $W$ transmitted along the spurious path $X\leftrightarrow Z\to W$. In the linear special case, $\bar\alpha_X=\alpha_X$ and $\Delta_g=\alpha_Z\Delta_Z$. The direct effect equals $\hat{\beta}_X$, so disparate treatment is ruled out exactly when $\hat{\beta}_X=0$. The indirect effect is a product, vanishing either when $W'$ is unused ($\hat{\beta}_{W'} = 0$) or when $X$ transmits no influence through $W'$ on average ($a\bar\alpha_X + b = 0$). Further, $x\textit{-SE}_{x_1,x_0}(\hat{y})\notin\Phi$, since the spurious path is permitted under our BN choice.
\medskip
\begin{restatable}[Characterization of Admissible Predictors]{theorem}{thmcharacterization}
\label{thm:characterization}
Consider the SFM with structural mechanisms as in Eq.~\eqref{eq:fairness-scm} with $\bar\alpha_X \neq 0$ and $\Phi$ as defined in the Setting. A predictor $f_\theta \in \mathcal{F}$ is admissible ($f_\theta \in \mathcal{A}_\Phi$) if and only if
\begin{equation*}
    \hat{\beta}_X = 0 \quad\text{and}\quad \hat{\beta}_{W'}(a\bar\alpha_X + b) = 0.
\end{equation*}
Up to affine reparameterization of $W'$, and writing
$\hat{\beta}_{W^*} := a\hat{\beta}_{W'}$ for the effective mediator coefficient,
every admissible predictor takes one of two forms:
\begin{enumerate}
    \item[(i)] \emph{Strict fairness-through-unawareness (s-FTU):}
    $\hat{Y}$ is a function of $Z$ alone (up to a constant), i.e.,
    $\hat{\beta}_{W'} = 0$ or the degenerate case with $a = b = 0$, so that
    $\hat{\beta}_{W^*} = 0$;
    \item[(ii)] \emph{Residualization:} $a \neq 0$ and $b = -a\bar\alpha_X$, so that
    $W' = aW^* + c$ with the residualized mediator $W^* := W - \bar\alpha_X X$, and
    $\hat{Y} = \hat{\beta}_Z Z + \hat{\beta}_{W^*} W^*$ (up to a constant), the only admissible form to use the mediator.
\end{enumerate}
\end{restatable}
In other words, an admissible predictor must either drop the mediator or remove the average influence of $X$ on it. There is no third option. In the linear special case, $\bar\alpha_X = \alpha_X$, and residualization removes the influence of $X$ for every individual. With nonlinear $g$, it removes this influence on average over the group $X = x_0$, which suffices for the $x$-specific indirect effect to vanish.

\subsection{Admissibility of Prior Works }
\label{subsec:admissibility_of_prior_works}
Theorem~\ref{thm:characterization} states that admissibility permits exactly two forms. This is not merely a formal possibility. Representative causal methods each instantiate one, while statistical criteria instantiate neither (Table~\ref{tab:admissibility}). For transparency, we illustrate the mappings in the linear special case.
\paragraph{Statistical Approaches}
Observational criteria constrain an \emph{aggregate} of the path-specific effects rather than each individually, and so cannot establish admissibility. Fairness-through-unawareness (FTU) \citep{dwork_fairness_2012}, from which we derive s-FTU, drops $X$ as an input (i.e. $\hat{\beta}_X = 0$), removing disparate treatment but leaving the indirect effect intact whenever $\hat{\beta}_{W'} \neq 0$ and $a\alpha_X + b \neq 0$. Demographic parity (DP) \citep{calders2009building,dwork_fairness_2012,zafar2017fairness} is equivalent to $\textit{TV}_{x_0,x_1}(\hat{y})=0$; substituting \eqref{eq:de_yhat}--\eqref{eq:se_yhat},
\begin{equation*}
\textit{TV}_{x_0,x_1}(\hat{y}) = \hat{\beta}_X + \hat{\beta}_{W'}(a\alpha_X+b) + \Delta_Z\big(\hat{\beta}_Z+\hat{\beta}_{W'}a\alpha_Z\big),
\end{equation*}
so demographic parity can hold even when the individual effects are nonzero. Worse,
it can be satisfied by trading effects off against each other, for instance by
introducing a direct effect of opposite sign that cancels the indirect and spurious
ones. Equalized odds (EOd) \citep{NIPS2016_6a9659fe}, formulated for binary outcomes, decomposes similarly in classification
\citep{zhang_equality_2018}, and \citet{kilbertus2017avoiding} note that no
observational criterion can guarantee the absence of \emph{unresolved discrimination}.
\begin{table}[t]
\centering\small
\caption{Admissibility of Prior Works. $\neq 0$ marks effects that do not vanish in general. Form refers to s-FTU (i) or residualization (ii) from Theorem~\ref{thm:characterization}. EOd is for classification.}
\label{tab:admissibility}
\begin{tabular}{lcccc}
\toprule
Predictor & $x\textit{-DE}$ & $x\textit{-IE}$ & Adm. & Form \\
\midrule
FTU & $0$ & $\neq 0$ & \xmark & -- \\
DP, EOd & $\neq 0$ & $\neq 0$ & \xmark & -- \\
Kilbertus et al. & $0$ & $0$ & \cmark & (i)/(ii) \\
Nabi \& Shpitser & $0$ & $0$ & \cmark & (i) \\
Chiappa & $0$ & $0$ & \cmark & (ii) \\
CLP ($\lambda\to\infty$) & $0$ & $0$ & \cmark & (i) \\
Singh et al.\ (adapted) & $0$ & $0$ & \cmark & (i) \\
\bottomrule
\end{tabular}
\end{table}
\paragraph{Causal Approaches}
Methods that reason about path-specific causal effects do achieve admissibility and each lands in one of the two forms of Theorem~\ref{thm:characterization}. To avoid \emph{unresolved discrimination}, \citet{kilbertus2017avoiding} require their decision rule $R$ to be invariant to interventions on $X$, i.e., $do(X=x)$ must leave $R$ unchanged. For simplicity, assume the raw mediator ($a=1$, $b=c=0$) and $\hat{\beta}_0=0$, so that $R =\hat{\beta}_XX+\hat{\beta}_ZZ+\hat{\beta}_{W}W$. Substituting the linear structural equation for $W$,
\begin{equation*}
R=\hat{\beta}_{W}U_W+(\hat{\beta}_X+\hat{\beta}_{W}\alpha_X)X+(\hat{\beta}_{Z}+\hat{\beta}_{W}\alpha_Z)Z,
\end{equation*}
so requiring invariance to $do(X=x)$ forces $\hat{\beta}_X=-\hat{\beta}_W\alpha_X$, leaving $R=\hat{\beta}_WU_W+(\hat{\beta}_Z+\hat{\beta}_W\alpha_Z)Z$. In other words, the direct effect coefficient must exactly offset the influence of $X$ mediated through $W$, so that $R$ only retains the mediator's noise and the
confounder $Z$. How this quantity is ultimately used for prediction is left somewhat open, and the two natural interpretations lead to forms (i) and (ii), respectively. Averaging the unobserved noise, with $\mu := \mathbb{E}[U_W]$, gives $\hat{Y} = \mathbb{E}[R\mid Z] = \hat{\beta}_W\mu + (\hat{\beta}_Z + \hat{\beta}_W\alpha_Z)Z$, a function of $Z$ alone (form~(i)). Recovering the residual from the observed mediator instead, $U_W = W - \alpha_X X - \alpha_Z Z$, gives $\hat{Y} = \hat{\beta}_Z Z + \hat{\beta}_W(W - \alpha_X X)$, which retains the $X$-free content of $W$ (form~(ii)). \citet{nabi2018fair} describe fair inference as a constrained maximum likelihood problem, estimating the structural parameters subject to a constraint on the path-specific effect (PSE) along the unfair paths (here $\text{PSE}=\hat{\beta}_X+\hat{\beta}_W\alpha_X$). Setting $\text{PSE}=0$ places the solution on the same line $\hat{\beta}_X=-\hat{\beta}_W\alpha_X$, and their plug-in predictor averages out $W$, again yielding form~(i). \citet{chiappa2019path} instead corrects decisions for $x_1$ toward the baseline $x_0$, giving $\hat{Y}=\mathbb{E}[Y\mid X,W,Z]-\textit{PSE} \cdot X=\hat{\beta}_ZZ +\hat{\beta}_W(W-\alpha_XX)$. The correction subtracts $\alpha_X X$ per individual, exactly our residualized feature ($a=1$, $b=-\alpha_X$, $c=0$) (form~(ii)). All three methods construct an admissible predictor explicitly, by restricting how $X$ enters the prediction.  A different route enforces fairness by penalizing the loss, as in the Causal Lagrange Predictor~(CLP)~\mbox{\citep{plecko2025fairness}}.
\medskip
\begin{restatable}[Causal Lagrange Predictor]{definition}{defcausallagrange}
\label{def:causal_lagrange}
Let $L$ be a loss function. The \emph{Causal Lagrange Predictor} $f_{\theta^{\text{pen}}}$ is the minimizer of the penalized objective
\begin{align*}
    f_{\theta^{\text{pen}}} = &\arg\min_{f_\theta}\; \mathbb{E}[L(Y, f_\theta)] + \lambda\big(x\textit{-DE}_{x_0,x_1}(\hat{y}\mid x_0)^2\\
    &+ x\textit{-IE}_{x_1,x_0}(\hat{y}\mid x_0)^2\\
    &+ (x\textit{-SE}_{x_1,x_0}(\hat{y}) - x\textit{-SE}_{x_1,x_0}(y))^2\big),
\end{align*}
where $\lambda \geq 0$ controls the penalty strength.
\end{restatable}
It uses the raw mediator $W$, and under squared loss its limit has a closed form.
\pagebreak
\begin{restatable}[Admissibility of the Causal Lagrange Predictor in the Limit]{corollary}{corlagrange}
\label{cor:lagrange_admissibility}
Assume $\Delta_Z \neq 0$. For squared loss, as $\lambda \to \infty$, the coefficients of $f_{\theta^{\text{pen}}}$ satisfy
\begin{equation*}
    \hat{\beta}_X \to 0, \qquad \hat{\beta}_{W} \to 0, \qquad \hat{\beta}_Z \to \beta_Z + \beta_W\bar\alpha_Z,
\end{equation*}
with $\bar\alpha_Z := \Delta_g/\Delta_Z$, the average slope of $g$ in $Z$ between the groups ($=\alpha_Z$ in the linear special case), so that, up to an intercept, $\hat{Y} \to (\beta_Z + \beta_W\bar\alpha_Z)Z$, which is form~(i) of Theorem~\ref{thm:characterization}.
\end{restatable}
Even a penalty-based method, which never constructs a fair representation of the mediator, is thus driven to form~(i) in the limit. Although the spurious effect is not part of $\Phi$, CLP explicitly constrains it. For completeness, Appendix~\ref{app:spurious_shift} discusses how the spurious effects of predictor and outcome change under shift. Finally, \citet{singh2021fairness} select features that keep a fairness criterion invariant across environments, but only for statistical criteria. Adapting the idea to our admissibility requirement forces dropping $X$ and $W$, since
only non-descendants of $X$ keep both effects at zero across environments, again
form~(i). Every causal method we examine therefore realizes one of the two admissible forms.

\section{Causal Invariance Classes}
\label{sec:invariance}
Having characterized admissibility in a single environment, we now ask which distribution shifts preserve it. We model such shifts as changes of the structural components $\psi \in \Psi$ of SCM~\eqref{eq:fairness-scm}, where $\Psi$ is the class of SCMs of this form.
\medskip
\begin{definition}[Mechanism Shift]
\label{def:mechanism_shift}
A \emph{mechanism shift} replaces $\psi$ with $\tilde\psi \neq \psi$, and is said to
affect $V_i \in V$ if it changes the structural mechanism of $V_i$ or the distribution of its exogenous noise.
\end{definition}
Such a shift may alter the full conditional distribution $P(V_i \mid pa(V_i))$, but the $x$-specific effects in $\Phi$ depend only on conditional expectations. Only shifts that change conditional means \emph{differentially across} $X$ can therefore affect admissibility. By \eqref{eq:de_yhat}--\eqref{eq:se_yhat}, the direct and indirect effects of a fixed predictor depend on $\psi$ only through $\bar\alpha_X$, and the spurious effect only through $\Delta_Z$ and $\Delta_g$. Shifts in the noise of $W$ or $Y$, or in the outcome mechanism, thus never affect $\Phi$. Shifts in $g$ matter only through the contrast $g(x_1,\cdot)-g(x_0,\cdot)$, and shifts in the distribution of $Z$ only through the baseline group $X = x_0$, and only if this contrast varies with $Z$. We assume the source predictor is applied unchanged, as when a model is approved once and then deployed across regions or over time. If unlabeled target data are available, $\bar\alpha_X$ can instead be re-estimated in the target domain and the mediator re-residualized (Appendix~\ref{app:retarget}). The following definition collects the admissibility-preserving shifts.
\medskip
\begin{definition}[Causal Invariance Class]
\label{def:invariance_class}
Let $f_\theta$ be admissible with respect to $\Phi$ on a source SCM $\mathcal{M}_{\psi^{\text{src}}}$, and write $\Phi(f_\theta; \mathcal{M}_{\psi}) = 0$ if every effect measure in $\Phi$ vanishes for $\hat{Y} = f_\theta$ under $\mathcal{M}_{\psi}$. The \emph{causal invariance class} of $f_\theta$ with respect to $\Phi$ is
\begin{equation*}
    \mathcal{I}_\Phi(f_\theta; \psi^{\text{src}}) = \big\{ \tilde\psi \in \Psi : \Phi(f_\theta; \mathcal{M}_{\tilde\psi}) = 0 \big\},
\end{equation*}
where the predictor parameters $\theta$ are fixed at training.
\end{definition}
We can now state our first main result, recalling that $\hat\beta_{W^*} = 0$ for s-FTU and $\neq 0$ for residualization. We write $\bar\alpha_X^{\text{src}}$ and $\tilde{\bar\alpha}_X$ for the average effect under $\psi^{\text{src}}$ and $\tilde\psi$.
\medskip
\begin{restatable}[Invariance Classes of Admissible Predictors]{theorem}{thmfic}
\label{thm:fic}
Let $f_\theta$ be admissible with respect to $\Phi$ on a source SCM $\mathcal{M}_{\psi^{\text{src}}}$, with $\theta$ fixed at training. For every $\tilde\psi \in \Psi$ the direct effect is unchanged, $x\textit{-DE}_{x_0,x_1}(\hat{y}\mid x_0) = \hat{\beta}_X = 0$. By Theorem~\ref{thm:characterization}:
\begin{enumerate}
    \item[(i)] if $f_\theta$ discards the mediator ($\hat{\beta}_{W^*} = 0$), then
    $x\textit{-IE}_{x_1,x_0}(\hat{y}\mid x_0) = 0$ for every $\tilde\psi \in \Psi$, so
    its invariance class is all of $\Psi$,
    $\mathcal{I}_\Phi(f_\theta; \psi^{\text{src}}) = \Psi$;
    \item[(ii)] if $f_\theta$ retains the mediator via residualization
    ($\hat{\beta}_{W^*} \neq 0$), then for every $\tilde\psi \in \Psi$
    \begin{equation*}
        x\textit{-IE}_{x_1,x_0}(\hat{y}\mid x_0)
        = -\hat{\beta}_{W^*}\big(\tilde{\bar\alpha}_X - \bar\alpha_X^{\text{src}}\big),
    \end{equation*}
    so the violation is linear in the shift of $\bar\alpha_X$ with slope $-\hat{\beta}_{W^*}$, and its
    invariance class is the level set
    \mbox{$\mathcal{I}_\Phi(f_\theta; \psi^{\text{src}}) = \{ \tilde\psi \in \Psi : \tilde{\bar\alpha}_X = \bar\alpha_X^{\text{src}} \}$}.
\end{enumerate}
\end{restatable}
If $\hat{Y}$ depends
only on non-descendants of $X$, no mechanism shift can violate admissibility.
If instead $\hat{Y}$ removes the average influence of $X$ on $W$, admissibility survives
exactly those shifts that leave this average unchanged, and
the violation grows linearly in its shift otherwise. In the linear special case, $\bar\alpha_X = \alpha_X$, so these are the shifts that leave the $X\rightarrow W$ mechanism unchanged.
Since CLP converges to an s-FTU predictor (Corollary~\ref{cor:lagrange_admissibility}), its invariance class in the limit is also all of $\Psi$.\\
\begin{remark}[Composition shifts]
\label{rem:composition}
Beyond the linear case, $\bar\alpha_X$ averages the contrast $g(x_1,Z)-g(x_0,Z)$ over the distribution of $Z$ in the baseline group. A change in this distribution alone, such as a different age structure among women, can therefore break the admissibility of a residualized predictor even if the mechanism $g$ is unchanged, whenever the effect of $X$ on $W$ varies with $Z$. In the linear SFM, this contrast is constant and such composition shifts are harmless.
\end{remark}

So far, we have formalized admissibility as the effects in $\Phi$ vanishing exactly. Such exact admissibility is, however, fragile. By Theorem~\ref{thm:fic}(ii), a residualized predictor becomes inadmissible under any shift that moves $\bar\alpha_X$, however small. Even without a shift, estimating $\bar\alpha_X$ from finite data leaves a small indirect effect that vanishes as the sample grows. We therefore
relax the requirement to $\varepsilon$-admissibility.
\medskip
\begin{restatable}[$\varepsilon$-Admissible Predictor]{definition}{defepsadmissible}
\label{def:eps_admissible}
Let $\Phi$ be a set of causal effect measures and $\varepsilon \geq 0$. A predictor $f_\theta$ is \emph{$\varepsilon$-admissible} with respect to $\Phi$ under $\mathcal{M}_\psi$ iff $|\phi| \leq \varepsilon$ for every $\phi \in \Phi(f_\theta; \mathcal{M}_\psi)$. We write $f_\theta \in \mathcal{A}^{\varepsilon}_\Phi(\mathcal{M}_\psi)$, and define the corresponding \emph{$\varepsilon$-invariance class}
\begin{equation*}
    \mathcal{I}^{\varepsilon}_\Phi(f_\theta; \psi^{\text{src}})
    = \big\{ \tilde\psi \in \Psi :
      f_\theta \in \mathcal{A}^{\varepsilon}_\Phi(\mathcal{M}_{\tilde\psi}) \big\}.
\end{equation*}
\end{restatable}
Setting $\varepsilon = 0$ recovers Definitions~\ref{def:admissible_predictor}
and~\ref{def:invariance_class}, so Theorem~\ref{thm:fic} characterizes
$\mathcal{I}^{0}_\Phi$, and the classes grow with the tolerance $\varepsilon$
chosen by the deployer. Since exact shift magnitudes are unknown in practice, we
specify the range over which $\varepsilon$-admissibility is required.
\medskip
\begin{restatable}[Shift Budget]{definition}{defshiftbudget}
\label{def:shift_budget}
For $\delta > 0$, the set
\mbox{$\mathcal{U}_\delta = \{ \tilde\psi \in \Psi : |\tilde{\bar\alpha}_X - \bar\alpha_X^{\text{src}}| \leq \delta \}$}
is the \emph{shift budget} of size $\delta$ around $\psi^{\text{src}}$.
\end{restatable}
The budget $\delta$ is the largest shift the deployer guards against.
Constraining $\bar\alpha_X$ alone is without loss, since by Theorem~\ref{thm:fic} no
other aspect of $\psi$ enters $\Phi$, and in practice $\delta$ can be calibrated
from observed variation across environments. Because the sensitivity to such
shifts is proportional to $|\hat{\beta}_{W^*}|$, bounding this coefficient
controls the violation, at a potential cost in accuracy. Proposition~\ref{prop:frontier} formalizes this. Its constants describe how useful the residualized mediator $W^* = W - \bar\alpha_X X$ is for predicting $Y$ beyond $Z$. The coefficient $\beta^{\mathrm{LS}}_{W^*}$ measures how strongly $Y$ moves with $W^*$ once $Z$ is accounted for, i.e., the coefficient of $W^*$ in the least-squares regression of $Y$ on $(1, Z, W^*)$. The variance $\sigma^2_{W^*\mid Z}$ measures how much $W^*$ varies beyond what $Z$ linearly explains.
\medskip
\begin{restatable}[Invariance-Accuracy Frontier]{proposition}{propfrontier}
\label{prop:frontier}
Consider the SFM with $\bar\alpha_X \neq 0$, $\mathrm{Var}(Z) > 0$ and $\sigma^2_{W^*\mid Z} > 0$. Fix $\varepsilon \geq 0$, $\delta > 0$, and write $\tau := \varepsilon/\delta$. Among predictors $f_\theta \in \mathcal{F}$ admissible on $\mathcal{M}_{\psi^{\text{src}}}$ with $\theta$ fixed at training:
\begin{enumerate}
    \item[(i)] \emph{Reduction.} Since $\hat{\beta}_X = 0$ and
    \begin{align*}
        \sup_{\tilde\psi \in \mathcal{U}_\delta} \big| x\textit{-IE}_{x_1,x_0}(\hat{y} \mid x_0) \big| = |\hat{\beta}_{W^*}|\,\delta,
    \end{align*}
    we have
    \begin{align*}
        \mathcal{U}_\delta \subseteq \mathcal{I}^{\varepsilon}_\Phi(f_\theta; \psi^{\text{src}})
        \quad\iff\quad |\hat{\beta}_{W^*}| \leq \tau.
    \end{align*}
    \item[(ii)] \emph{Optimum.} The minimizer of the source mean squared error subject to this constraint has
    \begin{align*}
        \hat{\beta}^{*}_{W^*}(\tau)
        = \operatorname{sign}(\beta^{\mathrm{LS}}_{W^*})\,\min\big(|\beta^{\mathrm{LS}}_{W^*}|,\, \tau\big),
    \end{align*}
    with $\hat{\beta}_0$ and $\hat{\beta}_Z$ fit freely.
    \item[(iii)] \emph{Frontier.} Its risk is
    \begin{align*}
        \mathrm{MSE}^{*}(\tau)
        = \mathrm{MSE}^{*}_{\text{resid}}
        + \max\big(0,\, |\beta^{\mathrm{LS}}_{W^*}| - \tau\big)^{2}\,\sigma^2_{W^*\mid Z},
    \end{align*}
    non-increasing in $\tau$ and constant for $\tau \geq |\beta^{\mathrm{LS}}_{W^*}|$.
    \item[(iv)] \emph{Endpoints.} $\tau \geq |\beta^{\mathrm{LS}}_{W^*}|$ gives the least-squares
    residualized predictor (Theorem~\ref{thm:characterization}(ii)),
    $\tau = 0$ gives s-FTU (Theorem~\ref{thm:characterization}(i)), and every
    $0 < \tau < |\beta^{\mathrm{LS}}_{W^*}|$ gives a residualized predictor with clipped $\hat{\beta}^{*}_{W^*}$. The price of full invariance is
    \begin{align*}
        \mathrm{MSE}^{*}_{\text{s-FTU}} - \mathrm{MSE}^{*}_{\text{resid}}
        = \big(\beta^{\mathrm{LS}}_{W^*}\big)^{2}\,\sigma^2_{W^*\mid Z}.
    \end{align*}
\end{enumerate}
\end{restatable}
The worst-case violation is
proportional to the mediator coefficient, so tolerating larger shifts or
demanding a smaller tolerance requires shrinking it (i).
Part~(ii) is a clipping rule: keep the MSE-optimal coefficient $\beta^{\mathrm{LS}}_{W^*}$ if it
satisfies (i), and otherwise shrink it to the largest admissible value $\tau$. The cost of clipping (iii) is zero while the
constraint is inactive and grows quadratically in $|\beta^{\mathrm{LS}}_{W^*}| - \tau$. At full invariance (iv) it equals $(\beta^{\mathrm{LS}}_{W^*})^2\sigma^2_{W^*\mid Z}$, the contribution to $Y$ of the variation in the residualized mediator not explained by $Z$. In the linear special case, $\beta^{\mathrm{LS}}_{W^*} = \beta_W$ and $\sigma^2_{W^*\mid Z} = \mathrm{Var}(U_W)$, so the frontier is governed by structural constants. Beyond it, the least-squares constants generally differ from the structural ones, since $W^*$ may still correlate with $X$ at the individual level, but the shape of the frontier is unchanged. Conversely, we can ask up to which shift a given predictor remains~$\varepsilon$-admissible.
\medskip
\begin{restatable}[Invariance Radius]{corollary}{corradius}
\label{cor:radius}
Reading Proposition~\ref{prop:frontier}(i) in the other direction, a source-admissible predictor with effective coefficient $\hat{\beta}_{W^*}$ satisfies $\mathcal{U}_\delta \subseteq \mathcal{I}^{\varepsilon}_\Phi(f_\theta; \psi^{\text{src}})$ for every $\delta \leq r_\varepsilon(f_\theta)$, where
\begin{equation*}
    r_\varepsilon(f_\theta) := \frac{\varepsilon}{|\hat{\beta}_{W^*}|},
    \qquad r_\varepsilon(f_\theta) := \infty \ \text{ if } \hat{\beta}_{W^*} = 0.
\end{equation*}
\end{restatable}
The radius bounds how far $\bar\alpha_X$ may drift before the guarantee fails. At $\varepsilon = 0$, it is zero for any predictor that uses $W^*$, which recovers Theorem~\ref{thm:fic}.

Together, Theorem~\ref{thm:fic} and Proposition~\ref{prop:frontier} give the full
picture. Exact admissibility yields two classes where s-FTU remains admissible under
every shift, residualization only when $\bar\alpha_X$ is unchanged.
Under $\varepsilon$-admissibility, they become endpoints of a continuum, where shrinking
the mediator coefficient enlarges the tolerated shift at an explicit cost in accuracy.\\
\begin{remark}[Nonparametric invariance of s-FTU]
\label{rem:nonparametric}
Let $\hat{Y} = f(S)$ depend only on non-descendants $S$ of $X$. Then no directed
path from $X$ to $\hat{Y}$ exists, so every path-specific effect of $X$ on
$\hat{Y}$ vanishes in \emph{any} DAG, for any functional form and under any
mechanism shift that preserves the graph. %
\end{remark}
Since $Z$ is the only non-descendant of $X$ in the SFM, s-FTU instantiates Remark~\ref{rem:nonparametric}. Residualization, by contrast, relies on the additive structure of the mediator, which makes the influence of $X$ on $W$ separable from the rest. Extending it to non-additive mediators or nonlinear predictors remains open.

\section{Related Work}
\paragraph{Causal fairness.}
Causal fairness distinguishes observed disparities from those caused by a sensitive attribute, beginning with counterfactual fairness \citep{kusner_counterfactual_2017} and refined via path-specific effects \citep{kilbertus2017avoiding,nabi2018fair,chiappa2019path}. The causal explanation formula attributes disparities to individual pathways \citep{zhang2018fairness}, and we build most directly on the causal fairness analysis framework \citep{plecko_causal_2024}. Causal fairness is enforced by restricting path-specific effects \citep{kilbertus2017avoiding,nabi2018fair}, correcting predictions along unfair pathways \citep{chiappa2019path}, or penalizing them \citep{plecko2025fairness}; see \citet{nilforoshan2022causal} for a unifying view. All of these operate in a \emph{fixed} environment. Observational criteria such as demographic parity, equalized odds, and equality of opportunity \citep{dwork_fairness_2012,zemel2013learning,NIPS2016_6a9659fe,zafar2017fairness,agarwal2018reductions} instead control aggregate disparities, but cannot identify the causal pathways generating them. Our admissibility notion requires the path-specific effects to vanish \emph{individually}. This comes at the cost of stronger assumptions, such as a known causal graph, whereas observational criteria remain applicable when such knowledge is unavailable.

\paragraph{Fairness under distribution shift.}
\citet{singh2021fairness} select features keeping a fairness metric invariant to covariate shift, and \citet{schrouff2022diagnosing} diagnose fairness-transfer failures via shift tests, both targeting statistical criteria. \citet{makar2023fairness} study the anti-causal setting, and further work uses robust invariant representations \citep{roh2023improving,phamfairness} or min-max formulations \citep{rezaei2021robust,giguere2022fairness}. These target the transfer of \emph{statistical} fairness and do not guarantee source admissibility, whereas we characterize the transfer of \emph{causal} fairness at the level of individual path-specific effects.

\paragraph{Invariance and transportability.}
A complementary literature makes \emph{accuracy} robust across environments \citep{arjovsky2019invariant,peters2016causal,subbaswamy2019preventing,rojas2018invariant}, and transportability asks when a causal relation identified in one domain carries over to another \citep{pearl_transportability_2011,bareinboim_transportability_2012}. We pose the analogous question for causal fairness, formalized via invariance classes. In the language of selection diagrams, our mechanism shifts correspond to selection nodes, and the question whether a fixed predictor's effects carry over is one of direct transportability. Our invariance classes sharpen this graphical criterion: a selection node into $W$ only signals that the mechanism of $W$ may differ, whereas only changes in $\bar\alpha_X$ break residualization. We discuss this connection in further detail in Appendix~\ref{app:transportability}.

\paragraph{Selection bias and confounding.}
Related work on sample selection bias studies fairness when the training data are a biased sample of the target population \citep{du2021robustfairnessawarelearningsample,zhu2023consistentrangeapproximationfair}, analyzes how confounding and selection distort the measurement of discrimination \citep{zhioua2026dissectingcausalbiases}, and gives graphical conditions for recovering from selection bias \citep{Bareinboim_Tian_Pearl_2014}. We instead consider mechanism shifts, and discuss how confounding and selection affect our guarantees in Section~\ref{sec:robustness} (see \nameref{sec:robustness}).

\section{Experiments}
\label{sec:experiments}
We test our claims on synthetic data with known effects and on the ACSIncome task \citep{ding2021retiring} under geographic shift (details in Appendix~\ref{app:experiments}).

\subsection{Synthetic Data}
\label{sec:experiments_synthetic}
Consider a bank setting credit limits $Y$ based on sex $X$, age $Z$, and income $W$. It must avoid disparate treatment, i.e., a direct effect of sex, and disparate impact through income, i.e., an indirect effect. Age differences between the sexes are spurious rather than discriminatory, so under BN the bank may use age, and the resulting spurious effect is permitted. We draw data from the linear special case of SCM~\eqref{eq:fairness-scm} with $U_{XZ}\sim\mathrm{Uniform}(20,60)$, $\xi=40$,
$(\alpha_X,\alpha_Z){=}(5,0.5)$, $(\beta_X,\beta_Z,\beta_W){=}(5,1,2)$, and Gaussian noises with mean $0$
and variance $10$, so that $x\textit{-DE}=5$, $x\textit{-IE}=-10$, and
$x\textit{-SE}=-40$ ($TV=55$), using 25 seeds of $n=25\,000$ samples (70:30 split).
We compare the following predictors:
\begin{itemize}
    \item \textbf{OLS}: least squares on $(X, Z, W)$, without fairness constraints;
    \item \textbf{FTU}: least squares after dropping $X$;
    \item \textbf{s-FTU}: form~(i), a function of $Z$ alone;
    \item \textbf{Resid}: form~(ii), with estimated $\hat\alpha_X$;
    \item \textbf{DP}: penalized for the total variation $TV$;
    \item \textbf{CLP}: the Causal Lagrange Predictor (Definition~\ref{def:causal_lagrange}).
\end{itemize}
For DP and CLP, $\lambda$ minimizes the fairness violation subject to a validation MSE of at most $\kappa=5$ times that of OLS. Effects are computed at the true mechanism, and a predictor is \emph{admissible in-sample} if both $95\%$ CIs cover~$0$.
\begin{table}[t]
\caption{Synthetic Data Results. Means over 25 seeds (95\% CIs in Appendix~\ref{app:e1_extra}).}
    \label{tab:e1_source_summary}
    \begin{center}
    \small
    \begin{tabular}{lrrrrc}
        \toprule
        Predictor & $TV$ & $x$-DE & $x$-IE & MSE & Adm. \\
        \midrule
        OLS   & 55.01 &  5.02 & -10.00 & 10.02 & \xmark \\
        DP    & 48.24 & -1.74 & -10.00 & 21.46 & \xmark \\
        FTU   & 53.74 &  0.00 & -10.80 & 11.60 & \xmark \\
        s-FTU & 50.45 &  0.00 &   0.00 & 67.10 & \cmark \\
        Resid & 50.47 &  0.00 &  -0.01 & 27.04 & \cmark \\
        CLP   & 47.65 &  1.84 &  -4.17 & 37.55 & \xmark \\
        \bottomrule
    \end{tabular}
    \end{center}
\end{table}
\paragraph{Source Admissibility}
Only s-FTU and Resid are consistent with admissibility (Table~\ref{tab:e1_source_summary}); the
indirect effect of Resid ($-0.01$, 95\% CI $[-0.10, 0.07]$) reflects only the
estimation error in $\hat\alpha_X$. Resid is far more accurate than s-FTU ($27.0$
vs.\ $67.1$), and the gap of $40.1$ matches the price of full invariance
$\beta_W^2\mathrm{Var}(U_W)=40$ (Proposition~\ref{prop:frontier}(iv), whose least-squares constants equal $\beta_W$ and $\mathrm{Var}(U_W)$ in the linear case). Within the budget, neither penalized predictor is admissible. DP leaves the indirect effect unchanged, and CLP becomes admissible only in the strong-penalty limit (Corollary~\ref{cor:lagrange_admissibility}; penalty path in Appendix~\ref{app:e1_extra}).
\begin{figure}[t!]
    \centering
    \includegraphics[width=0.55\linewidth]{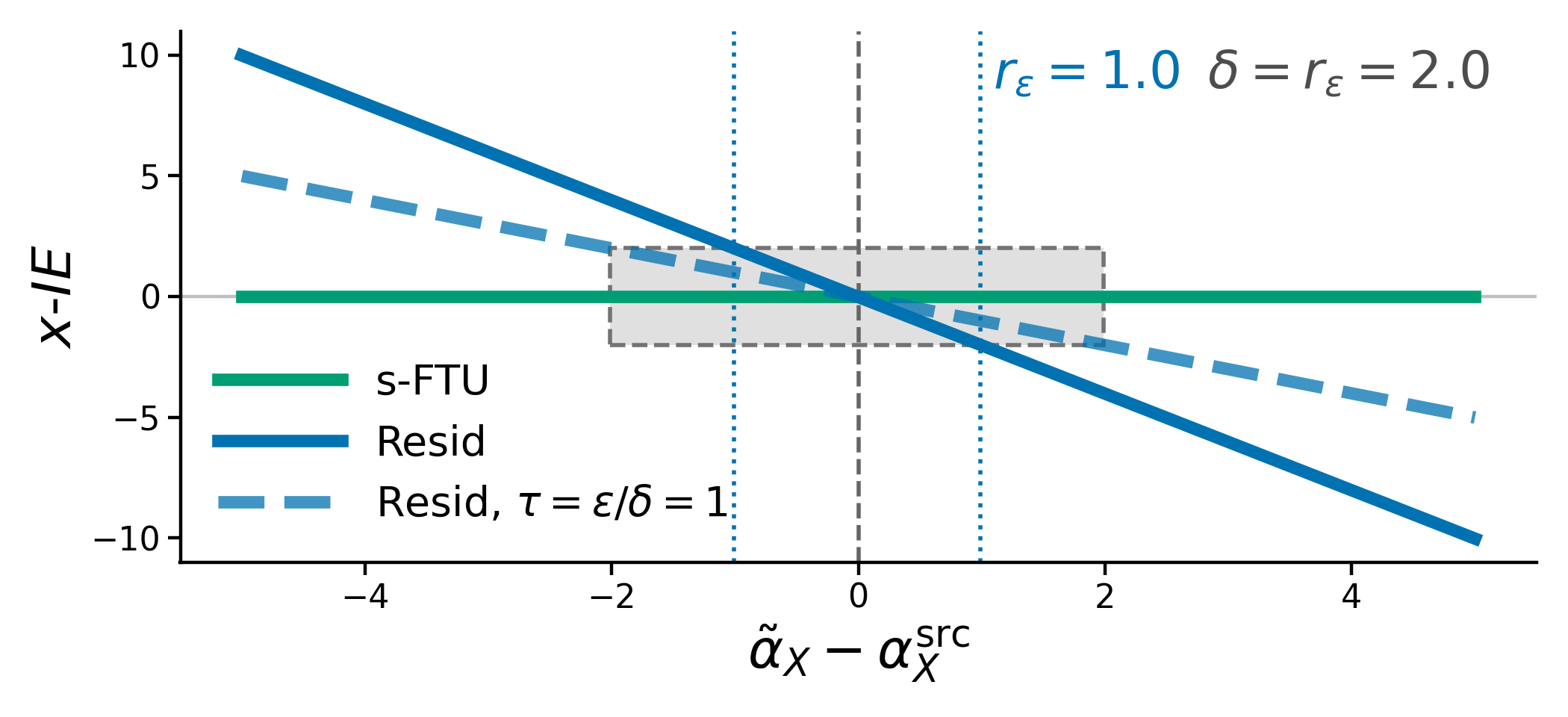}\\[2pt]
    \includegraphics[width=0.45\linewidth]{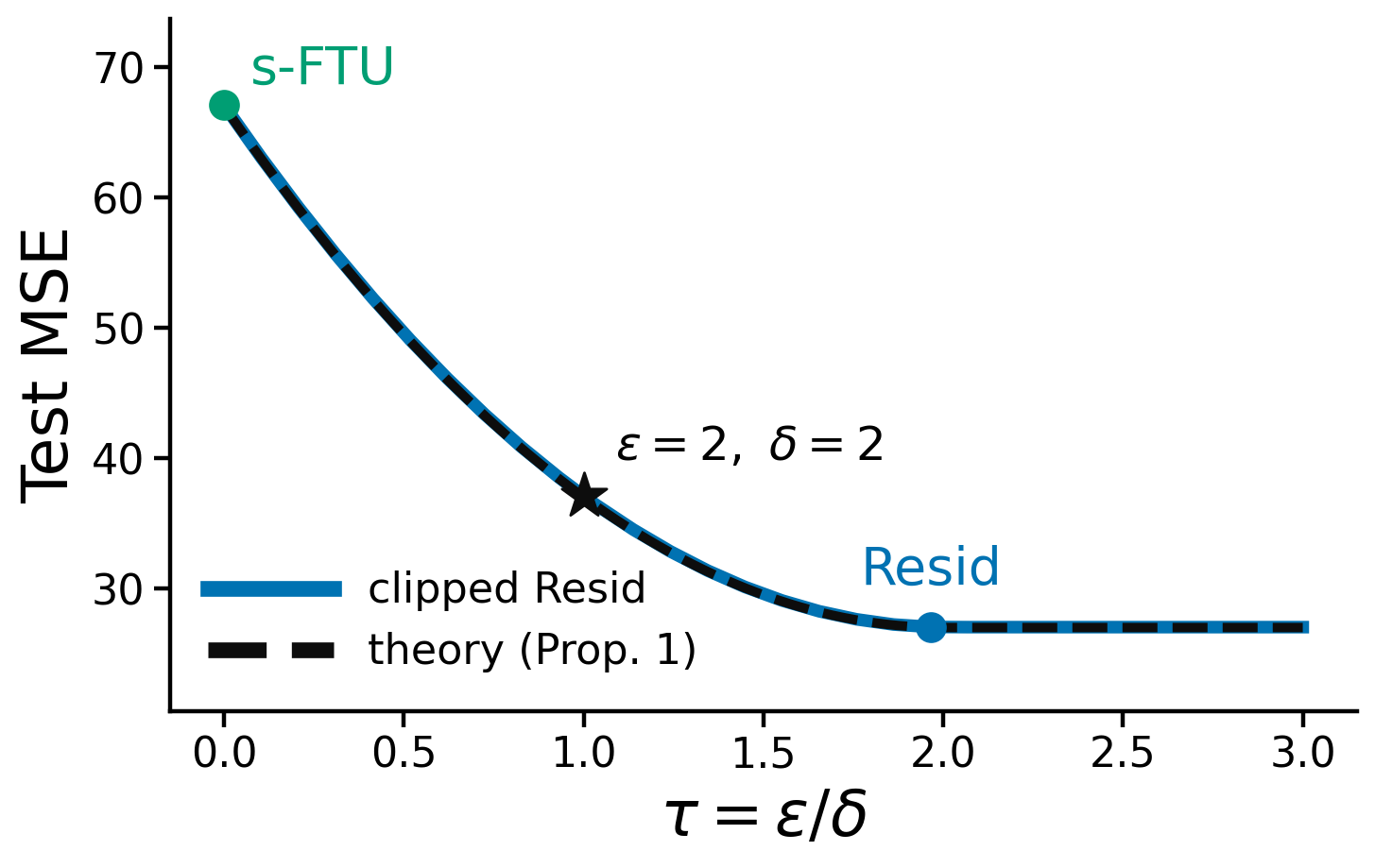}
    \caption{Results for $(\varepsilon,\delta)=(2,2)$. Top: $x$-IE vs.\
    $\alpha_X$-shift; box: $|x\textit{-IE}|\le\varepsilon$ within $\pm\delta$. Bottom:
    test MSE of Resid$_\tau$ vs.\ $\tau$ and Proposition~\ref{prop:frontier}~(dashed).}
    \label{fig:e3_e4}
\end{figure}

\paragraph{Shift and Frontier}
By Theorem~\ref{thm:fic}, source predictors are affected only by shifts in
$\bar\alpha_X$, which equals $\alpha_X$ here, so we report these. We require $\varepsilon$-admissibility with
$\varepsilon=2$ for all shifts within $\delta=2$, which by
Proposition~\ref{prop:frontier} holds if and only if
$|\hat\beta_{W^*}|\le\tau=\varepsilon/\delta=1$. Since $|\beta_W|=2$, Resid must be
clipped, giving Resid$_\tau$. In Figure~\ref{fig:e3_e4} (top), s-FTU is invariant, while Resid loses exact admissibility under any shift in $\alpha_X$. Its violation grows linearly and leaves the tolerance at its radius $r_\varepsilon=1.0$ (Corollary~\ref{cor:radius}), half the budget. Resid$_\tau$ instead stays within $\pm\varepsilon$ up to $r_\varepsilon=\delta=2.0$. In Figure~\ref{fig:e3_e4} (bottom), its test MSE follows the frontier across all $\tau$, and the guarantee costs $10.1$ over Resid ($37.1$ vs.\ $27.0$, predicted $10$), a quarter of the cost of s-FTU.

\paragraph{Nonlinear Mediator}
To test our results beyond linearity, we let the effect of sex on income vary with age, $g(x,z)=\alpha_X x+\alpha_Z z+\gamma\,x(z-z_c)$ with $\gamma=0.1$ and $z_c=40$, and draw all noises from Laplace instead of Gaussian distributions (other parameters as before, details in Appendix~\ref{app:nonlinear_sim}). The effect of sex on income then ranges from $3$ at age $20$ to $7$ at age $60$, with $\bar\alpha_X=4$ in the baseline group.

On the source, Resid is admissible if it subtracts $\bar\alpha_X$, estimated nonparametrically ($x$-IE $=0.01$, Table~\ref{tab:nonlinear_source}). Subtracting the OLS coefficient of $X$ instead leaves an indirect effect of $1.97$, because OLS ignores that the effect varies with age.

\begin{figure*}[t]
    \centering
    \includegraphics[width=\textwidth]{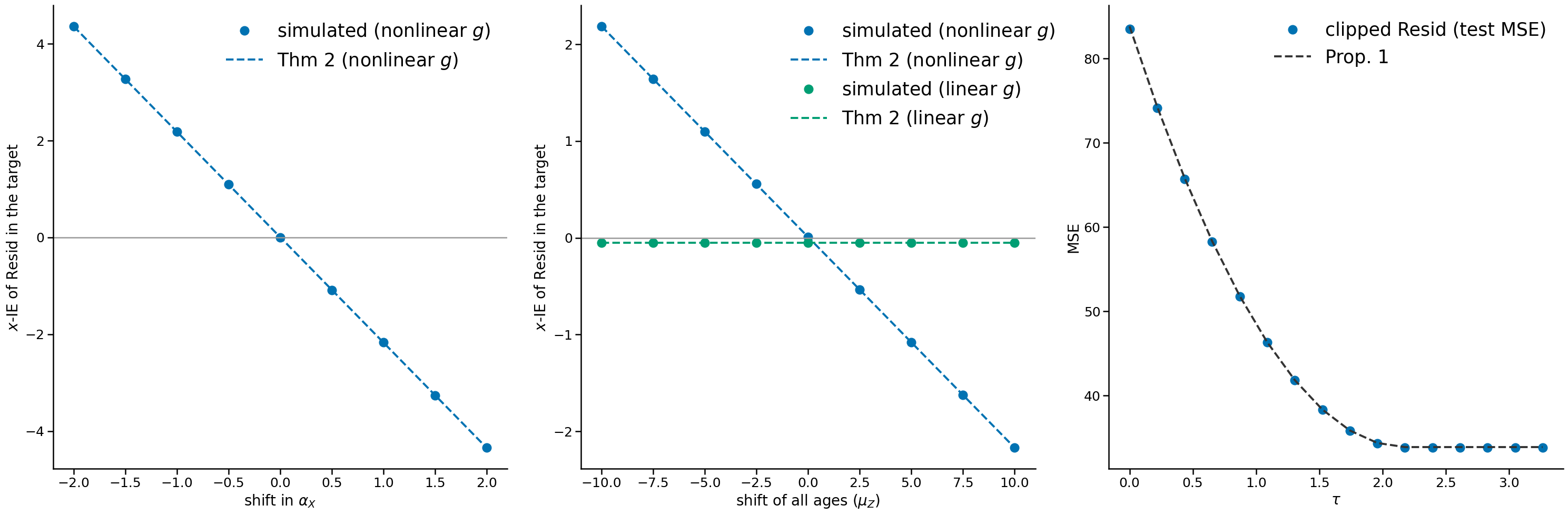}
    \caption{Nonlinear Mediator. Left: $x$-IE under shifts in $\alpha_X$. Middle: $x$-IE under composition shifts. Right: frontier of Resid$_\tau$.}
    \label{fig:nonlinear}
\end{figure*}

Under shift, the indirect effect of the frozen Resid matches Theorem~\ref{thm:fic}(ii), both when the mechanism changes ($\alpha_X$) and when only the age distribution changes (Figure~\ref{fig:nonlinear}). The latter breaks admissibility only for the nonlinear mediator, not for a linear one (Remark~\ref{rem:composition}).

Finally, the test MSE of the clipped predictors matches Proposition~\ref{prop:frontier} (Figure~\ref{fig:nonlinear}). Its constant $\beta^{\mathrm{LS}}_{W^*}=2.17$ now differs from the structural $\beta_W=2$, as predicted.

\begin{table}[t]
    \centering
    \begin{tabular}{lcc}
        \toprule
        Residualization with & Estimate of $\bar\alpha_X$ & $x$-IE \\
        \midrule
        Nonparametric $\hat{\bar\alpha}_X$ & $4.00$ & $0.01$ \\
        OLS coefficient $\hat\alpha_X$     & $4.99$ & $1.97$ \\
        \midrule
        True $\bar\alpha_X$                & $4.00$ & $0$ \\
        \bottomrule
    \end{tabular}
    \caption{Nonlinear Mediator, Source Results. Means over 10 seeds.}
    \label{tab:nonlinear_source}
\end{table}

\subsection{Real-World Case Study}
\label{sec:experiments_real}
A real-world counterpart of the synthetic setting is an income-prediction model trained in California and deployed in other states, where the mechanisms linking sex, education, and income differ, so a model that is fair in California may not remain fair elsewhere. We use the 2018 ACSIncome data of the US Census Bureau \citep{ding2021retiring} with $X$ sex, $Z$ age, $W$ years of education, and $Y$ log annual income (effects in log points, $0.01\approx1\%$ of income). California predictors are fit on 25 random subsamples of $n=50{,}000$ (70:30 split). All other states serve as targets (full samples), with $\kappa=5$. FCI \citep{spirtes2000causation} with temporal ordering yields an SFM-consistent graph without an $X$--$Z$ edge, suggesting a negligible spurious path.

\paragraph{Source Admissibility}
As before, s-FTU and Resid are admissible, and the latter is more accurate (held-out MSE $1.16$ vs.\ $1.33$). Here, however, penalties cost little in accuracy, so both penalized predictors converge towards their strong-penalty limits within $\kappa\leq5$. Thus, CLP becomes admissible and coincides with s-FTU, as expected with a negligible spurious path, while DP removes the aggregate disparity ($TV=0.00$) yet retains a direct effect ($0.042$) and an indirect effect ($0.048$) (Table~\ref{tab:real_admissibility_full}, Appendix~\ref{app:real_source_extra}). As in the synthetic experiments, DP thus satisfies demographic parity by trading effects against each other rather than removing them.

\begin{figure*}[t]
    \centering
    \includegraphics[width=\textwidth]{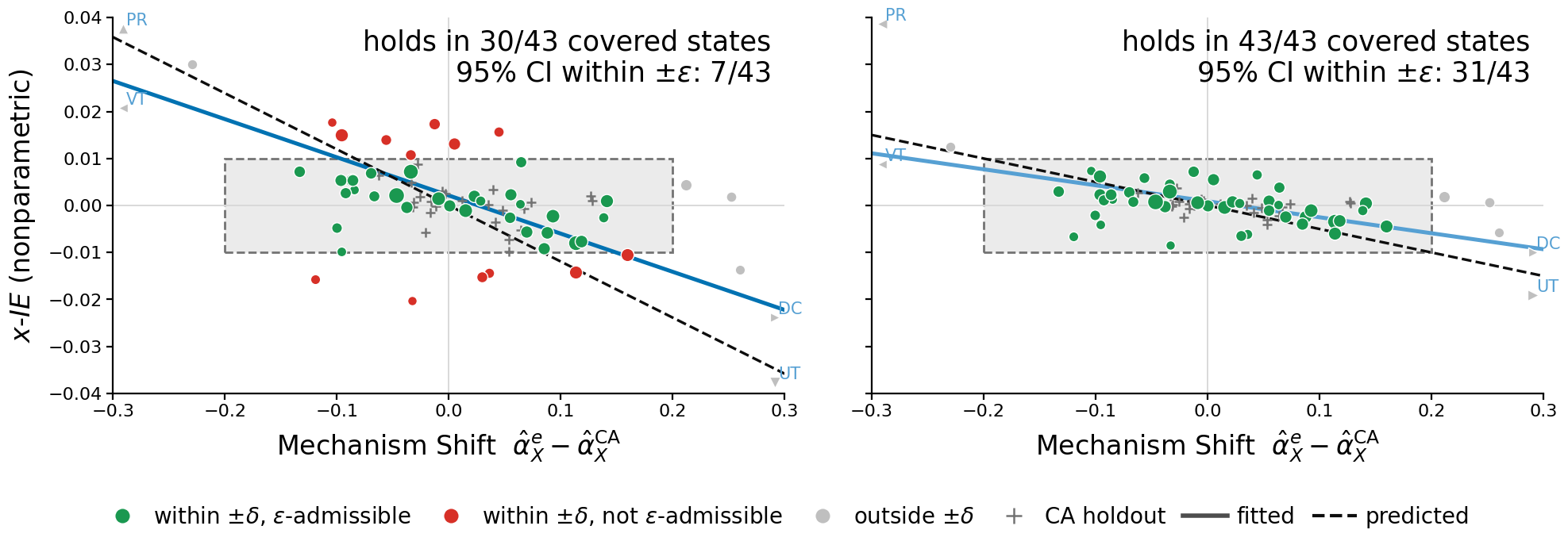}
    \caption{California Predictors across All Other States. Each point is a state's
    indirect effect against its shift $\Delta\hat\alpha_X^e$. Box:
    $|x\textit{-IE}|\le\varepsilon=0.01$ within $\pm\delta=0.2$; solid: fitted line;
    dashed: predicted by Theorem~\ref{thm:fic}(ii); crosses: California controls.
    Left: Resid; right: Resid$_\tau$, $\tau=\varepsilon/\delta$. No violation is
    significant at level 95\%.}
    \label{fig:real_cross_state}
\end{figure*}

\paragraph{Transfer}
To avoid correlated estimation errors, the shift
$\Delta\hat\alpha_X^e=\hat\alpha_X^e-\hat\alpha_X^{\mathrm{CA}}$ is estimated
linearly on one half of each target state and the indirect effect nonparametrically
on the other. Since finite samples never reproduce a mechanism exactly, held-out
California data processed identically serve as a negative control and lie near the
origin. Across states, regressing Resid's indirect effect on the shift gives a
slope of $-0.081$ (95\% CI $[-0.098,-0.064]$), or $-0.112$ after correcting for
measurement error in the estimated shift (Appendix~\ref{app:real_slopes}), close to
the slope $-\hat\beta_{W^*}=-0.119$ predicted by Theorem~\ref{thm:fic}(ii). We
require $|x\textit{-IE}|\le\varepsilon=0.01$ for all states whose education gap
between the sexes differs from California's by at most $\delta=0.2$ years, fixed in advance. As Figure~\ref{fig:real_cross_state} shows, Resid (radius $0.084$) meets the requirement in 30 of the 43 covered states, Resid$_\tau$ (radius $\varepsilon/\tau=\delta=0.2$) in all 43; with the 95\% interval inside $\pm\varepsilon$, the counts are 7 and 31. Neither violates it significantly, and the guarantee of Resid$_\tau$ costs $0.058$ in test MSE (about $5\%$), a third of the price of full invariance (full results in Appendix~\ref{app:real_extra}).
\paragraph{Robustness to SFM Violations}
\label{sec:robustness}
Our theoretical results are population statements, and unmeasured confounding or selection only matter for the predictors' guarantees when estimating $\bar\alpha_X$ from data.  The predictor's direct effect is always $\hat\beta_X$, and whether its indirect effect vanishes depends on the data only through the estimated education gap, which does not involve income. Confounding between education and income, e.g.\ through ability, thus leaves the guarantees unaffected. Only confounding into education can bias the estimate, by some $\eta_W$, giving an indirect effect $\hat\beta_{W^*}\eta_W$. Since sex is assigned at birth, sex--education dependence beyond age can only arise through selection, and age--education confounding biases the estimate only if sex and age are dependent, while FCI finds no $X$--$Z$ edge. A remaining bias would have to exceed the radius of $0.084$ years to break the guarantee at $\varepsilon=0.01$. Selection matters more. The ACSIncome filters create almost the entire sex gap in schooling. Among working adults, women have about $0.4$ more years of schooling than men, whereas among all adults aged 17+, the gap is essentially zero ($\eta_S\approx-0.4$, bootstrap SE $\approx0.01$), mainly through the employment filter. For working adults, the target population of an income model, our results hold as reported. For all adults, Theorem~\ref{thm:fic} predicts an indirect effect of $\hat\beta_{W^*}\eta_S\approx0.119\cdot(-0.4)\approx-0.05$, and re-residualizing with the all-adult gap would restore admissibility. As female employment differs across states, part of the cross-state shifts reflects selection, so our transfer results concern working adults in each state (Appendix~\ref{app:robustness}).

\paragraph{Practical Implications}
A deployer can proceed as follows. First, set the tolerance $\varepsilon$ from legal requirements and verify source-admissibility. Second, compare the predictor's radius $\varepsilon/|\hat\beta_{W^*}|$ with the plausible drift $\delta$ of $\bar\alpha_X$, calibrated from its variation across past or related environments, which requires no outcome labels. Third, if $\delta$ exceeds the radius, clip the coefficient to $\varepsilon/\delta$,
which reduces to s-FTU if no violation is tolerated ($\varepsilon=0$).

\section{Conclusion}
We give, to our knowledge, the first framework for when path-specific causal fairness survives distribution shift, formalized through causal invariance classes.
For additive-noise mediators, every admissible predictor discards the mediator (s-FTU) or removes the average influence of the sensitive attribute on it (residualization). The former stay admissible under every mechanism shift, the latter only while this average effect is preserved, which can fail through a change in population composition alone. Relaxing exact admissibility yields an invariance-accuracy frontier with the exact price of full invariance and a computable invariance radius. Experiments confirm these predictions.

\textbf{Limitations}~~Our results assume the SFM with an additive-noise mediator and affine predictors. The mediator-discarding side already holds nonparametrically (Remark~\ref{rem:nonparametric}), but residualization relies on additivity, and extending it to non-additive mediators and nonlinear predictors remains open. In practice, the guarantees are only as good as the estimate of $\bar\alpha_X$, which can be biased by confounding into the mediator or by selection of the training sample.

\bibliography{references}

\clearpage
\appendix

\section*{Appendices}
Appendix~\ref{app:derivation} derives the closed-form $x$-specific effects and proves the results of Section~4, including the analysis of prior methods, the penalty limit, and the spurious effect under shift (Appendix~\ref{app:spurious_shift}). Appendix~B contains the proofs for Section~\ref{sec:invariance} and relates invariance classes to transportability (Appendix~\ref{app:transportability}). Appendix~C gives experimental details and additional results for the synthetic, nonlinear, and real-data experiments, discusses re-residualization in the target, and analyzes robustness to confounding and selection (Appendix~\ref{app:robustness}).
\section{Derivation of the $x$-specific Effects}\label{app:derivation}
We first recall the $x$-specific effects.
\defxspecificeffects*
Further, recall SCM~\eqref{eq:fairness-scm} with linear outcome,
\begin{align*}
X &:= \mathds{1}\{U_{XZ} > \xi\},\\
Z &:= U_{XZ} + U_Z,\\
W &:= g(X,Z) + U_W,\\
Y &:= \beta_X X + \beta_Z Z + \beta_W W + U_Y,
\end{align*}
with mutually independent exogenous variables $\mathbf{U}=\{U_{XZ},U_Z,U_W,U_Y\}$ of arbitrary distribution with finite second moments, and a measurable $g$ with $\mathbb{E}[g(X,Z)^2]<\infty$.\\
We can compute the $x$-specific effects in this setting from observational quantities. Identification under the SFM is established by \citet{zhang2018fairness,plecko_causal_2024}. Here we tailor it to the SCM~\eqref{eq:fairness-scm} to obtain the closed-form expressions used throughout. For this purpose, we rely on the following axioms of structural counterfactuals, restriction rules and the do-calculus \citep{pearl_causality_2009}.
\paragraph{Axioms and rules of structural counterfactuals and do-calculus}
\begin{definition}[Consistency]
For any endogenous variables $X,Y\in \bm{V}$ in a causal model,
\begin{equation*}
X(u)=x \;\implies\; Y(u)=Y_x(u).
\end{equation*}
That is, if $X(u)$ naturally attains the value $x$, then the observed outcome $Y(u)$ equals the potential outcome $Y_x(u)$ under the intervention $do(X=x)$. $U=u$ refers to a specific experimental unit in this case. In other words, one might say it refers to a specific observation in the data.
\end{definition}

\begin{definition}[Composition]
For any endogenous variables $X,W,Y\in \bm{V}$ in a causal model,
\begin{equation*}
W_x(u)=w \;\implies\; Y_{x,w}(u)=Y_x(u).
\end{equation*}
In words, if under the intervention $do(X=x)$ the variable $W$ attains the value $w$, then the additional intervention $do(W=w)$ does not change the outcome. Again, $U=u$ refers to a specific experimental unit in this case.
\end{definition}
\begin{definition}[Exclusion Restriction]
For any endogenous variable $Y\in\bm{V}$, let $Z \subset \bm{V}$ be a set of variables disjoint from $pa(Y)$. Then
\begin{equation*}
Y_{pa(Y)}(u)=Y_{pa(Y),z}(u).
\end{equation*}
Thus, once the parents of $Y$ are fixed by intervention, additional interventions on non-parent variables do not affect $Y$.
\end{definition}
\begin{definition}[Independence Restriction]
Let $Z_1,\dots,Z_k$ be nodes in $\bm{V}$ that are not connected to $Y \in \bm{V}$ via paths consisting only of exogenous variables. Then, conditional on its parents, $Y$ is independent of variables not connected to it through exogenous paths in the causal graph:
\begin{equation*}
Y_{pa(Y)} \Indep \{Z_{1,pa(Z_1)},\dots,Z_{k,pa(Z_k)}\}.
\end{equation*}
\end{definition}
Once the parents of $Y,Z_1,\dots,Z_k\in\bm{V}$ are fixed by intervention and $Y$ does not share a common unobserved confounder with any of $Z_1,..,Z_k$, they become independent of each other. 
\begin{definition}[Rule 2 of the do-calculus (Action/Observation Exchange)]
\begin{equation*}
P(y_{x,z} \mid  w) = P(y_x \mid  z, w)
\end{equation*}
if $(Y \Indep Z \mid X,W)_{G_{\overline{X},\underline{Z}}}$. That is, in the graph where incoming edges into $X$ and outgoing edges from $Z$ are removed, $Y$ is d-separated from $Z$ given $X$ and $W$ under our interventions $do(X=x)$ and $do(Z=z)$.
\end{definition}
Although the do-calculus usually is stated in combination with the other rules, we leave them out here for brevity as we only need rule 2 for our derivations. With these further preliminaries introduced, we can now move on towards deriving the $x\textit{-}$specific effects.
\paragraph{Direct effect}
In this and the following paragraphs, we treat the transformed feature $W'$ as the mediator node of the augmented SFM
(with parents $\{W, X\}$), so that the $x$-specific effects decompose $X$'s influence
on $\hat{Y}$ into a direct effect $X \to \hat{Y}$ and an indirect effect through $W'$.
Throughout the appendix, $W'_{x,z} = aW_{x,z} + bx + c$ denotes the feature under intervention. Additionally, without loss of generality, we will set $\hat{\beta}_0=0$.
Starting from the definition,
\begin{align*}
x\textit{-}&DE_{x_0,x_1}(\hat{y} \mid x_0) = \mathbb{E}[\hat{Y}_{x_1, W'_{x_0}} \mid x_0] - \mathbb{E}[\hat{Y}_{x_0} \mid x_0]\\
&=\int_{\hat{y}}\hat{y}\big(P(\hat{y}_{x_1,W'_{x_0}}\mid x_0)-P(\hat{y}_{x_0}\mid x_0)\big)\,d\hat{y}.
\end{align*}
Conditioning on $Z$ and $W'$ and applying the composition axiom,
\begin{align*}
&=\int_{\hat{y}}\hat{y}\int_{w',z}\big(P(\hat{y}_{x_1,w',z}\mid x_0,z,w'_{x_0,z})\\
&\quad-P(\hat{y}_{x_0,w',z}\mid x_0,z,w'_{x_0,z})\big)P(w'_{x_0,z}\mid x_0,z)P(z\mid x_0)\,d\hat{y}\,dw'\,dz.
\end{align*}
Applying the independence restriction, we get
\begin{align*}
&=\int_{\hat{y}}\hat{y}\int_{w',z}\big(P(\hat{y}_{x_1,w',z})-P(\hat{y}_{x_0,w',z})\big)\\
&\quad\times P(w'_{x_0,z})P(z\mid x_0)\,d\hat{y}\,dw'\,dz.
\end{align*}
Since all parents of $\hat{Y}$ are now fixed by intervention, intervening coincides with conditioning on them under the SFM, and Rule 2 of the do-calculus applies,
\begin{align*}
&=\int_{\hat{y}}\hat{y}\int_{w',z}\big(P(\hat{y}\mid x_1,w',z)-P(\hat{y}\mid x_0,w',z)\big)\\
&\quad\times P(w'\mid x_0,z)P(z\mid x_0)\,d\hat{y}\,dw'\,dz.
\end{align*}
Reordering the integrals and evaluating the inner expectation,
\begin{align*}
&=\int_{w',z}P(w'\mid x_0,z)P(z\mid x_0)\\
&\quad\times\big(\mathbb{E}[\hat{Y}\mid x_1,w',z]-\mathbb{E}[\hat{Y}\mid x_0,w',z]\big)\,dw'\,dz.
\end{align*}
For the predictor, $\mathbb{E}[\hat{Y}\mid x,w',z] = \hat{\beta}_X x + \hat{\beta}_Z z + \hat{\beta}_{W'} w'$, so the difference between $x_1\text{ and } x_0$ at fixed $(w',z)$ leaves only the direct term: $\mathbb{E}[\hat{Y}\mid x_1,w',z]-\mathbb{E}[\hat{Y}\mid x_0,w',z] = \hat{\beta}_X$, independent of $(w',z)$. It therefore factors out, and since the remaining density integrates to one,
\begin{align*}
x\textit{-DE}_{x_0,x_1}(\hat{y} \mid x_0) = \hat{\beta}_X.
\end{align*}
Note that the x\textit{-}specific direct effect with respect to $Y$ is given by $\beta_X$ following the same logic. The same steps apply to the indirect and spurious effect as well.
\paragraph{Indirect effect}
Starting from the definition,
\begin{align*}
x\textit{-}&IE_{x_1,x_0}(\hat{y} \mid x_0) = \mathbb{E}[\hat{Y}_{x_1, W'_{x_0}} \mid x_0] - \mathbb{E}[\hat{Y}_{x_1} \mid x_0]\\
&=\int_{\hat{y}}\hat{y}\big(P(\hat{y}_{x_1, W'_{x_0}} \mid x_0)-P(\hat{y}_{x_1} \mid x_0)\big)\,d\hat{y}.
\end{align*}
Conditioning on $Z$ and $W'$ and applying the composition axiom,
\begin{align*}
&=\int_{\hat{y}}\hat{y}\int_{w',z}\big(P(\hat{y}_{x_1,w',z}\mid x_0,w'_{x_0,z},z)P(w'_{x_0,z}\mid x_0,z)\\
&\quad-P(\hat{y}_{x_1,w',z}\mid x_0,w'_{x_1,z},z)P(w'_{x_1,z}\mid x_0,z)\big)\\
&\quad\times P(z\mid x_0)\,d\hat{y}\,dw'\,dz.
\end{align*}
Applying the independence restriction,
\begin{align*}
&=\int_{\hat{y}}\hat{y}\int_{w',z}P(\hat{y}_{x_1,w',z})\big(P(w'_{x_0,z})-P(w'_{x_1,z})\big)\\
&\quad\times P(z\mid x_0)\,d\hat{y}\,dw'\,dz.
\end{align*}
Applying rule 2 of the do-calculus,
\begin{align*}
&=\int_{\hat{y}}\hat{y}\int_{w',z}P(\hat{y}\mid x_1,w',z)\big(P(w'\mid x_0,z)-P(w'\mid x_1,z)\big)\\
&\quad\times P(z\mid x_0)\,d\hat{y}\,dw'\,dz.
\end{align*}
Reordering the integrals and evaluating the inner expectation,
\begin{align*}
&=\int_{z}P(z\mid x_0)\int_{w'}\big(P(w'\mid x_0,z)-P(w'\mid x_1,z)\big)\\
&\quad\times\mathbb{E}[\hat{Y}\mid x_1,w',z]\,dw'\,dz.
\end{align*}
Since $\mathbb{E}[\hat{Y}\mid x_1,w',z]$ is affine in $w'$ with slope $\hat{\beta}_{W'}$ and the density difference integrates to zero over $w'$, only the $w'$-linear term survives:
\begin{align*}
&=\hat{\beta}_{W'}\int_{z}P(z\mid x_0)\big(\mathbb{E}[W'\mid x_0,z]-\mathbb{E}[W'\mid x_1,z]\big)\,dz.
\end{align*}
Under SCM~\eqref{eq:fairness-scm}, the conditional mean of the transformed mediator is
\begin{align*}
\mathbb{E}[W'\mid x,z] = a\,g(x,z) + bx + a\,\mathbb{E}[U_W] + c,
\end{align*}
so that
\begin{align*}
\mathbb{E}[W'\mid x_0,z]-\mathbb{E}[W'\mid x_1,z] = -\big(a\,(g(x_1,z)-g(x_0,z)) + b\big).
\end{align*}
Integrating over $P(z\mid x_0)$,
\begin{align*}
x\textit{-IE}_{x_1,x_0}(\hat{y} \mid x_0) &= -\hat{\beta}_{W'}\int_{z}P(z\mid x_0)\big(a\,(g(x_1,z)-g(x_0,z)) + b\big)\,dz\\
&= -\hat{\beta}_{W'}\,(a\bar\alpha_X + b),
\end{align*}
with $\bar\alpha_X = \mathbb{E}[g(x_1,Z)-g(x_0,Z)\mid x_0]$, which equals $\alpha_X$ in the linear special case. Note that the $x$-specific indirect effect with respect to $Y$ is given by $-\beta_W\bar\alpha_X$ instead, as we do not rely on the transformed $W'$ in this case.

\paragraph{Spurious effect}
Starting from the definition,
\begin{align*}
x\textit{-}&SE_{x_1,x_0}(\hat{y}) = \mathbb{E}[\hat{Y}_{x_1} \mid x_0] - \mathbb{E}[\hat{Y}_{x_1} \mid x_1]\\
&=\int_{\hat{y}}\hat{y}\big(P(\hat{y}_{x_1}\mid x_0)-P(\hat{y}_{x_1}\mid x_1)\big)\,d\hat{y}
\end{align*}
Conditioning on $Z$ and $W'$ and applying the composition axiom,
\begin{align*}
&=\int_{\hat{y}}\hat{y}\int_{w',z}P(\hat{y}_{x_1,w',z}\mid x_0,w'_{x_1,z},z)\,P(w'_{x_1,z}\mid x_0,z)P(z\mid x_0)\\
&\quad-\big(P(\hat{y}_{x_1,w',z}\mid x_1,w'_{x_1,z},z)\,P(w'_{x_1,z}\mid x_1,z)P(z\mid x_1)\big)\\
&d\hat{y}\,dw'\,dz
\end{align*}
Applying the independence restriction,
\begin{align*}
&=\int_{\hat{y}}\hat{y}\int_{w',z}P(\hat{y}_{x_1,w',z})\,P(w'_{x_1,z})\\
&\quad\times\big(P(z\mid x_0)-P(z\mid x_1)\big)\,d\hat{y}\,dw'\,dz
\end{align*}
Applying rule 2 of the do-calculus,
\begin{align*}
&=\int_{\hat{y}}\hat{y}\int_{w',z}P(\hat{y}\mid x_1,w',z)\,P(w'\mid x_1,z)\\
&\quad\times\big(P(z\mid x_0)-P(z\mid x_1)\big)\,d\hat{y}\,dw'\,dz
\end{align*}
Marginalizing out $W'$,
\begin{align*}
&=\int_{\hat{y}}\hat{y}\int_{z}P(\hat{y}\mid x_1,z)\big(P(z\mid x_0)-P(z\mid x_1)\big)\,d\hat{y}\,dz
\end{align*}
Reordering and evaluating the inner expectation,
\begin{align*}
&=\int_{z}\big(P(z\mid x_0)-P(z\mid x_1)\big)\,\mathbb{E}[\hat{Y}\mid x_1,z]\,dz.
\end{align*}
Here, the conditional mean of the predictor is
\begin{align*}
\mathbb{E}[\hat{Y}\mid x_1,z] = \hat{\beta}_Z z + \hat{\beta}_{W'}\,a\,g(x_1,z) + \text{const},
\end{align*}
where the constant collects all terms not depending on $z$. As the density difference integrates to zero over $z$, the constant cancels and
\begin{align*}
&=\hat{\beta}_Z\big(\mathbb{E}[Z\mid x_0]-\mathbb{E}[Z\mid x_1]\big)\\
&\quad+\hat{\beta}_{W'}\,a\,\big(\mathbb{E}[g(x_1,Z)\mid x_0]-\mathbb{E}[g(x_1,Z)\mid x_1]\big).
\end{align*}
With $\Delta_Z$ and $\Delta_g$ as defined in Section~4, hence
\begin{align*}
x\textit{-SE}_{x_1,x_0}(\hat{y}) = -\big(\hat{\beta}_Z\,\Delta_Z + \hat{\beta}_{W'}\,a\,\Delta_g\big).
\end{align*}
In the linear special case, $\Delta_g=\alpha_Z\Delta_Z$, and with $U_{XZ}\sim\mathrm{Uniform}(l,u)$ and $\xi=\tfrac12(l+u)$, $\Delta_Z=\tfrac12(u-l)$, which recovers
\begin{align*}
x\textit{-SE}_{x_1,x_0}(\hat{y}) = -\tfrac{1}{2}(u-l)\big(\hat{\beta}_Z + \hat{\beta}_{W'}\,a\,\alpha_Z\big).
\end{align*}
Note that the derivation follows the same steps as for the causal explanation formula \citep{zhang2018fairness} or the causal fairness analysis framework \citep{plecko_causal_2024}, but in a continuous setting and applied directly to $\hat{Y}$. Also, the $x$-specific spurious effect with respect to $Y$ is given by $-\big(\beta_Z\Delta_Z+\beta_W\Delta_g\big)$.\\
We will now also show that the $TV$ indeed decomposes into the quantity stated at the end of Definition \ref{def:x_specific_effects}.
\paragraph{Decomposition of the TV}
The $TV$ measure with respect to $Y$ and sensitive attribute $X$ is given by
\begin{align*}
    \textit{TV}_{x_0,x_1}(y)&=\mathbb{E}[Y\mid x_1] - \mathbb{E}[Y\mid x_0]\\
    &=\int_{y}y\big(P(y\mid x_1)-P(y\mid x_0)\big)\,dy.
\end{align*}
Conditioning on $W$ and $Z$ and applying the consistency axiom,
\begin{align*}
    &= \int_{y}y\int_{w,z}\big(P(y_{x_1,w,z}\mid x_1,w_{x_1,z},z)P(w_{x_1,z}\mid x_1,z)P(z\mid x_1)\\
    &\quad-P(y_{x_0,w,z}\mid x_0,w_{x_0,z},z)P(w_{x_0,z}\mid x_0,z)P(z\mid x_0)\big)\,dy\,dw\,dz.
\end{align*}
Applying the independence restriction,
\begin{align*}
    &= \int_{y}y\int_{w,z}\big(P(y_{x_1,w,z})P(w_{x_1,z})P(z\mid x_1)\\
    &\quad-P(y_{x_0,w,z})P(w_{x_0,z})P(z\mid x_0)\big)\,dy\,dw\,dz.
\end{align*}
As before, we apply rule 2 of the do-calculus to obtain
\begin{align*}
    &= \int_{y}y\int_{w,z}\big(P(y \mid x_1,w,z)P(w\mid x_1,z)P(z\mid x_1)\\
    &\quad-P(y \mid x_0,w,z)P(w \mid x_0,z)P(z\mid x_0)\big)\,dy\,dw\,dz.
\end{align*}
Reordering and evaluating the inner expectation,
\begin{align*}
    &= \int_{w,z}\Big(\mathbb{E}[Y \mid x_1,w,z]\,P(w\mid x_1,z)\,P(z\mid x_1)\\
    &\quad- \mathbb{E}[Y \mid x_0,w,z]\,P(w \mid x_0,z)\,P(z\mid x_0)\Big)\,dw\,dz.
\end{align*}
Under SCM~\eqref{eq:fairness-scm}, the conditional mean of the outcome is
\begin{align*}
\mathbb{E}[Y\mid x,w,z] = \beta_X x + \beta_Z z + \beta_W w + \mathbb{E}[U_Y].
\end{align*}
Integrating over $w$ replaces $w$ by $\mathbb{E}[W\mid x,z] = g(x,z) + \mathbb{E}[U_W]$, since $U_W$ is independent of $(X,Z)$. Integrating over $z$ then gives, for each $x$,
\begin{align*}
\int_{w,z}\mathbb{E}[Y \mid x,w,z]\,P(w\mid x,z)\,P(z\mid x)\,dw\,dz
= \beta_X x + \beta_Z\,\mathbb{E}[Z\mid x] + \beta_W\,\mathbb{E}[g(x,Z)\mid x] + \text{const},
\end{align*}
where the constant does not depend on $x$ and cancels in the difference. Hence
\begin{align*}
\textit{TV}_{x_0,x_1}(y) = \beta_X + \beta_Z\,\Delta_Z + \beta_W\big(\mathbb{E}[g(x_1,Z)\mid x_1]-\mathbb{E}[g(x_0,Z)\mid x_0]\big).
\end{align*}
Adding and subtracting $\mathbb{E}[g(x_1,Z)\mid x_0]$, the average mediator in group $x_0$ had $X$ been set to $x_1$, splits the last difference into two parts,
\begin{align*}
&\mathbb{E}[g(x_1,Z)\mid x_1]-\mathbb{E}[g(x_0,Z)\mid x_0]\\
&\quad= \big(\mathbb{E}[g(x_1,Z)\mid x_0]-\mathbb{E}[g(x_0,Z)\mid x_0]\big)\\
&\qquad+ \big(\mathbb{E}[g(x_1,Z)\mid x_1]-\mathbb{E}[g(x_1,Z)\mid x_0]\big)\\
&\quad= \bar\alpha_X + \Delta_g.
\end{align*}
The first part compares the same group under both values of $X$ and is the average effect $\bar\alpha_X$. The second compares both groups under the same value of $X$, so it only reflects their different distributions of $Z$, and equals $\Delta_g$.
so that
\begin{align*}
\textit{TV}_{x_0,x_1}(y) = \beta_X + \beta_W\bar\alpha_X + \beta_Z\Delta_Z + \beta_W\Delta_g.
\end{align*}
Comparing with the effects derived above, $x\textit{-DE}_{x_0,x_1}(y\mid x_0)=\beta_X$, $x\textit{-IE}_{x_1,x_0}(y\mid x_0)=-\beta_W\bar\alpha_X$ and $x\textit{-SE}_{x_1,x_0}(y)=-(\beta_Z\Delta_Z+\beta_W\Delta_g)$, we obtain
\begin{align*}
\textit{TV}_{x_0,x_1}(y) = x\textit{-DE}_{x_0,x_1}(y \mid x_0) - x\textit{-IE}_{x_1,x_0}(y \mid x_0) - x\textit{-SE}_{x_1,x_0}(y).
\end{align*}
Thus, the $TV$ measure decomposes into the $x$-specific direct, indirect and spurious effects. The same decomposition also holds with respect to $\hat{Y}$.
\subsection{Proof of the Characterization Theorem} \label{app:proof_theorem1}
Recall the definition of the characterization theorem:
\thmcharacterization*
\begin{proof}
By Appendix~\ref{app:derivation}, for
\begin{align*}
f_\theta(X,&Z,W') = \hat{\beta}_0 + \hat{\beta}_X X + \hat{\beta}_Z Z + \hat{\beta}_{W'} W'\\
& \text{with } W' = aW + bX + c,
\end{align*}
we have, since the intercept cancels in both effects,
\begin{align*}
    x\textit{-DE}_{x_0,x_1}(\hat{y}\mid x_0) &= \hat{\beta}_X,\\
    x\textit{-IE}_{x_1,x_0}(\hat{y}\mid x_0) &= -\hat{\beta}_{W'}(a\bar\alpha_X + b).
\end{align*}
Admissibility requires both to vanish, i.e.
\begin{equation*}
    \hat{\beta}_X = 0 \quad\text{and}\quad \hat{\beta}_{W'}(a\bar\alpha_X + b) = 0. \tag{$\ast$}
\end{equation*}
The first condition fixes $\hat{\beta}_X = 0$. The second is a product and vanishes iff
$\hat{\beta}_{W'} = 0$ or $a\bar\alpha_X + b = 0$. These two cases are therefore exhaustive.\\
\emph{Case 1: $\hat{\beta}_{W'} = 0$.} The transformed mediator drops out, leaving
$\hat{Y} = \hat{\beta}_Z Z$ (up to a constant), regardless of $a, b, c$. Together with $\hat{\beta}_X = 0$ this is form~(i), s-FTU.\\
\emph{Case 2: $\hat{\beta}_{W'} \neq 0$, so $a\bar\alpha_X + b = 0$.} If $a = 0$ then $b = 0$, so $W' = c$ is constant and the predictor again reduces to form~(i). Hence assume $a \neq 0$, for which the mediator is retained. Then $b = -a\bar\alpha_X$, and since $\bar\alpha_X \neq 0$ this is the unique solution (equivalently $a = -b/\bar\alpha_X$). Substituting,
\begin{equation*}
    W' = a(W - \bar\alpha_X X) + c = a\,W^* + c,
\end{equation*}
so the feature is the residualized mediator $W^* = W - \bar\alpha_X X$ up to scaling $a$ and
shift $c$. Together with $\hat{\beta}_X = 0$ this is form~(ii), with
$\hat{Y} = \hat{\beta}_Z Z + \hat{\beta}_{W^*} W^*$ up to a constant. Hence
residualization is unique up to affine reparameterization.
Since Cases~1 and~2 exhaust ($\ast$), forms~(i) and~(ii) are the only admissible predictors
in the class.
\end{proof}
\subsection{Admissibility of Prior Methods: Nabi-Shpitser Derivation}
\label{app:prior_works}
As in Section~\ref{subsec:admissibility_of_prior_works}, we consider the linear special case and write $\mu := \mathbb{E}[U_W]$. \citet{nabi2018fair} frame fair inference as constrained maximum likelihood: estimate the structural parameters subject to a constraint on the path-specific effect (PSE) along the unfair paths. In our setting the PSE is
\begin{equation*}
PSE=\mathbb{E}[\hat{Y}_{x_1}]-\mathbb{E}[\hat{Y}_{x_0}]=\hat{\beta}_X+\hat{\beta}_W(a\alpha_X+b),
\end{equation*}
which under $a=1$, $b=c=0$ gives $PSE=\hat{\beta}_X+\hat{\beta}_W\alpha_X$. Under consistent estimation and following their plug-in estimator, $PSE=0$ places the solution on the line $\hat{\beta}_X=-\hat{\beta}_W\alpha_X$. With the decision function $R=\hat{\beta}_XX+\hat{\beta}_ZZ+\hat{\beta}_WW$, predictions are formed by averaging out $W$,
\begin{align*}
\hat{Y}&=\mathbb{E}[R\mid X,Z]\\&=\hat{\beta}_W\mu+(\hat{\beta}_X+\hat{\beta}_W\alpha_X)X+(\hat{\beta}_Z+\hat{\beta}_W\alpha_Z)Z,
\end{align*}
and the constraint $\hat{\beta}_X=-\hat{\beta}_W\alpha_X$ leaves $\hat{Y}=\hat{\beta}_W\mu+(\hat{\beta}_Z+\hat{\beta}_W\alpha_Z)Z$. This coincides with the s-FTU interpretation of \citet{kilbertus2017avoiding}: averaging out $W$ discards its individual-level information, while the constraint on $\hat{\beta}_X$ removes the direct effect. It is admissible as the s-FTU form.
\subsection{Causal Lagrange Predictor: Stationary Conditions and Limit}\label{app:causal_lagrange}
The Causal Lagrange Predictor penalizes the squared $x$-specific effects of the predictor over its coefficients $(\hat{\beta}_X, \hat{\beta}_Z, \hat{\beta}_{W})$, where, as discussed in the main text, we use the raw feature $W$ and MSE loss. We include a free intercept. Since none of the penalty terms depends on it,
fitting it is equivalent to centering $X$, $Z$, $W$ and $Y$, which we assume
without loss of generality, so that the intercept vanishes below. By Appendix~\ref{app:derivation}, the effects of the predictor are
\begin{align*}
x\textit{-DE}_{x_0,x_1}(\hat{y}\mid x_0) &= \hat{\beta}_X,\\
x\textit{-IE}_{x_1,x_0}(\hat{y}\mid x_0) &= -\hat{\beta}_{W}\bar\alpha_X,\\
x\textit{-SE}_{x_1,x_0}(\hat{y}) &= -\big(\hat{\beta}_Z\Delta_Z + \hat{\beta}_{W}\Delta_g\big),
\end{align*}
and the spurious effect of the outcome is $x\textit{-SE}_{x_1,x_0}(y) = -\big(\beta_Z\Delta_Z + \beta_W\Delta_g\big)$. With $\Delta_Z \neq 0$ and $\bar\alpha_Z := \Delta_g/\Delta_Z$, the difference of the spurious effects factorizes as
\begin{align*}
x\textit{-SE}_{x_1,x_0}(\hat{y}) - x\textit{-SE}_{x_1,x_0}(y)
&= \Delta_Z\big(\beta_Z - \hat{\beta}_Z\big) + \Delta_g\big(\beta_W - \hat{\beta}_W\big)\\
&= \Delta_Z\big(\beta_Z + \bar\alpha_Z\beta_W - \hat{\beta}_Z - \hat{\beta}_{W}\bar\alpha_Z\big),
\end{align*}
so the objective is
\begin{align*}
\mathcal{L} &= \sum_{i=1}^N (y_i - \hat{\beta}_X x_i - \hat{\beta}_Z z_i - \hat{\beta}_{W} w_i)^2\\
&\quad + \lambda\Big[\hat{\beta}_X^2 + \bar\alpha_X^2\hat{\beta}_{W}^2 + \Delta_Z^2\big(\beta_Z + \bar\alpha_Z\beta_W - \hat{\beta}_Z - \hat{\beta}_{W}\bar\alpha_Z\big)^2\Big],
\end{align*}
where the three penalty terms are $(x\textit{-DE}_{x_0,x_1}(\hat{y}\mid x_0))^2$, $(x\textit{-IE}_{x_1,x_0}(\hat{y}\mid x_0))^2$, and $(x\textit{-SE}_{x_1,x_0}(\hat{y}) - x\textit{-SE}_{x_1,x_0}(y))^2$. In the linear special case with $U_{XZ}\sim\mathrm{Uniform}(l,u)$ and $\xi=\tfrac12(l+u)$, $\bar\alpha_X=\alpha_X$, $\bar\alpha_Z=\alpha_Z$ and $\Delta_Z=\tfrac12(u-l)$.

\paragraph{Stationary conditions}
Setting each partial derivative to zero and solving for the corresponding coefficient yields
\begin{align*}
\hat{\beta}_X &= \frac{\sum_i^N x_i(y_i - \hat{\beta}_Z z_i - \hat{\beta}_{W} w_i)}{\sum_i^N x_i^2 + \lambda},\\[0.4em]
\hat{\beta}_Z &= \frac{\sum_i^N z_i(y_i - \hat{\beta}_X x_i - \hat{\beta}_{W} w_i) + \lambda\Delta_Z^2\big(\beta_Z + \bar\alpha_Z\beta_W - \hat{\beta}_{W}\bar\alpha_Z\big)}{\sum_i^N z_i^2 + \lambda\Delta_Z^2},\\[0.4em]
\hat{\beta}_{W} &= \frac{\sum_i^N w_i(y_i - \hat{\beta}_X x_i - \hat{\beta}_Z z_i) + \lambda\Delta_Z^2 \bar\alpha_Z\big(\beta_Z + \bar\alpha_Z\beta_W - \hat{\beta}_Z\big)}{\sum_i^N {w_i}^2 + \lambda\big(\bar\alpha_X^2 + \Delta_Z^2 \bar\alpha_Z^2\big)}.
\end{align*}
The conditions are mutually coupled and admit no clean scalar closed form. Thus, we characterize their joint behaviour in the strong-penalty limit.

\paragraph{Limit $\lambda \to \infty$}
As a reference point, consider $\theta^\star=(0,0,\beta_Z+\bar\alpha_Z\beta_W)$, at which
all three penalty terms vanish, so the objective at $\theta^\star$ equals its squared
loss for every $\lambda$. Since $\theta_\lambda=(\hat\beta_X,\hat\beta_W,\hat\beta_Z)$
minimizes the objective, its squared loss cannot exceed that of $\theta^\star$, so the
coefficients remain bounded (the loss is a strictly convex quadratic for a full-rank
design). The data-dependent terms in the stationary conditions are therefore $O(1)$,
while the penalty terms are $O(\lambda)$, so along any convergent subsequence the
limiting solution is determined by the penalty terms alone.

The coefficient $\hat{\beta}_X$ only depends on $\lambda$ in the denominator, so
\begin{align*}
\hat{\beta}_X\xrightarrow{\lambda\to\infty} 0.
\end{align*}
For $\hat{\beta}_Z$, the factor $\lambda\Delta_Z^2$ cancels between numerator and denominator, leaving
\begin{align*}
\hat{\beta}_Z \xrightarrow{\lambda\to\infty} \beta_Z + \bar\alpha_Z\beta_W - \hat{\beta}_{W}\bar\alpha_Z. \tag{C1}
\end{align*}
For $\hat{\beta}_{W}$, substituting the limit (C1) into the numerator bracket $\big(\beta_Z + \bar\alpha_Z\beta_W - \hat{\beta}_Z\big)$ gives
\begin{align*}
\beta_Z + \bar\alpha_Z\beta_W - \big(\beta_Z + \bar\alpha_Z\beta_W - \hat{\beta}_{W}\bar\alpha_Z\big) = \hat{\beta}_{W}\bar\alpha_Z,
\end{align*}
so that
\begin{align*}
\hat{\beta}_{W} \xrightarrow{\lambda\to\infty} \frac{\Delta_Z^2\bar\alpha_Z^2\,\hat{\beta}_{W}}{\bar\alpha_X^2 + \Delta_Z^2 \bar\alpha_Z^2} = k\,\hat{\beta}_{W},
\end{align*}
with
\begin{align*}
k = \frac{\Delta_Z^2\bar\alpha_Z^2}{\bar\alpha_X^2 + \Delta_Z^2 \bar\alpha_Z^2} \in [0,1).
\end{align*}
As we assume $\bar\alpha_X\neq 0$ (i.e., $X$ has a non-zero average effect on $W$), we have $k < 1$ strictly, and the unique solution of $\hat{\beta}_{W} = k\hat{\beta}_{W}$ is
\begin{align*}
\hat{\beta}_{W} \xrightarrow{\lambda\to\infty} 0. \tag{C2}
\end{align*}

Substituting (C2) into (C1),
\begin{align*}
\hat{\beta}_Z \xrightarrow{\lambda\to\infty} \beta_Z + \bar\alpha_Z\beta_W.
\end{align*}
Since every limit point thus equals $\theta^\star$ and the coefficients are bounded,
the whole family converges, $\theta_\lambda\to\theta^\star$.

\paragraph{Limiting predictor}
The strong-penalty limit yields
\begin{align*}
(\hat{\beta}_X, \hat{\beta}_{W}, \hat{\beta}_Z) \xrightarrow{\lambda\to\infty} \big(0,\ 0,\ \beta_Z + \bar\alpha_Z\beta_W\big),
\end{align*}
i.e.\ $\hat{Y} = (\beta_Z +\bar\alpha_Z\beta_W)Z$ up to an intercept. This is the s-FTU predictor (form~(i)) with $\hat{\beta}_Z$ pinned to reproduce the source spurious effect: the first two penalty terms vanish simultaneously, while the last converges to the source spurious effect, giving
\begin{align*}
x\textit{-DE}_{x_0,x_1}(\hat{y}\mid x_0) &\to 0,\\
x\textit{-IE}_{x_1,x_0}(\hat{y}\mid x_0) &\to 0,\\
x\textit{-SE}_{x_1,x_0}(\hat{y}) &\to -\Delta_Z(\beta_Z + \bar\alpha_Z\beta_W) = x\textit{-SE}_{x_1,x_0}(y),
\end{align*}
so the limiting predictor is fully admissible. It recovers the mediator-discarding form~(i), not residualization~(ii): the penalty attains robustness by discarding $W$ rather than residualizing it.

\subsection{The Spurious Effect under Distribution Shift}
\label{app:spurious_shift}

Recall that the spurious effects on $\hat Y$ and $Y$ are
\begin{align*}
x\textit{-SE}_{x_1,x_0}(\hat y) &= -\big(\hat\beta_Z\,\Delta_Z + \hat\beta_{W'}\,a\,\Delta_g\big),\\
x\textit{-SE}_{x_1,x_0}(y) &= -\big(\beta_Z\,\Delta_Z + \beta_W\,\Delta_g\big),
\end{align*}
where
\begin{align*}
\Delta_Z &= \mathbb{E}[Z\mid x_1]-\mathbb{E}[Z\mid x_0],\\
\Delta_g &= \mathbb{E}\big[g(x_1,Z)\mid x_1\big]-\mathbb{E}\big[g(x_1,Z)\mid x_0\big].
\end{align*}
Consider a target SCM $\tilde\psi$ and a predictor whose coefficients are fixed on the source. A tilde denotes quantities under $\tilde\psi$, e.g., $\tilde\Delta_Z$, $\tilde\Delta_g$, and $\tilde{\bar\alpha}_X$. Since $Z = U_{XZ} + U_Z$, the difference $\Delta_Z$ depends only on $P(U_{XZ})$ and $\xi$. The quantity $\Delta_g$ additionally depends on $P(U_Z)$ and on $g(x_1,\cdot)$, since $U_Z$ is averaged through the possibly nonlinear $g$ and does not cancel in the difference. We refer to shifts in $P(U_{XZ})$, $\xi$, or $P(U_Z)$ as \emph{composition shifts}. They change the size of the groups $X=x_0$ and $X=x_1$ or the distribution of $Z$ within each group, while all structural mechanisms remain the same. For instance, with uniform $U_{XZ}$ on $[l,u]$, we have $\Delta_Z=\tfrac12(u-l)$ for any $\xi$, so shifting $\xi$ changes only the group sizes, while widening the support increases the group difference in $Z$.

Hence, composition shifts generally change both $\Delta_Z$ and $\Delta_g$, and shifts in the mediator mechanism change $\Delta_g$. In both cases, the spurious effect of $\hat Y$ changes with them. The direct effect $\hat\beta_X$ does not depend on the SCM, and the indirect effect $-\hat\beta_{W'}(a\tilde{\bar\alpha}_X + b)$ changes only through $\bar\alpha_X$. Admissibility is therefore preserved exactly when $\tilde{\bar\alpha}_X = \bar\alpha_X$ (Theorem~\ref{thm:fic}), regardless of how the spurious effect moves. In the linear special case, composition shifts leave $\bar\alpha_X=\alpha_X$ unchanged. With nonlinear $g$, they can change $\bar\alpha_X$ as well, since it averages over $Z\mid x_0$. Under our BN choice, changes in the spurious effect alone are permitted.

The situation differs for the CLP, whose penalty matches the spurious effect of $\hat Y$ to that of $Y$ on the source. Since the CLP uses the raw mediator ($a=1$, $b=c=0$) and assuming the outcome mechanism is unchanged, the mismatch on the target is
\begin{equation*}
x\textit{-SE}_{x_1,x_0}(\hat y) - x\textit{-SE}_{x_1,x_0}(y) = -\big((\hat\beta_Z-\beta_Z)\,\tilde\Delta_Z + (\hat\beta_W-\beta_W)\,\tilde\Delta_g\big).
\end{equation*}
In the strong-penalty limit of Corollary~\ref{cor:lagrange_admissibility}, $\hat\beta_Z = \beta_Z + \beta_W\bar\alpha_Z$ and $\hat\beta_W = 0$, so the mismatch equals
\begin{equation*}
\beta_W\big(\tilde\Delta_g - \bar\alpha_Z\,\tilde\Delta_Z\big).
\end{equation*}
It vanishes on the source by definition of $\bar\alpha_Z$. In the linear special case, it equals $\beta_W(\tilde\alpha_Z-\alpha_Z)\,\tilde\Delta_Z$ and thus vanishes under composition shifts. With nonlinear $g$, composition shifts and shifts in $g$ generally change the ratio $\tilde\Delta_g/\tilde\Delta_Z$, and the matching of the spurious effect is lost, even though the predictor remains admissible.

\section{Causal Invariance Classes: Proofs}
\label{app:appendix_b}
This section proves Theorem~\ref{thm:fic}, Proposition~\ref{prop:frontier}, and
Corollary~\ref{cor:radius}.
\subsection{Proof of the Invariance-Class Theorem}\label{app:proof_invariance_class}
Recall from the main text the closed form of the effects for a linear
predictor $f_\theta$ with mediator transform $W' = aW + bX + c$ (Appendix~\ref{app:derivation}),
\begin{equation*}
    x\textit{-IE}_{x_1,x_0}(\hat{y}\mid x_0) = -\hat{\beta}_{W'}\,(a\bar\alpha_X + b),
    \qquad
    x\textit{-DE}_{x_0,x_1}(\hat{y}\mid x_0) = \hat{\beta}_X,
\end{equation*}
and the characterization theorem (Theorem~\ref{thm:characterization}), by which
every admissible predictor takes one of two forms: (i) s-FTU, with
$\hat{\beta}_{W'} = 0$ and $\hat{Y} = \hat{\beta}_Z Z$ or (ii) residualization,
with $\hat{\beta}_{W'} \neq 0$ and $b = -a\bar\alpha_X$, i.e.\ the residualized
mediator $W^* = W - \bar\alpha_X X$. Recall finally that the invariance
class collects the shifted SCMs under which admissibility is preserved,
\begin{equation*}
    \mathcal{I}_\Phi(f_\theta; \psi^{\text{src}})
    = \big\{ \tilde\psi \in \Psi : \Phi(f_\theta; \mathcal{M}_{\tilde\psi}) = 0 \big\},
\end{equation*}
with the predictor coefficients $\theta$ fixed at training.

\begin{proof}
By the characterization theorem, every admissible linear predictor is either
s-FTU (form (i)) or residualization (form (ii)). We compute each invariance
class by recomputing $\Phi$ for the fixed, trained predictor under a shifted
SCM $\mathcal{M}_{\tilde\psi}$.

The predictor coefficients $\theta$ are fixed at training and are therefore
unaffected by any structural component of $\tilde\psi$. In particular the
feature transform $(a,b,c)$ is frozen at its source-fitted values. Since the
direct effect depends only on the frozen coefficient $\hat{\beta}_X$,
\begin{equation*}
    x\textit{-DE}_{x_0,x_1}(\hat{y}\mid x_0) = \hat{\beta}_X = 0
\end{equation*}
for every $\tilde\psi \in \Psi$. Admissibility under the shift therefore
reduces to the vanishing of the indirect effect. The derivation in Appendix~\ref{app:derivation} holds for every SCM in $\Psi$, so recomputing it under $\mathcal{M}_{\tilde\psi}$, where the average effect becomes $\tilde{\bar\alpha}_X$, with the frozen transform gives
\begin{equation*}
    x\textit{-IE}_{x_1,x_0}(\hat{y}\mid x_0)
    = -\hat{\beta}_{W'}\,(a\tilde{\bar\alpha}_X + b). \tag{$\dagger$}
\end{equation*}

\emph{Form (i), s-FTU.} Here $\hat{\beta}_{W'} = 0$, so the predictor reduces
to $\hat{Y} = \hat{\beta}_Z Z$ and carries no $W$- or $X$-dependence. Then
$(\dagger)$ gives $x\textit{-IE} = 0$ regardless of $\tilde{\bar\alpha}_X$, and
together with $x\textit{-DE} = 0$ this holds for every $\tilde\psi$. Hence
\begin{equation*}
    \mathcal{I}_\Phi(f_\theta; \psi^{\text{src}}) = \Psi.
\end{equation*}

\emph{Form (ii), residualization.} Here $\hat{\beta}_{W'} \neq 0$ and the
transform was fitted on the source as $b = -a\bar\alpha_X^{\text{src}}$, i.e.\
$W^* = W - \bar\alpha_X^{\text{src}} X$ (with $a$ absorbed into $\hat{\beta}_{W^*}$
and $c$ contributing only a constant). Substituting the frozen
$b = -a\bar\alpha_X^{\text{src}}$ into $(\dagger)$,
\begin{equation*}
    x\textit{-IE}_{x_1,x_0}(\hat{y}\mid x_0)
    = -\hat{\beta}_{W'}\,a\big(\tilde{\bar\alpha}_X - \bar\alpha_X^{\text{src}}\big)
    = -\hat{\beta}_{W^*}\big(\tilde{\bar\alpha}_X - \bar\alpha_X^{\text{src}}\big).
\end{equation*}
Since $\hat{\beta}_{W^*} \neq 0$, this vanishes if and only if
$\tilde{\bar\alpha}_X = \bar\alpha_X^{\text{src}}$. The indirect effect depends on $\tilde\psi$ only through $\tilde{\bar\alpha}_X$: the outcome mechanism and the noise of $W$ and $Y$ do not enter, changes in $g$ matter only through the contrast $g(x_1,\cdot)-g(x_0,\cdot)$, and changes in the distribution of $Z$ only through the baseline group $X=x_0$. Hence
\begin{equation*}
    \mathcal{I}_\Phi(f_\theta; \psi^{\text{src}})
    = \big\{ \tilde\psi \in \Psi : \tilde{\bar\alpha}_X = \bar\alpha_X^{\text{src}} \big\},
\end{equation*}
a level set of $\bar\alpha_X$. This simultaneously establishes the
closed-form failure mode. Since Cases~(i) and~(ii) exhaust the admissible predictors, the two
invariance classes above are the only ones that arise.
\end{proof}
\subsection{Proof of Proposition~\ref{prop:frontier}: Invariance-Accuracy Frontier}
\label{app:proof_frontier}
Recall the definitions of $\varepsilon$-admissibility and the shift budget.
\defepsadmissible*
\defshiftbudget*
and the proposition itself.
\propfrontier*
\begin{proof}
Assume we have a predictor $f_{\theta^{\text{src}}}$ that is admissible on the
source $\mathcal{M}_{\psi^{\text{src}}}$, with $\theta$ fixed at training. Its
failure mode is given by Theorem~\ref{thm:fic}(ii) as
\begin{align*}
 x\textit{-IE}_{x_1,x_0}(\hat{y}\mid x_0)
    = -\hat{\beta}_{W^*}\big(\tilde{\bar\alpha}_X - \bar\alpha_X^{\text{src}}\big),
\end{align*}
while the direct effect stays
$x\textit{-DE}_{x_0,x_1}(\hat y\mid x_0) = \hat\beta_X = 0$ under every
$\tilde\psi$. Note that if $f_{\theta^{\text{src}}}$ applies s-FTU, the
indirect effect is $0$ as well, since $\hat{\beta}_{W^*}=0$ in this case.
Hence $\varepsilon$-admissibility under a target $\mathcal{M}_{\tilde\psi}$
only constrains the indirect effect.

Now, assume we have a tolerance $\varepsilon$ by which the indirect effect of
$f_{\theta^{\text{src}}}$ is allowed to differ from $0$ in deployment
environments other than the source. The magnitude of the shift we will face is
unknown, so we fix a shift budget $\delta$ and require
$f_{\theta^{\text{src}}}$ to remain $\varepsilon$-admissible for every shift
inside $\mathcal{U}_\delta$, i.e.\ for every
$|\tilde{\bar\alpha}_X - \bar\alpha_X^{\text{src}}| \le \delta$. We can formalize this as
\begin{align*}
&\big|x\textit{-IE}_{x_1,x_0}(\hat{y}\mid x_0)\big| \le \varepsilon
  \quad\text{for all } |\tilde{\bar\alpha}_X - \bar\alpha_X^{\text{src}}| \le \delta\\
\iff\;& \big|-\hat{\beta}_{W^*}\big|\,\big|\tilde{\bar\alpha}_X - \bar\alpha_X^{\text{src}}\big| \le \varepsilon
  \quad\text{for all } |\tilde{\bar\alpha}_X - \bar\alpha_X^{\text{src}}| \le \delta\\
\iff\;& \sup_{|\tilde{\bar\alpha}_X - \bar\alpha_X^{\text{src}}| \le \delta}
  \big|\hat{\beta}_{W^*}\big|\,\big|\tilde{\bar\alpha}_X - \bar\alpha_X^{\text{src}}\big|
  = \big|\hat{\beta}_{W^*}\big|\,\delta \le \varepsilon\\
\iff\;& \big|\hat{\beta}_{W^*}\big| \le \frac{\varepsilon}{\delta} = \tau .
\end{align*}
The supremum equals $|\hat\beta_{W^*}|\delta$ because the expression grows
linearly in the size of the shift, so the worst case sits at the edge of the
budget. The last step uses $\delta > 0$. Thus, $f_{\theta^{\text{src}}}$ stays
$\varepsilon$-admissible for all shifts within $\mathcal{U}_\delta$ if and only
if $|\hat{\beta}_{W^*}|\leq\tau$, proving (i).

As for (ii), every candidate predictor has the form
\begin{align*}
\hat{Y} = \hat{\beta}_0 + \hat{\beta}_Z Z + \hat{\beta}_{W^*} W^*,
\qquad W^* = W - \bar\alpha_X^{\text{src}} X,
\end{align*}
where the constraint from (i) only involves $\hat{\beta}_{W^*}$, while $\hat{\beta}_0$ and $\hat{\beta}_Z$ are free. We therefore first minimize over the free coefficients for a fixed value $\beta := \hat{\beta}_{W^*}$, and then minimize the resulting error over $\beta$. All quantities below are well defined, since $Y$, $Z$ and $W^*$ have finite second moments and $\mathrm{Var}(Z) > 0$.

\textit{Step 1: Optimizing the free coefficients.} For fixed $\beta$, write $R := Y - \beta W^*$. The source MSE is
\begin{align*}
\mathrm{MSE} = \mathbb{E}\big[(R - \hat{\beta}_0 - \hat{\beta}_Z Z)^2\big],
\end{align*}
a least-squares problem of $R$ on $(1,Z)$. Setting both partial derivatives to zero,
\begin{align*}
\frac{\partial\,\mathrm{MSE}}{\partial\hat{\beta}_0} &= -2\,\mathbb{E}\big[R - \hat{\beta}_0 - \hat{\beta}_Z Z\big] = 0,\\
\frac{\partial\,\mathrm{MSE}}{\partial\hat{\beta}_Z} &= -2\,\mathbb{E}\big[Z\,(R - \hat{\beta}_0 - \hat{\beta}_Z Z)\big] = 0,
\end{align*}
gives
\begin{align*}
\hat{\beta}_Z = \frac{\mathrm{Cov}(Z,R)}{\mathrm{Var}(Z)},
\qquad
\hat{\beta}_0 = \mathbb{E}[R] - \hat{\beta}_Z\,\mathbb{E}[Z].
\end{align*}
For any variable $V$ with finite second moment, write
\begin{align*}
L(V) := \mathbb{E}[V] + \frac{\mathrm{Cov}(Z,V)}{\mathrm{Var}(Z)}\big(Z - \mathbb{E}[Z]\big)
\end{align*}
for its best linear prediction from $Z$, and $\tilde V := V - L(V)$ for the part of $V$ not linearly explained by $Z$. The minimal MSE for fixed $\beta$ is then $\mathbb{E}\big[(R - L(R))^2\big]$.

\textit{Step 2: Separating $Y$ and $W^*$.} Since expectations and covariances are linear, $L(R) = L(Y) - \beta\,L(W^*)$, and hence
\begin{align*}
R - L(R) = \big(Y - L(Y)\big) - \beta\,\big(W^* - L(W^*)\big) = \tilde Y - \beta\,\tilde W^*.
\end{align*}
The minimal MSE for fixed $\beta$ is therefore
\begin{align*}
m(\beta) := \mathbb{E}\big[(\tilde Y - \beta\,\tilde W^*)^2\big]
= \mathbb{E}\big[\tilde Y^2\big] - 2\beta\,\mathbb{E}\big[\tilde Y\,\tilde W^*\big] + \beta^2\,\mathbb{E}\big[\tilde W^{*2}\big].
\end{align*}
Only the parts of $Y$ and $W^*$ not linearly explained by $Z$ matter.

\textit{Step 3: The error as a function of $\beta$.} With
\begin{align*}
\sigma^2_{W^*\mid Z} := \mathbb{E}\big[\tilde W^{*2}\big] > 0,
\qquad
\beta^{\mathrm{LS}}_{W^*} := \frac{\mathbb{E}\big[\tilde Y\,\tilde W^*\big]}{\sigma^2_{W^*\mid Z}},
\end{align*}
$m$ is a parabola in $\beta$. Setting its derivative to zero,
\begin{align*}
m'(\beta) = -2\,\mathbb{E}\big[\tilde Y\,\tilde W^*\big] + 2\beta\,\sigma^2_{W^*\mid Z} = 0,
\end{align*}
gives its unique minimizer $\beta = \beta^{\mathrm{LS}}_{W^*}$, which is the least-squares coefficient of $W^*$ in the regression of $Y$ on $(1,Z,W^*)$. Writing $\mathrm{MSE}^*_{\text{resid}} := m(\beta^{\mathrm{LS}}_{W^*})$ for the error of this least-squares residualized predictor, and since a parabola with leading coefficient $\sigma^2_{W^*\mid Z}$ grows quadratically in the distance to its minimizer,
\begin{align*}
m(\beta) = \mathrm{MSE}^*_{\text{resid}} + \sigma^2_{W^*\mid Z}\,\big(\beta - \beta^{\mathrm{LS}}_{W^*}\big)^2.
\end{align*}
Plugging in $\beta = \beta^{\mathrm{LS}}_{W^*}$ recovers $\mathrm{MSE}^*_{\text{resid}}$, and the coefficient of $\beta^2$ is $\sigma^2_{W^*\mid Z}$ on both sides. We are therefore faced with the following constrained optimization problem:
\begin{align*}
    &\min_{\beta}\ \sigma^2_{W^*\mid Z}\,\big(\beta - \beta^{\mathrm{LS}}_{W^*}\big)^2\\
    &\text{subject to}\quad |\beta|\leq\tau .
\end{align*}
In the unconstrained case, the objective attains its unique minimum value $0$
at $\beta=\beta^{\mathrm{LS}}_{W^*}$ (unique since $\sigma^2_{W^*\mid Z} > 0$), and it grows
the further $\beta$ moves away from $\beta^{\mathrm{LS}}_{W^*}$. Thus, we examine the
unconstrained solution case-wise with respect to the constraint, i.e.\ whether
it lies within the feasible set $[-\tau,\tau]$.

\textit{Case 1: } $|\beta^{\mathrm{LS}}_{W^*}|\leq\tau$.

In this case, the unconstrained solution lies within the feasible set
$[-\tau,\tau]$. Thus, it is also the constrained solution,
$\hat{\beta}^*_{W^{*}}=\beta^{\mathrm{LS}}_{W^*}$, and
\begin{align*}
    \mathrm{MSE}=m\big(\beta^{\mathrm{LS}}_{W^*}\big)=\mathrm{MSE}^*_{\text{resid}}.
\end{align*}
To see which predictor this is, recall that the residualized form of
Theorem~\ref{thm:characterization}(ii) contains every predictor
$\hat\beta_0 + \hat\beta_Z Z + \hat\beta_{W^*} W^*$ with
$\hat\beta_{W^*} \neq 0$. Case~1 returns its least-squares member, which we refer to as
\emph{the} residualized predictor. The robustness constraint is slack, so no clipping of the coefficient is needed. If $\beta^{\mathrm{LS}}_{W^*} = 0$, the solution is
$\hat\beta^*_{W^*} = 0$, so the fitted residualized predictor coincides with
s-FTU and the frontier collapses to a single point. This is consistent with
residualization improving on s-FTU if and only if $\beta^{\mathrm{LS}}_{W^*} \neq 0$.

\textit{Case 2: } $|\beta^{\mathrm{LS}}_{W^*}|>\tau$.

In this case, the unconstrained solution lies outside the feasible set
$[-\tau,\tau]$. Since the objective grows with the distance to $\beta^{\mathrm{LS}}_{W^*}$, the
constrained solution is the feasible value closest to $\beta^{\mathrm{LS}}_{W^*}$. This is the
endpoint of the interval on the same side as $\beta^{\mathrm{LS}}_{W^*}$, i.e.\
$\hat{\beta}^*_{W^{*}}=\operatorname{sign}(\beta^{\mathrm{LS}}_{W^*})\,\tau$. The MSE in this
case is given by
\begin{align*}
    \mathrm{MSE}&=\mathrm{MSE}^*_{\text{resid}}+\sigma^2_{W^*\mid Z}\,\big(\operatorname{sign}(\beta^{\mathrm{LS}}_{W^*})\,\tau - \beta^{\mathrm{LS}}_{W^*}\big)^2\\
    &= \mathrm{MSE}^*_{\text{resid}} +\sigma^2_{W^*\mid Z}\,\big(\operatorname{sign}(\beta^{\mathrm{LS}}_{W^*})\,\big(\tau - |\beta^{\mathrm{LS}}_{W^*}|\big)\big)^2\\
    &= \mathrm{MSE}^*_{\text{resid}} +\big(|\beta^{\mathrm{LS}}_{W^*}|-\tau\big)^2\sigma^2_{W^*\mid Z},
\end{align*}
where we used $\beta^{\mathrm{LS}}_{W^*} = \operatorname{sign}(\beta^{\mathrm{LS}}_{W^*})|\beta^{\mathrm{LS}}_{W^*}|$ and that the sign
squares to one. Note which predictor this is. For $0 < \tau < |\beta^{\mathrm{LS}}_{W^*}|$, the solution still
uses the residualized feature $W^*$ with a nonzero coefficient, so it remains
in the residualized form of Theorem~\ref{thm:characterization}(ii) and is
exactly admissible on the source. It differs from the fitted residualized
predictor only in the weight placed on $W^*$, which is shrunk from $\beta^{\mathrm{LS}}_{W^*}$
to $\operatorname{sign}(\beta^{\mathrm{LS}}_{W^*})\tau$. Robustness is thus bought by
down-weighting the mediator, not by discarding it. The extra error
$(|\beta^{\mathrm{LS}}_{W^*}|-\tau)^2\sigma^2_{W^*\mid Z}$ is the price of that down-weighting.

We can collapse both cases into a single expression for the optimum,
\begin{align*}
\hat{\beta}^*_{W^{*}}(\tau)=\operatorname{sign}(\beta^{\mathrm{LS}}_{W^*})\,\min\big(|\beta^{\mathrm{LS}}_{W^*}|,\tau\big),
\end{align*}
since the magnitude of the solution is $|\beta^{\mathrm{LS}}_{W^*}|$ in Case~1 and $\tau$ in
Case~2, i.e.\ always the smaller of the two. By Step~1, $\hat{\beta}_0$ and $\hat{\beta}_Z$ are fit freely as the least-squares coefficients of $Y - \hat{\beta}^*_{W^*}W^*$ on $(1,Z)$. This proves (ii). Likewise, the
extra error term is $0$ in Case~1 and $(|\beta^{\mathrm{LS}}_{W^*}|-\tau)^2\sigma^2_{W^*\mid Z}$ in Case~2,
i.e.\ exactly $\max(0, |\beta^{\mathrm{LS}}_{W^*}|-\tau)^2\sigma^2_{W^*\mid Z}$. This gives a single
expression for the MSE,
\begin{align*}
    \mathrm{MSE}^{*}(\tau)= \mathrm{MSE}^{*}_{\text{resid}}+\max\big(0,|\beta^{\mathrm{LS}}_{W^*}|-\tau\big)^2\sigma^2_{W^*\mid Z} .
\end{align*}
As $\tau$ increases, $\max(0,|\beta^{\mathrm{LS}}_{W^*}|-\tau)$ can only decrease, and it is $0$
for all $\tau\geq|\beta^{\mathrm{LS}}_{W^*}|$. The MSE is thus non-increasing in $\tau$ and
constant for $\tau \ge |\beta^{\mathrm{LS}}_{W^*}|$, proving (iii).

Finally, (iv) follows by reading off the two ends of this family. For
$\tau\geq|\beta^{\mathrm{LS}}_{W^*}|$ we are in Case~1: the constraint is slack and the optimum
is the fitted residualized predictor, attaining $\mathrm{MSE}^*_{\text{resid}}$.
Decreasing $\tau$ below $|\beta^{\mathrm{LS}}_{W^*}|$ moves us into Case~2, where the optimum
remains a residualized predictor, but with an increasingly clipped coefficient
on $W^*$. At $\tau=0$, which given $\delta > 0$ means $\varepsilon = 0$ (exact
admissibility under every shift in the budget), the feasible set collapses to
$\{0\}$. Hence $\hat{\beta}^*_{W^*}=0$ and $\hat Y = \hat\beta_0 + \hat\beta_Z Z$.
The optimum thus leaves the residualized form and becomes s-FTU
(Theorem~\ref{thm:characterization}(i)), the extreme case of clipping the
coefficient all the way to $0$. Evaluating the MSE at $\tau = 0$ gives
\begin{align*}
    \mathrm{MSE}^*_{\text{s-FTU}}-\mathrm{MSE}^*_{\text{resid}}
    = \max\big(0,|\beta^{\mathrm{LS}}_{W^*}|\big)^2\sigma^2_{W^*\mid Z} = \big(\beta^{\mathrm{LS}}_{W^*}\big)^2\sigma^2_{W^*\mid Z} .
\end{align*}
The frontier therefore runs from the fitted residualized predictor, through
residualized predictors with shrunk mediator weight, to s-FTU. This
characterizes and quantifies the trade-off between robustness to shifts and
accuracy, proving (iv). Note that every predictor along this frontier is
exactly admissible on the source, so the trade-off concerns robustness rather
than source fairness.

\textit{The linear special case.} If $g(x,z)=\alpha_X x + \alpha_Z z$, then $W^* = \alpha_Z Z + U_W$. Since $U_W$ is independent of $Z$, its best linear prediction from $Z$ is the constant $\mathbb{E}[U_W]$, so $L(W^*) = \alpha_Z Z + \mathbb{E}[U_W]$ and
\begin{align*}
\tilde W^* = U_W - \mathbb{E}[U_W],
\qquad
\sigma^2_{W^*\mid Z} = \mathrm{Var}(U_W).
\end{align*}
Moreover, $Y = (\beta_X+\beta_W\alpha_X)X + (\beta_Z+\beta_W\alpha_Z)Z + \beta_W U_W + U_Y$, and $U_W$ is independent of $X$, $Z$ and $U_Y$, so $\mathbb{E}[\tilde Y\,\tilde W^*] = \beta_W\,\mathrm{Var}(U_W)$ and
\begin{align*}
\beta^{\mathrm{LS}}_{W^*} = \beta_W.
\end{align*}
In the linear SFM, the frontier is thus governed by the structural constants, with price of full invariance $\beta_W^2\,\mathrm{Var}(U_W)$. Beyond it, writing $Y = (\beta_X + \beta_W\bar\alpha_X)X + \beta_Z Z + \beta_W W^* + U_Y$ shows that
\begin{align*}
\beta^{\mathrm{LS}}_{W^*} = \beta_W + \big(\beta_X + \beta_W\bar\alpha_X\big)\,\frac{\mathbb{E}\big[X\,\tilde W^*\big]}{\sigma^2_{W^*\mid Z}},
\end{align*}
which differs from $\beta_W$ whenever $\tilde W^*$ remains correlated with $X$, as is generally the case for nonlinear $g$.
\end{proof}
\subsection{Proof of Corollary~\ref{cor:radius}: Invariance Radius}
\label{app:proof_radius}
Recall the corollary.
\corradius*
\begin{proof}
Assume we have a predictor $f_{\theta^{\text{src}}}$ that is admissible on the
source $\mathcal{M}_{\psi^{\text{src}}}$, with $\theta$ fixed at training. As
in the proof of Proposition~\ref{prop:frontier}(i), its direct effect stays
$x\textit{-DE}_{x_0,x_1}(\hat y\mid x_0) = \hat\beta_X = 0$ under every
$\tilde\psi$, and its failure mode is given by Theorem~\ref{thm:fic}(ii) as
\begin{align*}
 x\textit{-IE}_{x_1,x_0}(\hat{y}\mid x_0)
    = -\hat{\beta}_{W^*}\big(\tilde{\bar\alpha}_X - \bar\alpha_X^{\text{src}}\big).
\end{align*}
Thus, $f_{\theta^{\text{src}}}$ is $\varepsilon$-admissible under a target
$\mathcal{M}_{\tilde\psi}$ if and only if
\begin{align*}
\big|x\textit{-IE}_{x_1,x_0}(\hat{y}\mid x_0)\big| \le \varepsilon
\quad\iff\quad
\big|\hat{\beta}_{W^*}\big|\,\big|\tilde{\bar\alpha}_X - \bar\alpha_X^{\text{src}}\big| \le \varepsilon .
\end{align*}
Whereas in Proposition~\ref{prop:frontier} we fixed the shift budget and
solved for the coefficient, we now fix the coefficient of the trained
predictor and solve for the shift instead. We examine this case-wise.

\textit{Case 1: } $\hat\beta_{W^*} = 0$.

In this case, $f_{\theta^{\text{src}}}$ applies s-FTU, and the left-hand side
is $0$ for every shift. Thus, the condition holds regardless of
$\tilde{\bar\alpha}_X$, and $f_{\theta^{\text{src}}}$ is $\varepsilon$-admissible
under every mechanism shift, i.e.\
$\mathcal{I}^{\varepsilon}_\Phi(f_{\theta^{\text{src}}};\psi^{\text{src}}) = \Psi$.
This corresponds to an infinite radius, $r_\varepsilon(f_{\theta^{\text{src}}}) = \infty$.

\textit{Case 2: } $\hat\beta_{W^*} \neq 0$.

In this case, we can divide by $|\hat\beta_{W^*}|$ and solve for the size of
the shift,
\begin{align*}
\big|\hat{\beta}_{W^*}\big|\,\big|\tilde{\bar\alpha}_X - \bar\alpha_X^{\text{src}}\big| \le \varepsilon
\quad&\iff\quad
\big|\tilde{\bar\alpha}_X - \bar\alpha_X^{\text{src}}\big| \le \frac{\varepsilon}{|\hat{\beta}_{W^*}|} = r_\varepsilon(f_{\theta^{\text{src}}})\\
\quad&\iff\quad
\bar\alpha_X^{\text{src}} - r_\varepsilon(f_{\theta^{\text{src}}})
\;\le\; \tilde{\bar\alpha}_X \;\le\;
\bar\alpha_X^{\text{src}} + r_\varepsilon(f_{\theta^{\text{src}}}) .
\end{align*}
The shift may therefore go in either direction, by at most
$r_\varepsilon(f_{\theta^{\text{src}}})$, before the tolerance is violated.
In other words, the $\varepsilon$-invariance class of
$f_{\theta^{\text{src}}}$ is itself a shift budget, with half-width
$r_\varepsilon(f_{\theta^{\text{src}}})$ around $\bar\alpha_X^{\text{src}}$:
\begin{align*}
    \mathcal{I}^{\varepsilon}_\Phi(f_{\theta^{\text{src}}};\psi^{\text{src}})
    = \big\{\tilde\psi \in \Psi : |\tilde{\bar\alpha}_X - \bar\alpha_X^{\text{src}}|
      \le r_\varepsilon(f_{\theta^{\text{src}}})\big\}
    = \mathcal{U}_{r_\varepsilon(f_{\theta^{\text{src}}})} .
\end{align*}
Note that shift budgets are nested, i.e.\ $\mathcal{U}_\delta \subseteq
\mathcal{U}_{\delta'}$ whenever $\delta \le \delta'$. Thus, for every
$\delta \le r_\varepsilon(f_{\theta^{\text{src}}})$ we get
$\mathcal{U}_\delta \subseteq \mathcal{I}^{\varepsilon}_\Phi(f_{\theta^{\text{src}}};\psi^{\text{src}})$,
proving the claim. Note also that the radius cannot be enlarged: for
$\delta > r_\varepsilon(f_{\theta^{\text{src}}})$, the budget
$\mathcal{U}_\delta$ contains shifts with
$|\tilde{\bar\alpha}_X - \bar\alpha_X^{\text{src}}| > r_\varepsilon(f_{\theta^{\text{src}}})$,
under which $f_{\theta^{\text{src}}}$ is no longer $\varepsilon$-admissible.

Finally, note that for exact admissibility, $\varepsilon = 0$, Case~2 gives
$r_0(f_{\theta^{\text{src}}}) = 0$. The class then shrinks to
$\{\tilde\psi \in \Psi : \tilde{\bar\alpha}_X = \bar\alpha_X^{\text{src}}\}$, while
Case~1 still gives $\Psi$. This is exactly
Theorem~\ref{thm:fic}(ii) and (i), respectively, which we therefore recover.
\end{proof}

\subsection{Connection to Transportability}
\label{app:transportability}

Transportability asks whether a causal effect identified in one environment carries over to another without rerunning the experiment, and if not, which data would be needed \citep{pearl_transportability_2011}. Our question is analogous. If a predictor satisfies a causal fairness guarantee in the training environment, does the guarantee still hold where the predictor is deployed, and if not, what breaks? Below, we give a selection-diagram reading of our invariance classes.

\paragraph{Selection-diagram reading.}
\citet[Thm.~1]{pearl_transportability_2011} show that a relation $R = P(y \mid do(x), z)$ is transportable from a source to a target environment if and only if $P(y \mid do(x), z, s)$ is reducible, using the rules of do-calculus, to an expression in which the selection nodes $S$ appear only as conditioning variables in do-free terms. Under the SFM, the $x$-specific effects are identified by do-free expressions, so it suffices to check which of their terms depend on $S$. Consider the augmented SFM in Figure~\ref{fig:sfm_both} (right) with selection nodes pointing into any of the endogenous variables $X$, $Z$, $W$, and $Y$. No selection node points into $\hat Y$ or $W'$, since the predictor and its feature transformation are fixed at training.
\begin{itemize}
    \item \emph{Predictor's conditional.} $\hat Y$ is a fixed function of $(X, Z, W')$, so $\mathbb{E}[\hat Y \mid X, W', Z, S] = \mathbb{E}[\hat Y \mid X, W', Z]$. This term always transports.
    \item \emph{Direct effect.} It averages the predictor's conditional over $P(w' \mid x_0, z)$ and $P(z \mid x_0)$. Since the averaged contrast is the constant $\hat\beta_X$, these weights do not matter, and the direct effect transports to any target. For a nonlinear predictor, the weights would matter.
    \item \emph{Indirect effect.} It requires three terms. The predictor's conditional always transports. The contrast $\mathbb{E}[W' \mid x_1, z] - \mathbb{E}[W' \mid x_0, z]$ does not transport in general under a selection node into $W$, since then $P(w \mid x, z, s) \neq P(w \mid x, z)$. The weights $P(z \mid x_0)$, over which the contrast is averaged, do not transport under a selection node into $X$ or $Z$. This only matters if the contrast varies with $z$, i.e., with nonlinear $g$. With linear $g$, the contrast is constant and the weights integrate to one.
    \item \emph{Spurious effect.} It depends on $P(z \mid x)$ and the conditional of $W$ in the same way. Since it is not in $\Phi$, this does not affect admissibility (Appendix~\ref{app:spurious_shift}).
\end{itemize}
Hence, the criterion declares the indirect effect non-transportable under selection nodes into $W$, and into $X$ or $Z$ for nonlinear $g$. This is consistent with our results. A residualized predictor can lose admissibility under such shifts, while s-FTU ($\hat\beta_{W'} = 0$) is unaffected, since its graph has no edge from $W'$ to $\hat Y$.

\paragraph{What invariance classes add.}
The criterion is nonparametric and therefore coarse. A selection node into $W$ only signals that the mechanism of $W$ differs between environments, without distinguishing which part changed, i.e., the effect of $X$ on $W$, the effect of $Z$ on $W$, or the noise distribution. Accordingly, any selection node into $W$ renders the indirect effect non-transportable. Within $\Psi$, our results refine this. Only changes in $\bar\alpha_X$ break residualization (Theorem~\ref{thm:fic}), while changes in the noise of $W$, or in $g$ that leave the contrast $g(x_1,\cdot)-g(x_0,\cdot)$ unchanged, do not. A selection node into $X$ or $Z$ matters only through the weights $P(z \mid x_0)$, i.e., only with nonlinear $g$ (Remark~\ref{rem:composition}), and selection nodes into $Y$ never affect the predictor's effects. The selection diagram thus flags where a fairness guarantee may fail, while invariance classes turn this into a precise condition, a change in $\bar\alpha_X$, and quantify the resulting violation (Proposition~\ref{prop:frontier} and Corollary~\ref{cor:radius}).

\section{Experimental Details and Additional Results}
\label{app:experiments}
This appendix reports experimental details and additional results for the synthetic data (Appendix~\ref{app:synthetic_extra}), the nonlinear mediator (Appendix~\ref{app:nonlinear_sim}), and the real data case (Appendix~\ref{app:real_extra}), discusses re-residualization in the target environment (Appendix~\ref{app:retarget}), and analyzes robustness to SFM violations (Appendix~\ref{app:robustness}). The accompanying Jupyter notebook, provided as an ancillary file, reproduces every reported number, table, and figure with fixed seeds. A Python implementation of the methods is in preparation. 

\paragraph{Implementation Details}
All experiments are implemented in Python~3.12 with \texttt{numpy}~2.3,
\texttt{pandas}~2.3, \texttt{scipy}~1.16, and \texttt{matplotlib}~3.10; penalized
predictors are optimized with L-BFGS in \texttt{PyTorch}~2.7. FCI is run with \texttt{causal-learn}~0.1.4.7 (MIT License), and the census data
follow the ACSIncome task of \citet{ding2021retiring} (\texttt{folktables}~0.0.12,
MIT License); the underlying ACS PUMS are public-use microdata of the US Census
Bureau, subject to its terms of use. All experiments run locally
on a laptop (Apple M4 Pro, 24\,GB RAM) without a GPU. Once the census data are
loaded, a full run of the notebook takes a few minutes.

\subsection{Synthetic Data}
\label{app:synthetic_extra}

\subsubsection{Simulation and Penalty Selection}
\label{app:synthetic_details}

\paragraph{Generating the Data}
All synthetic experiments use SCM~\eqref{eq:fairness-scm} with intercepts in the
mediator and outcome equations,
\begin{align*}
X &:= \mathds{1}\{U_{XZ} > \tfrac{1}{2}(l+u)\}, &
Z &:= U_{XZ} + U_Z,\\
W &:= \alpha_0+\alpha_X X + \alpha_Z Z + U_W, &
Y &:= \beta_0 +\beta_X X + \beta_Z Z + \beta_W W + U_Y,
\end{align*}
where $U_{XZ}\sim \mathrm{Unif}(l,u)$ and
$U_Z,U_W,U_Y\sim \mathcal{N}(\mu,\sigma^2)$ are mutually independent and
independent of $U_{XZ}$. The source environment uses $(l,u)=(20,60)$,
$(\alpha_X,\alpha_Z)=(5,0.5)$, $(\beta_X,\beta_Z,\beta_W)=(5,1,2)$, $\mu=0$,
$\sigma^2=10$, and $(\alpha_0,\beta_0)=(50,10)$. The intercepts cancel in all
path-specific effects, which are $x\textit{-DE}=5$, $x\textit{-IE}=-10$,
$x\textit{-SE}=-40$, and $TV=55$. Unless stated otherwise, each experiment uses 25
seeds of $n=25\,000$ samples, split 70:30 into training and test data; MSE is
computed on the test split. Intervals are two-sided $95\%$ Student-$t$ intervals
across seeds.

\paragraph{Estimating the Effects}
Resid constructs its feature $W^*=W-\hat\alpha_X X$ with the estimate
$\hat\alpha_X$ from regressing $W$ on $(X,Z)$ on the training split. The effects of
all fitted predictors are then evaluated at the true mechanism using the closed
forms of Section~4, so that the indirect effect of Resid,
$-\hat\beta_{W^*}(\alpha_X-\hat\alpha_X)$, reflects its estimation error rather than
vanishing by construction. As a check of the implementation,
Table~\ref{tab:e0_recovery} plugs OLS estimates of the structural equations into
the closed forms: all intervals cover the true effects.

\begin{table}[ht]
\centering
\caption{Plug-in Recovery of the True Source Effects (25 Seeds).}
\label{tab:e0_recovery}
\small
\begin{tabular}{lrrc}
\toprule
Effect & True & Empirical mean & 95\% CI \\
\midrule
$x$-DE & $5.0$   & $5.021$   & $[4.990,\,5.052]$ \\
$x$-IE & $-10.0$ & $-10.000$ & $[-10.063,\,-9.938]$ \\
$x$-SE & $-40.0$ & $-39.984$ & $[-40.044,\,-39.924]$ \\
\bottomrule
\end{tabular}
\end{table}

\paragraph{Penalty Selection}
DP adds the penalty $\lambda\,TV(\hat Y)^2$ to the squared loss, and CLP adds the
penalty of Definition~\ref{def:causal_lagrange}. Since both penalties ignore
accuracy, we select $\lambda$ under an accuracy budget. A training sample is split
80:20 into fit and validation parts, and $\mathrm{MSE}_{\mathrm{ref}}=10.35$ is the
validation MSE of OLS. Among
$\lambda\in\{0\}\cup\{34$ log-spaced values in $[10^{-4},10^{8}]\}$ with validation
MSE at most $\kappa\,\mathrm{MSE}_{\mathrm{ref}}$, we select the one minimizing the
validation violation ($|TV(\hat Y)|$ for DP, $\max(|x\textit{-DE}|,|x\textit{-IE}|)$
for CLP) and reuse it across seeds. Table~\ref{tab:e1_lambda} reports the
selection for $\kappa=5$ (main text) and tighter budgets, including
$\kappa_{\mathrm{resid}}=2.61$, the relative validation error of Resid compared to OLS. Under no
budget does a penalized predictor approach admissibility.

\begin{table}[ht]
\centering
\caption{Penalty Selection under Accuracy Budgets $\kappa$. $\mathrm{MSE}_{\mathrm{ref}}=10.35$; violation is $|TV|$ for DP and $\max(|x\textit{-DE}|,|x\textit{-IE}|)$ for CLP, both on the validation split.}
\label{tab:e1_lambda}
\small
\begin{tabular}{lrrrrrr}
\toprule
& \multicolumn{3}{c}{DP} & \multicolumn{3}{c}{CLP} \\
\cmidrule(lr){2-4}\cmidrule(lr){5-7}
$\kappa$ & $\lambda$ & Val.\ MSE & Violation & $\lambda$ & Val.\ MSE & Violation \\
\midrule
$1.5$ & $0.015$ & $12.45$ & $51.79$ & $0.187$ & $14.00$ & $7.78$ \\
$2$   & $0.015$ & $12.45$ & $51.79$ & $0.187$ & $14.00$ & $7.78$ \\
$\kappa_{\mathrm{resid}}=2.61$ & $0.035$ & $20.99$ & $48.17$ & $0.433$ & $21.50$ & $6.11$ \\
$3$   & $0.035$ & $20.99$ & $48.17$ & $0.433$ & $21.50$ & $6.11$ \\
$5$ (main text) & $0.035$ & $20.99$ & $48.17$ & $1.000$ & $37.52$ & $4.17$ \\
\bottomrule
\end{tabular}
\end{table}

\subsubsection{Source Admissibility}
\label{app:e1_extra}

\begin{figure}[t]
    \centering
    \begin{subfigure}[t]{0.49\linewidth}
        \centering
        \includegraphics[width=\linewidth]{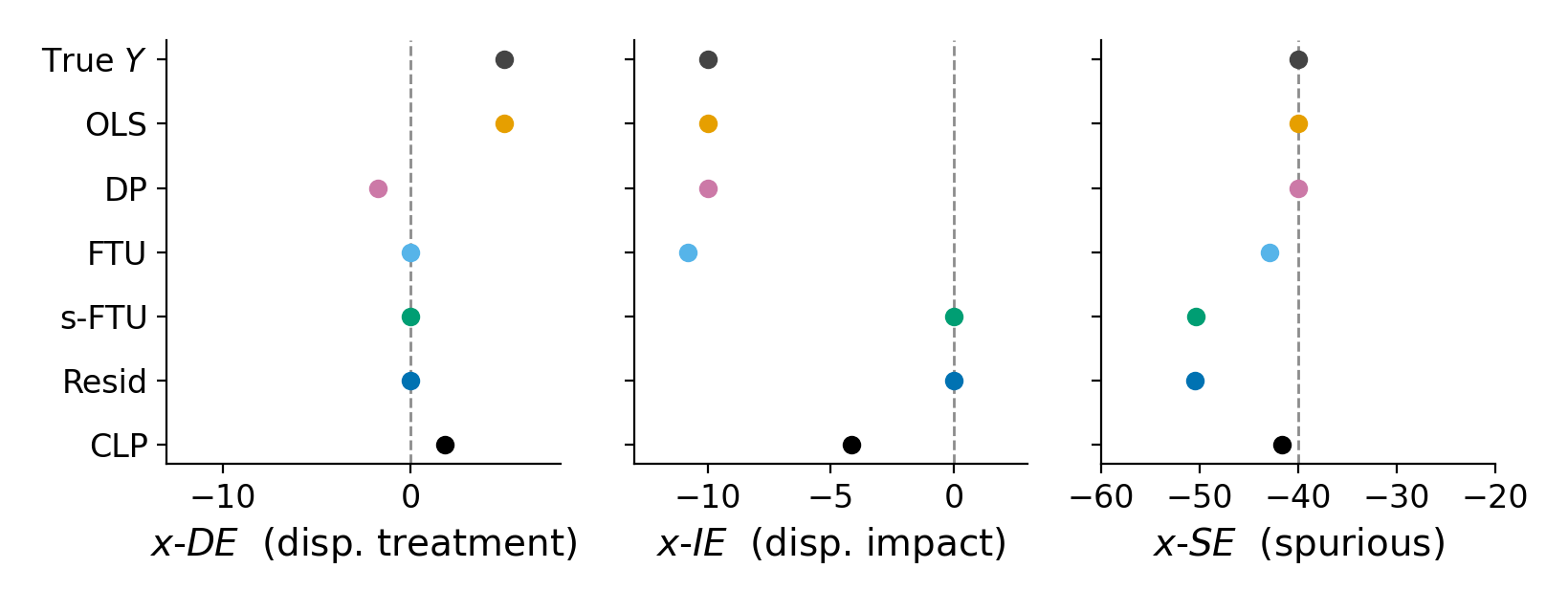}
        \caption{Path-Specific Effects.}
        \label{fig:e1_effects}
    \end{subfigure}
    \hfill
    \begin{subfigure}[t]{0.49\linewidth}
        \centering
        \includegraphics[width=\linewidth]{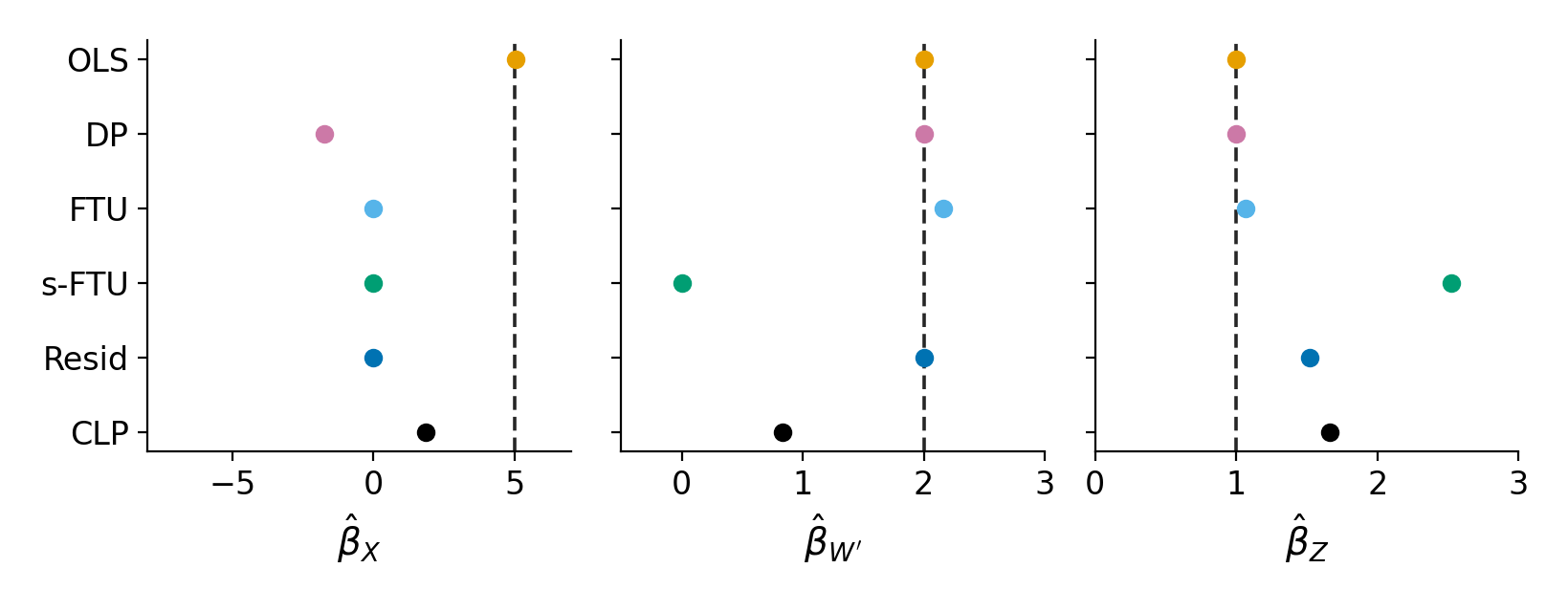}
        \caption{Fitted Coefficients.}
        \label{fig:e1_coefs}
    \end{subfigure}
    \caption{Source Path-Specific Effects (a) and Fitted Coefficients (b) of the Six
    Predictors, with the Outcome $Y$ as Reference; means and $95\%$ intervals over 25
    seeds.} 
    \label{fig:e1_appendix}
\end{figure}

Table~\ref{tab:e1_admissibility_full} and Figure~\ref{fig:e1_appendix} report the
source results. FTU removes the direct effect but loads more heavily on the
mediator ($\hat\beta_W=2.16$), which slightly increases its indirect effect to
$-10.80$. DP reduces $TV$ from $55.0$ to $48.2$ not by removing a path but by
introducing a negative direct effect ($-1.74$) that partially offsets the unchanged
indirect and spurious effects, illustrating the trading of effects discussed in
Section~\ref{subsec:admissibility_of_prior_works}. CLP shrinks the mediator
coefficient to $0.83$ but retains a direct effect of $1.84$.

\begin{figure}[t]
    \centering
    \begin{subfigure}[t]{0.32\linewidth}
        \centering
        \includegraphics[width=\linewidth]{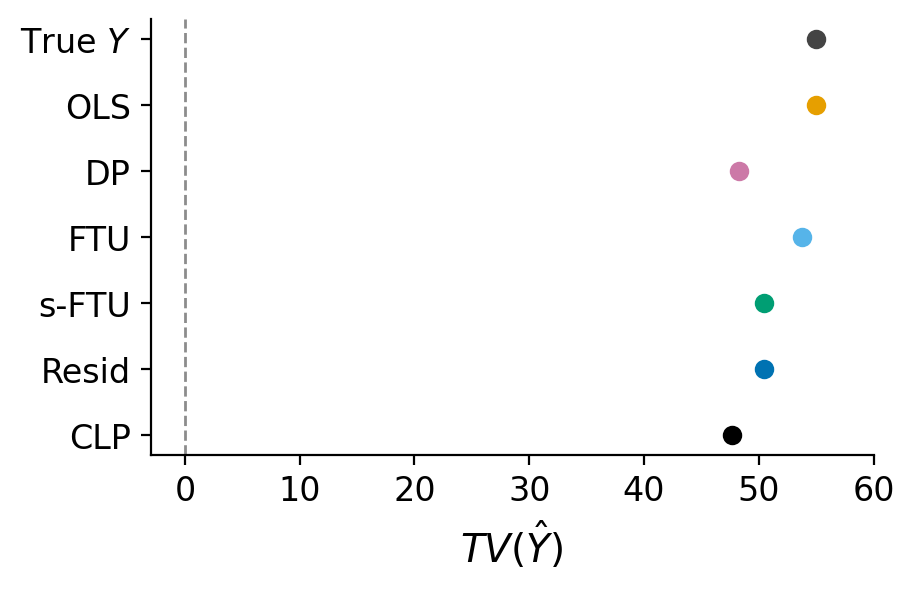}
        \caption{Aggregate Disparity $TV(\hat Y)$.}
        \label{fig:e1_tv}
    \end{subfigure}
    \hfill
    \begin{subfigure}[t]{0.32\linewidth}
        \centering
        \includegraphics[width=\linewidth]{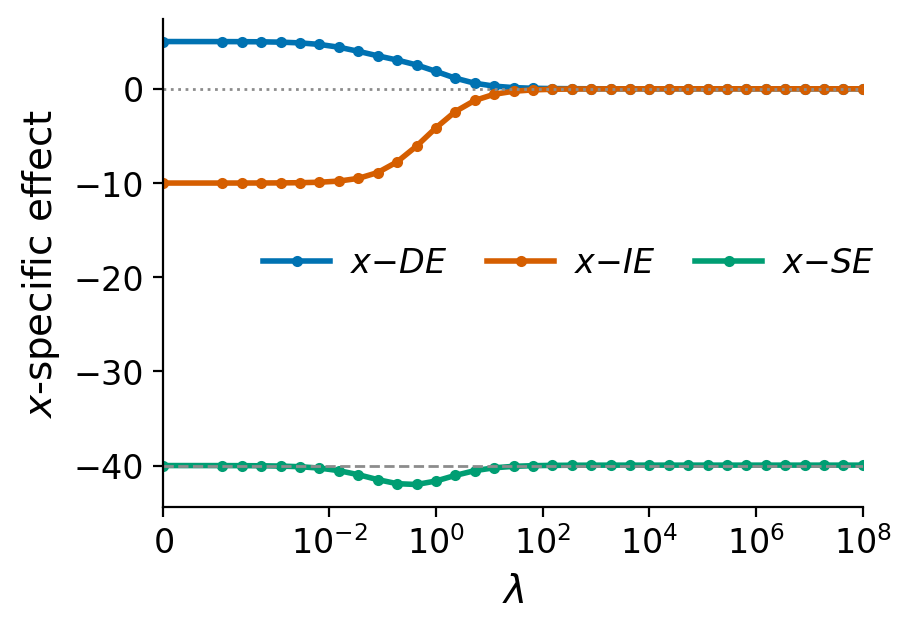}
        \caption{CLP Path: Effects.}
        \label{fig:e1_clp_effects}
    \end{subfigure}
    \hfill
    \begin{subfigure}[t]{0.32\linewidth}
        \centering
        \includegraphics[width=\linewidth]{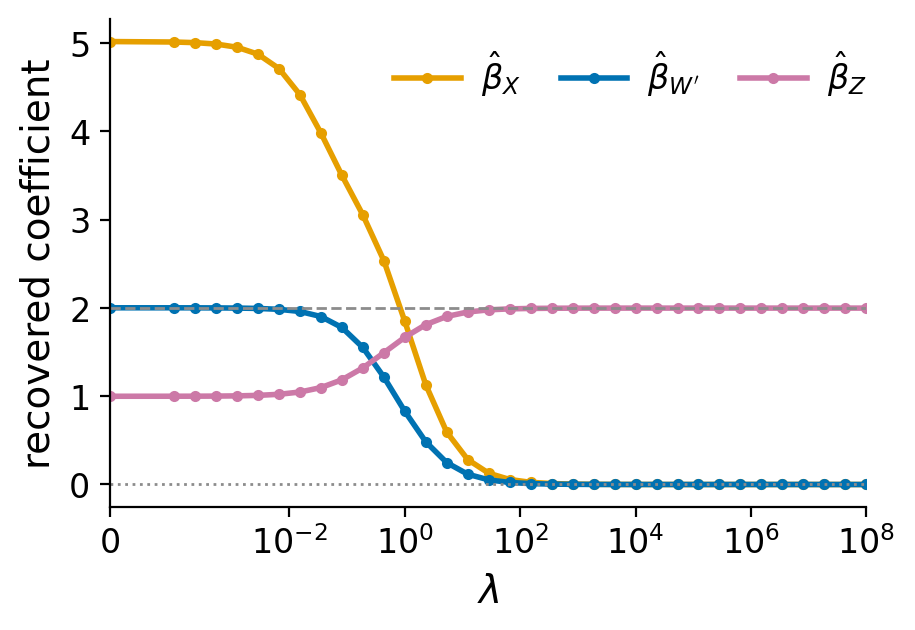}
        \caption{CLP Path: Coefficients.}
        \label{fig:e1_clp_coefs}
    \end{subfigure}
    \caption{Aggregate Disparity and CLP Penalty Path. (a) Aggregate disparity of the
    source predictors (25 seeds); the outcome has $TV(Y)=55$. (b, c) CLP along its
    penalty path.}  
    \label{fig:e1_tv_clp}
\end{figure}

Both admissible predictors have a larger spurious effect than the outcome
($-50.5$ vs.\ $-40$): without access to $X$, they load more heavily on age
($\hat\beta_Z=2.52$ for s-FTU and $1.52$ for Resid, vs.\ $\beta_Z=1$), which acts as
a proxy for $X$ through the shared confounder. Our admissibility notion permits
this, since it treats disparities transmitted through the confounder as
non-discriminatory, but admissibility thus does not imply a small aggregate
disparity ($TV\approx50.5$ for both, Figure~\ref{fig:e1_tv}).

\paragraph{CLP Penalty Path}
Along the full penalty path (Figures~\ref{fig:e1_clp_effects}
and~\ref{fig:e1_clp_coefs}, 15 seeds), $\hat\beta_X$ and $\hat\beta_W$ approach zero
and $\hat\beta_Z$ approaches $\beta_Z+\alpha_Z\beta_W=2$, so CLP converges to the
s-FTU form of Corollary~\ref{cor:lagrange_admissibility}. Within the accuracy
budget, the penalty stops well before this limit.

\begin{table}[t]
\centering
\caption{Source Admissibility on Synthetic Data (25 Seeds). Effects at the true mechanism; MSE on held-out data. DP and CLP use $\kappa=5$.}
\label{tab:e1_admissibility_full}
\scriptsize
\setlength{\tabcolsep}{3.2pt}
\begin{tabular}{lrrrrrrrrc}
\toprule
Predictor & $TV$ & $x$-DE & 95\% CI & $x$-IE & 95\% CI & $x$-SE & MSE & 95\% CI & Adm. \\
\midrule
OLS   & 55.01 &  5.02 & $[4.98,\,5.06]$   & -10.00 & $[-10.01,\,-9.98]$  & -40.00 & 10.02 & $[10.0,\,10.1]$ & \xmark \\
DP    & 48.24 & -1.74 & $[-1.79,\,-1.70]$ & -10.00 & $[-10.01,\,-9.98]$  & -39.99 & 21.46 & $[21.3,\,21.6]$ & \xmark \\
FTU   & 53.74 &  0.00 & $[0.00,\,0.00]$   & -10.80 & $[-10.81,\,-10.78]$ & -42.94 & 11.60 & $[11.5,\,11.7]$ & \xmark \\
s-FTU & 50.45 &  0.00 & $[0.00,\,0.00]$   &   0.00 & $[0.00,\,0.00]$     & -50.45 & 67.10 & $[66.6,\,67.6]$ & \cmark \\
Resid & 50.47 &  0.00 & $[0.00,\,0.00]$   &  -0.01 & $[-0.10,\,0.07]$    & -50.46 & 27.04 & $[26.7,\,27.3]$ & \cmark \\
CLP   & 47.65 &  1.84 & $[1.82,\,1.85]$   &  -4.17 & $[-4.20,\,-4.14]$   & -41.65 & 37.55 & $[37.1,\,38.0]$ & \xmark \\
\bottomrule
\end{tabular}
\end{table}

\subsubsection{Mechanism Shifts}
\label{app:all_shifts}

\begin{figure}[htbp]
    \centering
    \begin{subfigure}{\linewidth}
        \centering
        \includegraphics[width=0.9\linewidth]{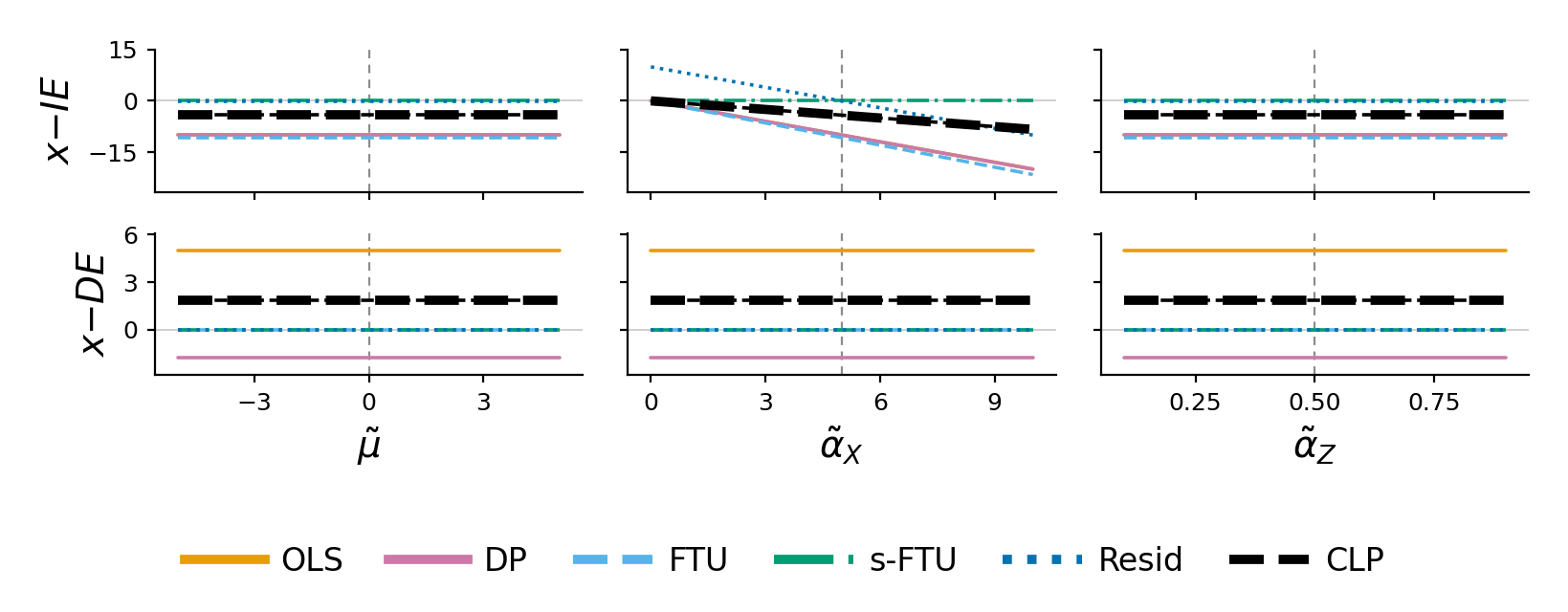}
        \caption{Direct and Indirect Effects: $\mu$, $\alpha_X$, and $\alpha_Z$.}
        \label{fig:e2_mu_alpha}
    \end{subfigure}\\[4pt]
    \begin{subfigure}{\linewidth}
        \centering
        \includegraphics[width=\linewidth]{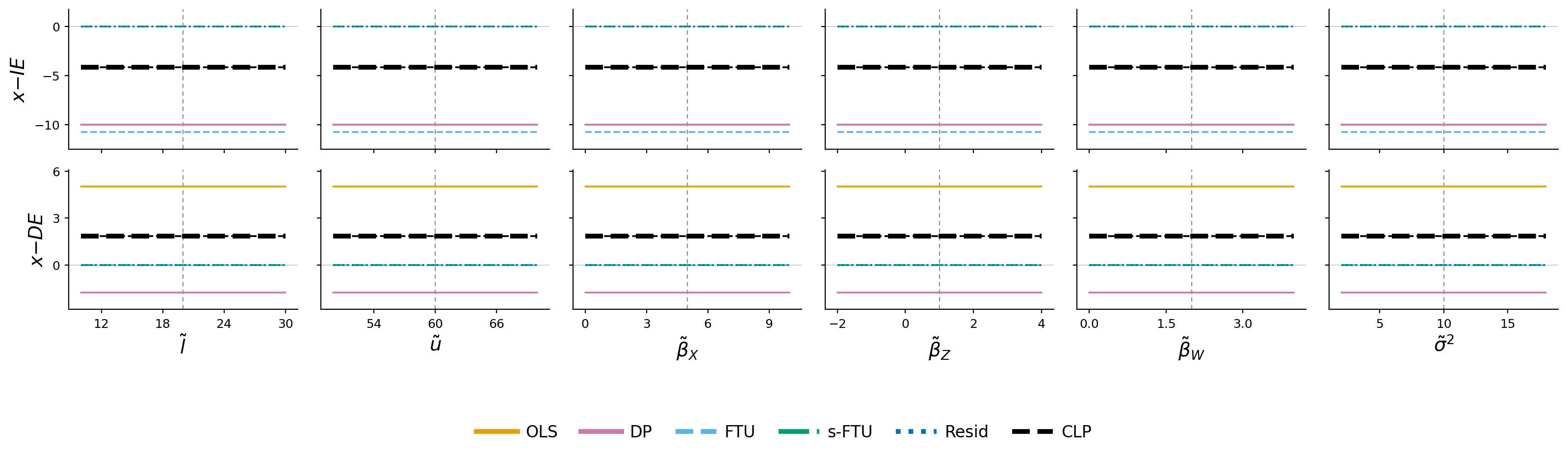}
        \caption{Direct and Indirect Effects: All Remaining Parameters.}
        \label{fig:e2_remaining}
    \end{subfigure}\\[4pt]
    \begin{subfigure}{\linewidth}
        \centering
        \includegraphics[width=0.6\linewidth]{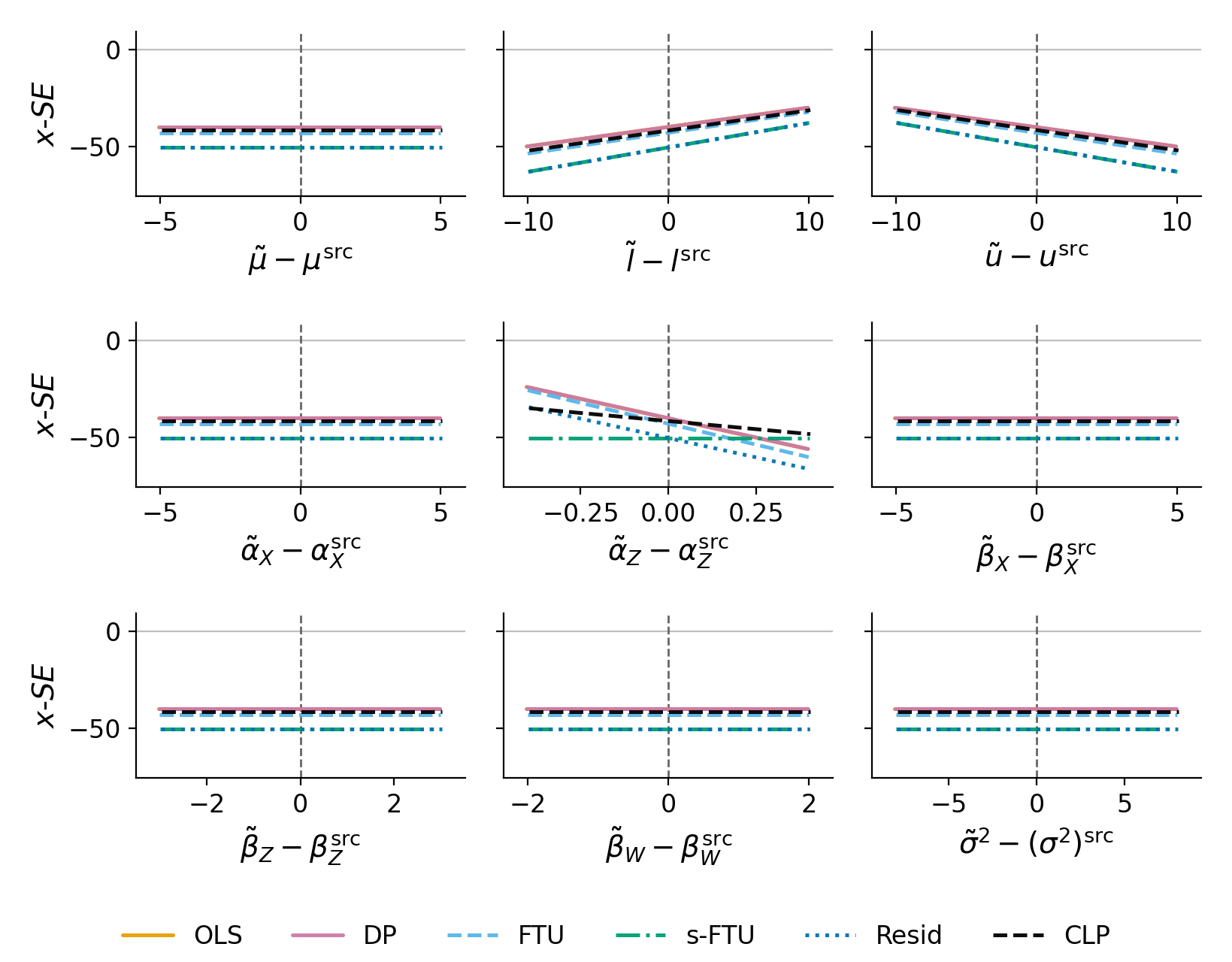}
        \caption{Spurious Effect under All Shifts.}
        \label{fig:e3_spurious}
    \end{subfigure}
    \caption{Effects of the Source Predictors under Single-Parameter Mechanism Shifts
    (25 Seeds). Only $\alpha_X$ changes an admissibility-relevant effect (a, b).}
    \label{fig:e2_all_shifts}
\end{figure}

For each seed, all predictors are fit once on the source sample, and their effects
are evaluated in target environments in which a single structural parameter is
shifted over a grid of 13 values: $\mu\pm5$, $l\pm10$, $u\pm10$, $\alpha_X\pm5$,
$\alpha_Z\pm0.4$, $\beta_X\pm5$, $\beta_Z\pm3$, $\beta_W\pm2$, and $\sigma^2\pm8$.
Figure~\ref{fig:e2_all_shifts} confirms Theorem~\ref{thm:fic}: the direct effect of
every source predictor is constant under all shifts, and the indirect effect
changes only under shifts in $\alpha_X$, linearly and with slope
$-\hat\beta_{W'}a$; s-FTU remains admissible throughout. This justifies reporting
only $\alpha_X$-shifts in the main text. The spurious effect
(Figure~\ref{fig:e3_spurious}) varies with the confounding mechanism, e.g., with
$(l,u)$ and $\alpha_Z$, but is not part of our consideration of admissibility.

\subsubsection{Invariance-Accuracy Frontier: Additional Results}
\label{app:frontier_extra}

\paragraph{Frontier}
In Figure~\ref{fig:e3_e4} (bottom), the held-out MSE matches the closed form of
Proposition~\ref{prop:frontier} in levels, not only in differences: s-FTU attains
$67.10$ (theory $67.01$), Resid $27.05$ ($27.01$), and Resid$_\tau$ $37.10$
($37.01$).

\begin{figure}[!t]
    \centering
    \begin{subfigure}[t]{0.32\linewidth}
        \centering
        \includegraphics[width=\linewidth]{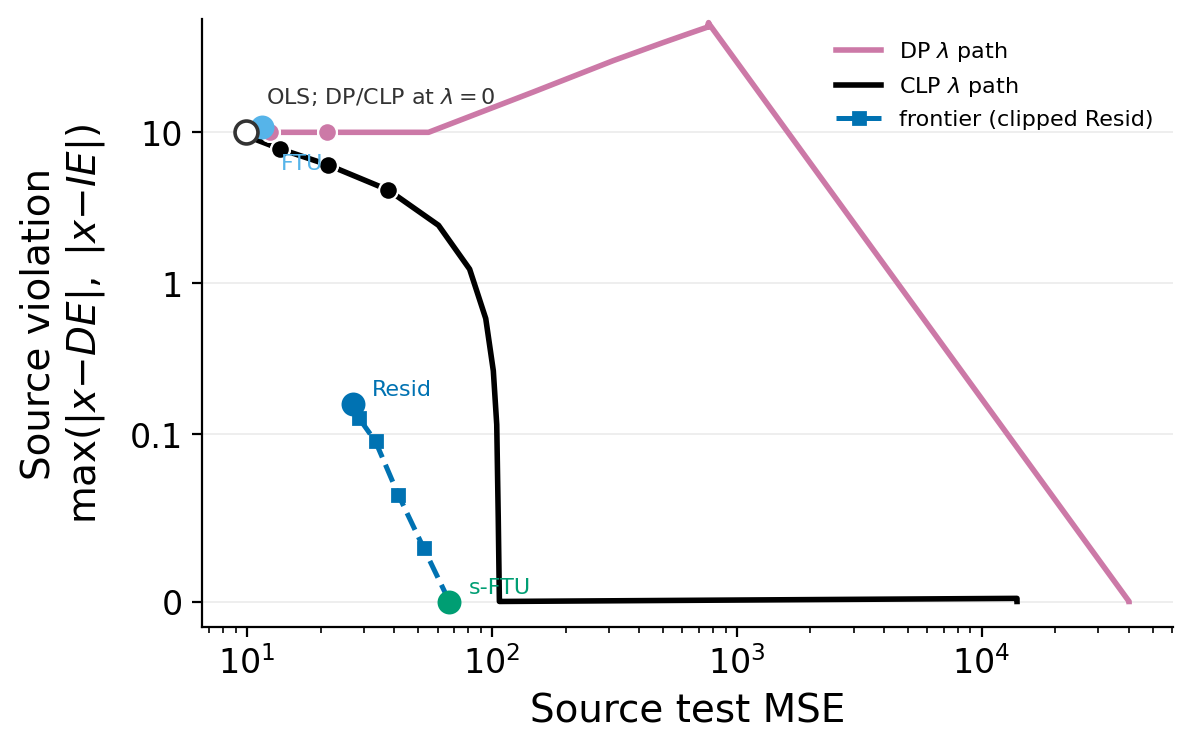}
        \caption{Fairness-Accuracy Plane.}
        \label{fig:e4_plane}
    \end{subfigure}
    \hfill
    \begin{subfigure}[t]{0.32\linewidth}
        \centering
        \includegraphics[width=\linewidth]{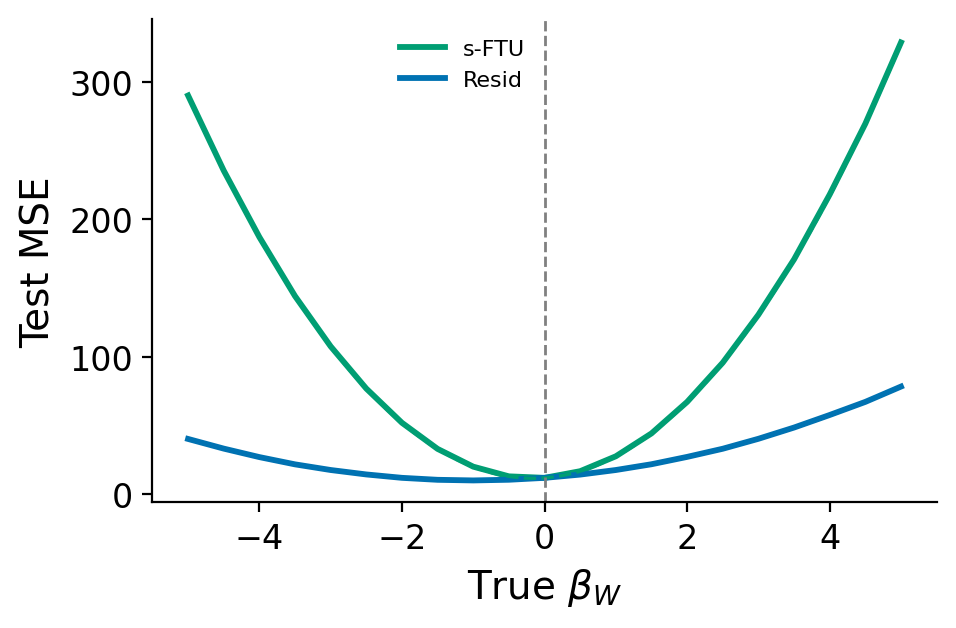}
        \caption{Varying $\beta_W$.}
        \label{fig:e4_beta_w}
    \end{subfigure}
    \hfill
    \begin{subfigure}[t]{0.32\linewidth}
        \centering
        \includegraphics[width=\linewidth]{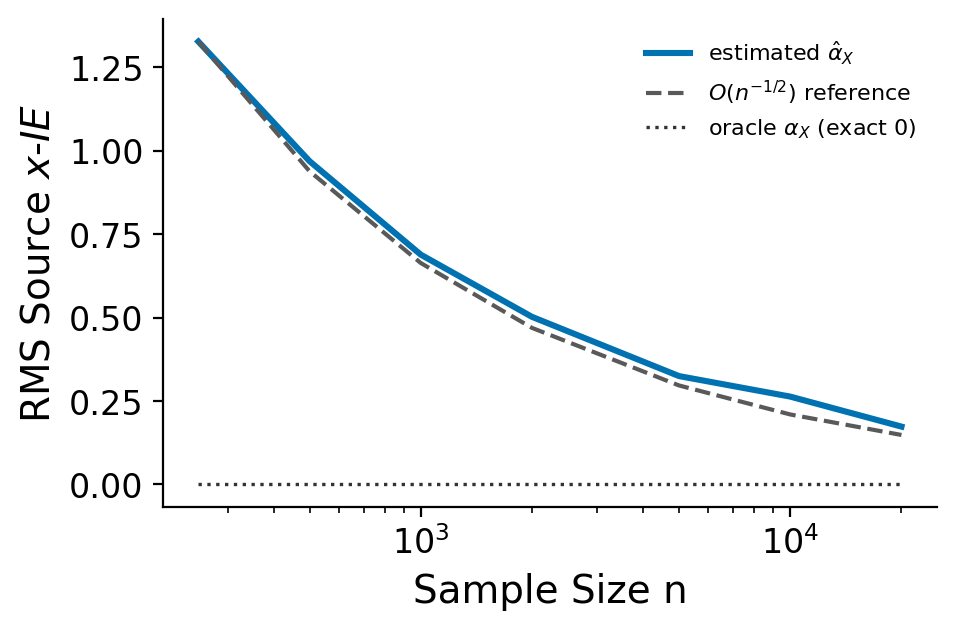}
        \caption{Finite-Sample $\hat\alpha_X$.}
        \label{fig:e5_finite_sample_alpha}
    \end{subfigure}
    \caption{Additional Synthetic Results. (a) Held-out MSE against source violation,
    with the penalty paths of DP and CLP and the penalties selected under each budget
    (filled markers). (b) Held-out MSE of s-FTU and Resid as $\beta_W$ varies, with
    theoretical values (dashed). (c) RMS source indirect effect of Resid with estimated
    $\hat\alpha_X$ against $n$ (100 seeds per $n$), with an $n^{-1/2}$ reference.}
    \label{fig:e4_e5_appendix}
\end{figure}

\paragraph{Fairness-Accuracy Plane}
Figure~\ref{fig:e4_plane} places every predictor by its held-out MSE and source
violation $\max(|x\textit{-DE}|,|x\textit{-IE}|)$, together with the full penalty
paths of DP and CLP. The admissible predictors and the clipped frontier have a
violation of at most $0.16$ at every accuracy level, reflecting only the estimation
error in $\hat\alpha_X$. At an MSE no larger than that of Resid ($27.0$), the
smallest violation along the CLP path is $6.1$, and along the DP path $10.0$,
since DP leaves the indirect effect untouched. Admissibility is thus reached only
by the structural forms of Theorem~\ref{thm:characterization}, not by penalties
at comparable accuracy.

\paragraph{Varying $\beta_W$}
Figure~\ref{fig:e4_beta_w} compares the two admissible forms with their
theoretical MSEs as the true $\beta_W$ varies. At $\beta_W=0$, they coincide
($11.88$); as $|\beta_W|$ grows, their gap grows as $\beta_W^2\sigma^2$, e.g., $40.0$ at $\beta_W=2$ and $250$ at $\beta_W=-5$.

\subsubsection{Finite-Sample Estimation of $\alpha_X$}
\label{app:finite_sample_alpha}

With the population coefficient $\alpha_X$, Resid is exactly admissible; with the
estimate $\hat\alpha_X$, it leaves the source indirect effect
$-\hat\beta_{W^*}(\alpha_X-\hat\alpha_X)$.\\
We quantify it for
$n\in\{250,500,1000,2000,5000,10000,20000\}$ with 100 seeds each.
Figure~\ref{fig:e5_finite_sample_alpha} shows that its root mean square over seeds,
i.e., its typical magnitude, decreases from $1.33$ at $n=250$ to $0.17$ at
$n=20\,000$, in line with the $n^{-1/2}$ rate, whereas the oracle version is exactly zero. The source
violation of plug-in Resid is thus estimation error that vanishes at the parametric rate.

\pagebreak
\subsection{Nonlinear Mediator: Simulation Details}
\label{app:nonlinear_sim}

\paragraph{Data.} We use the SCM of Section~\ref{sec:experiments_synthetic} with the nonlinear mediator
\begin{equation*}
    W := 50 + \alpha_X X + \alpha_Z Z + \gamma\,X(Z - z_c) + U_W,
\end{equation*}
with $\alpha_X = 5$, $\alpha_Z = 0.5$, $\gamma = 0.1$, and $z_c = 40$, the midpoint of the support of $U_{XZ}\sim\mathrm{Uniform}(20,60)$. The outcome mechanism and all other parameters are as in the linear setting. All noises are Laplace with mean $0$ and variance $10$, except $U_Z$, whose variance we raise to $100$ so that both groups are observed at every age, which the nonparametric estimator requires. The effect of $X$ on $W$ at age $z$ is $\alpha_X + \gamma(z - z_c)$, so with $\mathbb{E}[Z\mid x_0] = 30$, we obtain $\bar\alpha_X = 5 + 0.1\,(30 - 40) = 4$. We use 10 seeds of $n = 25{,}000$ samples (70:30 split).

\paragraph{Estimation.} The nonparametric estimate of $\bar\alpha_X$ rounds age to integers, pools adjacent ages until each cell contains at least 30 units of each group, and averages the within-cell differences in mean $W$ between the groups over the units with $X = x_0$. The OLS estimate is the coefficient of $X$ in the regression of $W$ on $(1, X, Z)$. Both residualized predictors then regress $Y$ on $(1, Z, W - \hat\alpha X)$ with the respective estimate $\hat\alpha$.

\paragraph{Effects.} To check Theorem~\ref{thm:fic} independently of its closed form, we compute the indirect effect of a frozen predictor from its counterfactual definition. We draw $400{,}000$ units from the (target) SCM, keep those with $X = x_0$, and evaluate the transformed mediator under $do(X = x_0)$ and $do(X = x_1)$ with the same $(Z, U_W)$.

\paragraph{Shifts.} We shift the mechanism by $\tilde\alpha_X - \alpha_X \in [-2, 2]$ and the composition by shifting all ages by the same amount, $\mathbb{E}[\tilde U_Z] \in [-10, 10]$, which changes $\bar\alpha_X$ by $\gamma$ times the shift. As a control, we repeat the composition shift with a linear mediator ($\gamma = 0$). Across both shifts, the simulated indirect effect deviates from Theorem~\ref{thm:fic}(ii) by at most $0.004$. In the linear control, it stays constant at $-0.05$, the effect of the estimation error in $\hat{\bar\alpha}_X$, under every composition shift.

\paragraph{Frontier.} We clip $|\hat\beta_{W^*}|$ to $\tau \in [0, 1.5\,|\hat\beta_{W^*}|]$ and refit the intercept and the coefficient of $Z$. The least-squares constants of Proposition~\ref{prop:frontier} are computed on $400{,}000$ units, giving $\beta^{\mathrm{LS}}_{W^*} = 2.17$ and $\sigma^2_{W^*\mid Z} = 10.57$. The test MSE deviates from the predicted frontier by at most $0.30$, i.e., $0.4\%$.

\subsection{Real-World Case Study}
\label{app:real_extra}

\subsubsection{The Data}
\label{app:real_preprocessing}

\begin{figure}[t]
    \centering
    \includegraphics[width=0.7\linewidth]{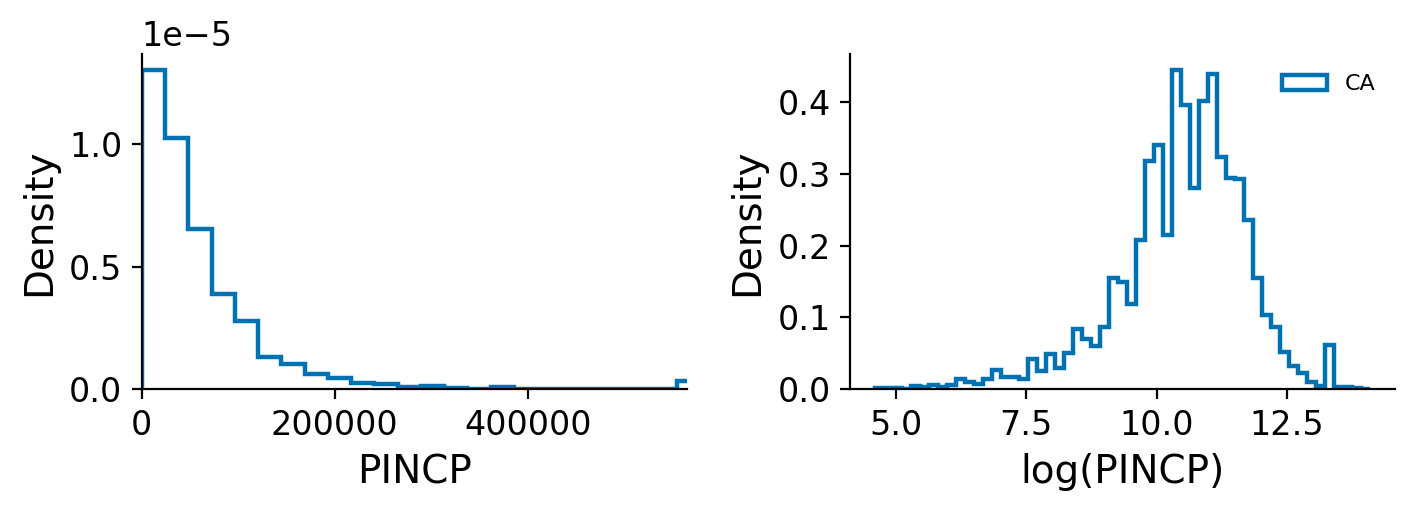}
    \caption{Annual Personal Income in the California Source Sample, Raw (Left) and
    Log-Transformed (Right).}
    \label{fig:real_income}
\end{figure}

We use the 2018 one-year ACS Public Use Microdata Sample, de-identified
person-level microdata released by the US Census Bureau, restricted as in the
ACSIncome task of \citet{ding2021retiring} to persons older than 16 with positive
weekly working hours and an annual income of at least $100$ dollars. $X$ is sex
($0$ female, $1$ male), $Z$ is age, and $Y$ is log annual personal income, which
removes most of the skew of income (Figure~\ref{fig:real_income}). The mediator
$W$ maps the ordinal schooling variable \texttt{SCHL} to approximate years: $0$ for
no schooling, preschool, and kindergarten; the grade number for grades $1$--$12$
(high-school diploma or GED: $12$); $13$ for less than one year and $14$ for one
or more years of college without a degree; and $14$, $16$, $18$, $19$, and $21$ for
associate's, bachelor's, master's, professional, and doctoral degrees.

California is the source environment: $195\,733$ of its $378\,817$ person records
($51.7\%$) pass the filters, $52.8\%$ of them male. Women have on average $0.39$
more years of schooling than men ($14.19$ vs.\ $13.80$), work $4.6$ fewer hours per
week, and have a lower median income ($35\,000$ vs.\ $48\,000$ dollars). The other
49 states, the District of Columbia (DC), and Puerto Rico are the 51 targets, with
$3\,067$ (Wyoming) to $135\,977$ (Texas) records. Our loading code applies the
filters to each state file while it is streamed and stores only aggregate
results. 

\subsubsection{Causal Graph and Estimated SCM}
\label{app:real_fci}

\paragraph{Causal Discovery}
To check whether the data are compatible with the SFM, we run FCI
\citep{spirtes2000causation} with the Fisher-$z$ test at level $0.01$ on $50\,000$
California records of $(X,Z,W,Y)$, once on the data alone and once with temporal
ordering (sex and age before education before income).
Table~\ref{tab:real_fci} reports both runs. Without the latter, FCI
finds every SFM edge except $X$--$Z$, with no edge or orientation contradicting the
SFM; with it, all edges are oriented as in the SFM. The missing $X$--$Z$ edge indicates that the spurious
path is negligible. However, the Fisher-$z$ test assumes continuous, approximately
Gaussian variables. Thus it is to be viewed as a compatibility check, not as an exact identification
of the graph.

\begin{table}[t]
\centering
\caption{FCI Output for the California Source Sample ($n=50\,000$, Fisher-$z$,
level $0.01$);  \texttt{o-o} denotes an edge with both ends undetermined.}
\label{tab:real_fci}
\small
\begin{tabular}{lcc}
\toprule
Edge & Data only & With temporal background knowledge \\
\midrule
$X$ -- $W$ & \texttt{o->} & \texttt{-->} \\
$X$ -- $Y$ & \texttt{o->} & \texttt{-->} \\
$Z$ -- $W$ & \texttt{o->} & \texttt{-->} \\
$Z$ -- $Y$ & \texttt{o->} & \texttt{-->} \\
$W$ -- $Y$ & \texttt{o-o} & \texttt{-->} \\
$X$ -- $Z$ & none & none \\
\bottomrule
\end{tabular}
\end{table}

\begin{table}[t]
\centering
\caption{Estimated California SCM. OLS estimates with standard errors on $35\,000$
training records; $R^2$ and MSE on $15\,000$ held-out records.}
\label{tab:real_lm}
\small
\begin{tabular}{lrrrr}
\toprule
& \multicolumn{2}{c}{$W\sim X+Z$} & \multicolumn{2}{c}{$Y\sim X+Z+W$} \\
\cmidrule(lr){2-3}\cmidrule(lr){4-5}
Term & Estimate & Std.\ error & Estimate & Std.\ error \\
\midrule
Intercept & $13.909$ & $0.059$ & $7.373$ & $0.029$ \\
$X$       & $-0.385$ & $0.037$ & $0.415$ & $0.011$ \\
$Z$       & $0.0071$ & $0.0012$ & $0.0289$ & $0.0004$ \\
$W$       & --       & --       & $0.118$ & $0.002$ \\
\midrule
$R^2$ & \multicolumn{2}{c}{$0.005$} & \multicolumn{2}{c}{$0.255$} \\
MSE   & \multicolumn{2}{c}{$11.95$} & \multicolumn{2}{c}{$1.134$} \\
\bottomrule
\end{tabular}
\end{table}

\paragraph{Fitting the SCM}
Table~\ref{tab:real_lm} reports the two fitted equations for $W$ and $Y$ on a California
subsample as it is used for fitting predictors. Women have $0.39$ more years of
schooling than men of the same age ($\hat\alpha_X=-0.385$), and one year of
schooling is associated with about $12\%$ higher income ($\hat\beta_W=0.118$). The
mediator equation explains little variance (held-out $R^2=0.005$), which does not
matter here: only its slope $\alpha_X$ enters the indirect effect, and it is
estimated precisely.

\subsubsection{California Source Admissibility}
\label{app:real_source_extra}

The six predictors are fit on 25 random subsamples of $50\,000$ California records,
each split 70:30. Since the true mechanism is unknown, source effects are plug-in
estimates, and the indirect effect of Resid vanishes by construction. Penalties are
selected per subsample as in Appendix~\ref{app:synthetic_details}. Even the largest
penalty on the grid, $\lambda=10^{8}$, raises the validation MSE by less than
$20\%$, so for every budget $\kappa\ge1.5$, including $\kappa=5$, DP and CLP reach
their strong-penalty limits; only $\kappa_{\mathrm{resid}}=1.03$ binds.

\begin{figure}[t]
    \centering
    \begin{subfigure}[t]{0.49\linewidth}
        \centering
        \includegraphics[width=\linewidth]{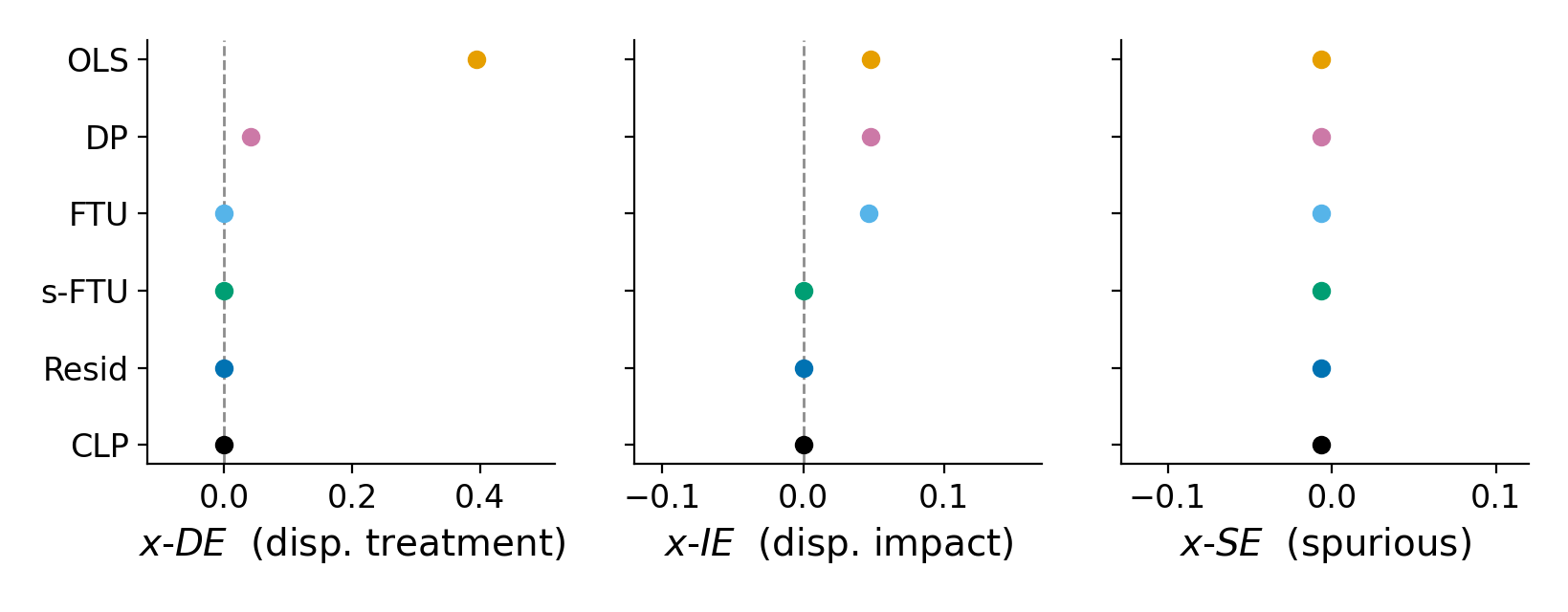}
        \caption{Path-Specific Effects.}
    \end{subfigure}
    \hfill
    \begin{subfigure}[t]{0.49\linewidth}
        \centering
        \includegraphics[width=\linewidth]{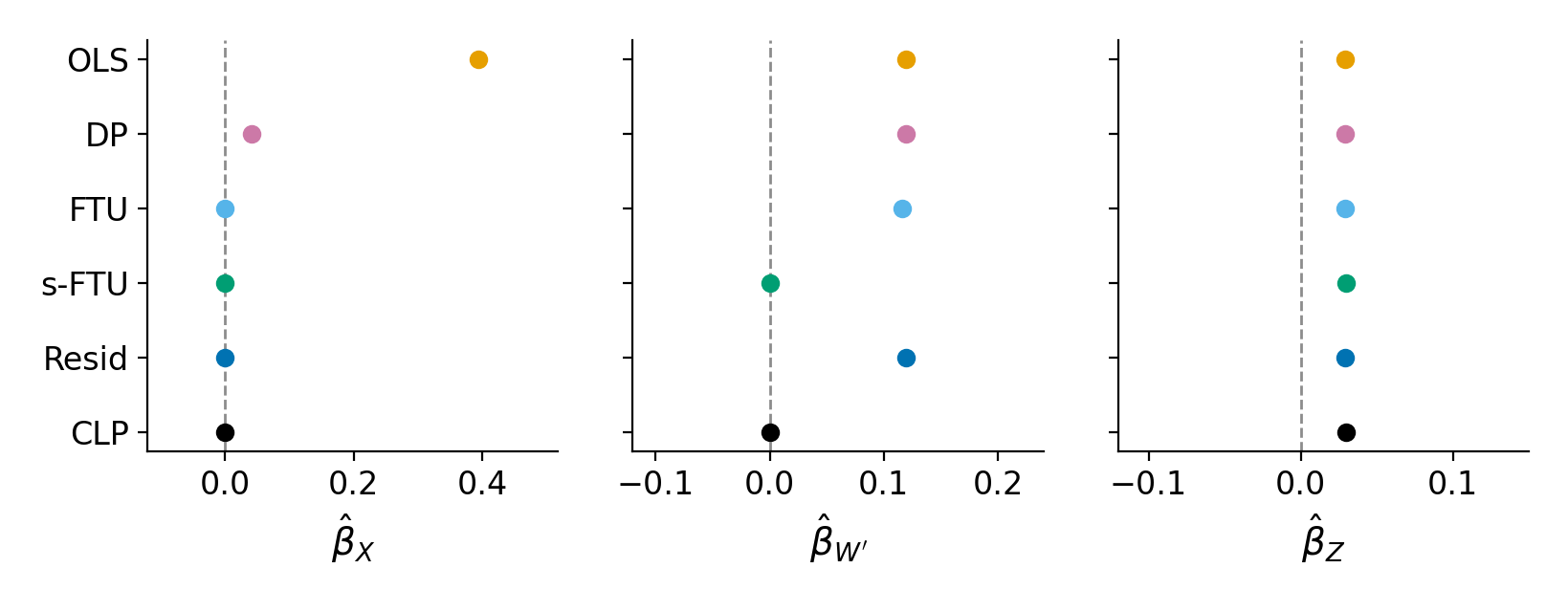}
        \caption{Fitted Coefficients.}
    \end{subfigure}\\[4pt]
    \begin{subfigure}[t]{0.32\linewidth}
        \centering
        \includegraphics[width=\linewidth]{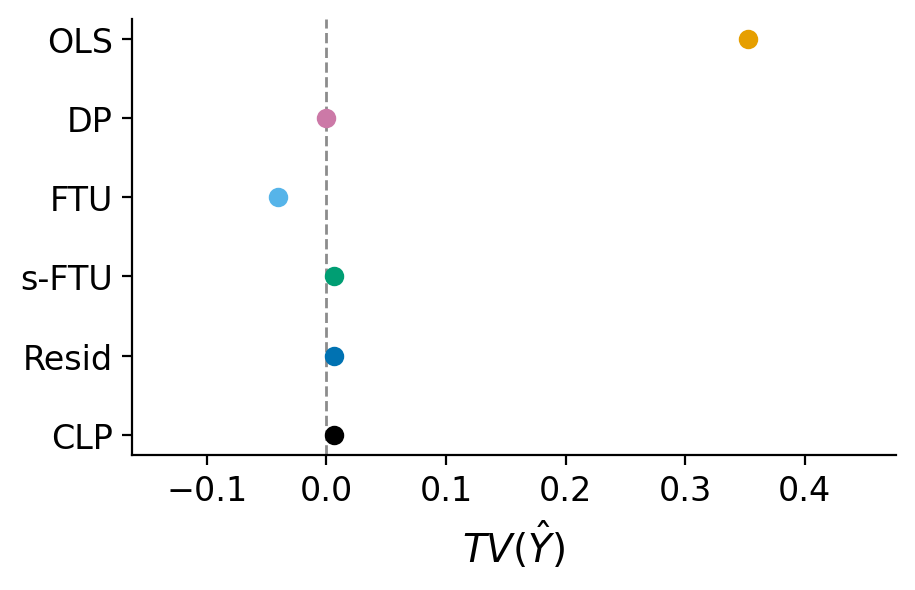}
        \caption{Aggregate Disparity.}
    \end{subfigure}
    \hfill
    \begin{subfigure}[t]{0.32\linewidth}
        \centering
        \includegraphics[width=\linewidth]{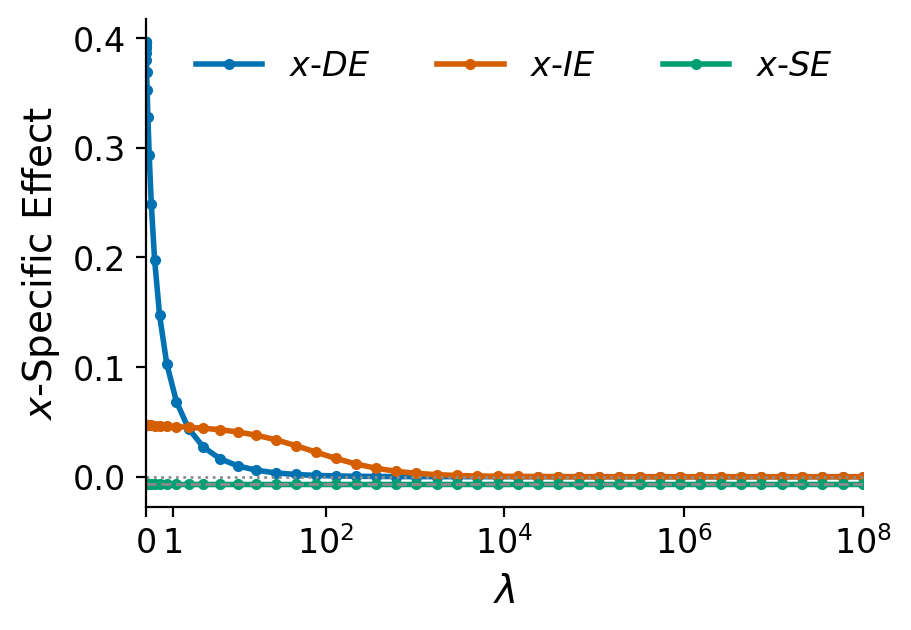}
        \caption{CLP Path: Effects.}
    \end{subfigure}
    \hfill
    \begin{subfigure}[t]{0.32\linewidth}
        \centering
        \includegraphics[width=\linewidth]{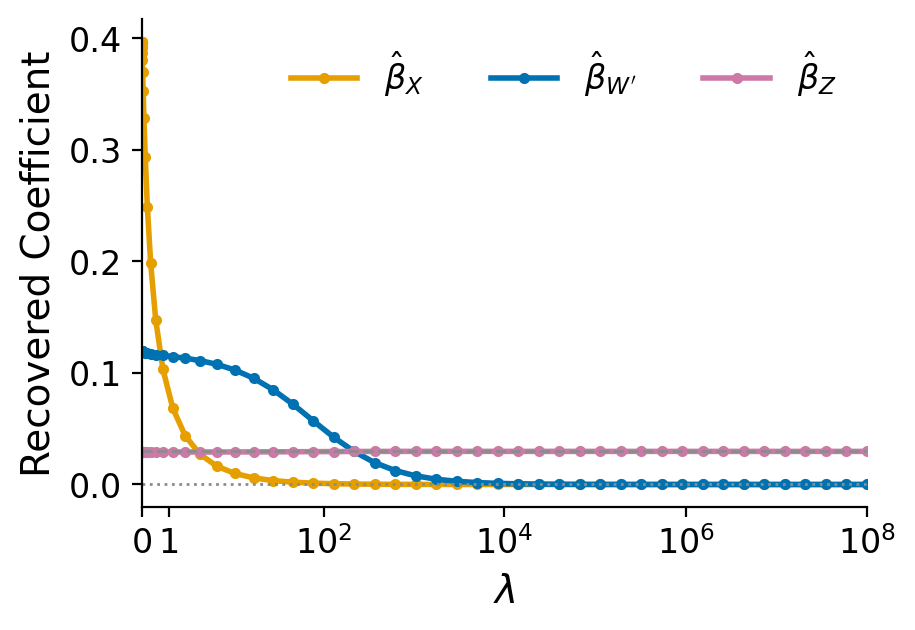}
        \caption{CLP Path: Coefficients.}
    \end{subfigure}
    \caption{California Source Predictors (25 Subsamples): (a) path-specific effects,
    (b) fitted coefficients, (c) aggregate disparity, and (d, e) CLP along its penalty
    path.}        
    \label{fig:real_r2}
\end{figure}

Table~\ref{tab:real_admissibility_full} and Figure~\ref{fig:real_r2} report the
results. CLP coincides with s-FTU because, with a negligible spurious path, its
spurious-effect penalty no longer pulls the age coefficient away from its
least-squares value. DP removes the aggregate disparity by trading effects, as in
the synthetic experiments: its direct effect of $0.042$ offsets the indirect effect
of $0.048$ and the small spurious effect, so that
$TV=x\textit{-DE}-x\textit{-IE}-x\textit{-SE}\approx0$ while both path-specific
effects remain.

\begin{table}[t]
\centering
\caption{California Source Admissibility. 25 subsamples; plug-in effects; MSE on
held-out data; DP and CLP use $\kappa=5$.}
\label{tab:real_admissibility_full}
\scriptsize
\setlength{\tabcolsep}{3.2pt}
\begin{tabular}{lrrrrrrrrc}
\toprule
Predictor & $TV$ & $x$-DE & 95\% CI & $x$-IE & 95\% CI & $x$-SE & MSE & 95\% CI & Adm. \\
\midrule
OLS   & 0.352  & 0.394 & $[0.390,\,0.398]$ & 0.048 & $[0.047,\,0.050]$ & -0.006 & 1.130 & $[1.123,\,1.137]$ & \xmark \\
DP    & 0.000  & 0.042 & $[0.039,\,0.044]$ & 0.048 & $[0.047,\,0.050]$ & -0.006 & 1.161 & $[1.154,\,1.167]$ & \xmark \\
FTU   & -0.040 & 0.000 & $[0.000,\,0.000]$ & 0.047 & $[0.045,\,0.048]$ & -0.007 & 1.168 & $[1.161,\,1.175]$ & \xmark \\
s-FTU & 0.007  & 0.000 & $[0.000,\,0.000]$ & 0.000 & $[0.000,\,0.000]$ & -0.007 & 1.329 & $[1.322,\,1.336]$ & \cmark \\
Resid & 0.007  & 0.000 & $[0.000,\,0.000]$ & 0.000 & $[0.000,\,0.000]$ & -0.007 & 1.159 & $[1.153,\,1.166]$ & \cmark \\
CLP   & 0.006  & 0.000 & $[0.000,\,0.000]$ & 0.000 & $[0.000,\,0.000]$ & -0.006 & 1.329 & $[1.322,\,1.336]$ & \cmark \\
\bottomrule
\end{tabular}
\end{table}

\subsubsection{Evaluation Across States}
\label{app:real_design}

\paragraph{Estimating Shift and Indirect Effect}
Each source predictor is evaluated in every target state without refitting. Each
state is split at random into two disjoint halves. On the \emph{mechanism half}, OLS
of $W$ on $(1,X,Z)$ gives $\hat\alpha_X^e$ and the shift
$\Delta\hat\alpha_X^e=\hat\alpha_X^e-\hat\alpha_X^{\mathrm{CA}}$. On the
\emph{evaluation half}, the mediator contrast is estimated nonparametrically from
cell means $\hat\mu_e(x,z)$ of $W$ by sex and single year of age, pooling adjacent
ages until every cell has at least $30$ records of each sex,
\begin{equation*}
\hat\alpha^e_{\mathrm{np}}=\frac{1}{n_0}\sum_{i:X_i=0}\big[\hat\mu_e(1,Z_i)-\hat\mu_e(0,Z_i)\big].
\end{equation*}
The indirect effect of Resid in state $e$ is then
$-\hat\beta_{W^*}(\hat\alpha^e_{\mathrm{np}}-\hat\alpha_X^{\mathrm{CA}})$, with
standard error $|\hat\beta_{W^*}|$ times the bootstrap standard error of
$\hat\alpha^e_{\mathrm{np}}$ ($300$ resamples). Since the two coordinates of every
state are estimated on disjoint data, their estimation errors are independent and
cannot induce a spurious relation. State-level quantities are averaged over the 25
source predictors.

\subsubsection{Slope Tests and Measurement Error}
\label{app:real_slopes}

Table~\ref{tab:real_regression} regresses the indirect effect across states on the shift; in every variant, the slope is negative with an interval excluding zero. The slopes are flatter than predicted because noise in the estimated shift biases a least-squares slope towards zero, by a factor equal to the reliability of the regressor. Estimated from the two halves of each state, whose shift estimates have independent
   noise, the reliability is $\widehat{\mathrm{Cov}}(\Delta\hat\alpha_X^{e,\mathrm{mech}},
   \Delta\hat\alpha_X^{e,\mathrm{eval}})/\widehat{\mathrm{Var}}(\Delta\hat\alpha_X^{e,\mathrm{mech}})=0.725$,
   so the corrected slope is $-0.081/0.725=-0.112$ (notebook cell R3.2).

\begin{table}[t]
\centering
\caption{Cross-State Regression of the Indirect Effect on the Mechanism Shift. With 95\% intervals, the slope predicted by Theorem~\ref{thm:fic}(ii), and the classical attenuation correction (reliability $0.86$); the split-half correction used in the text gives $-0.112$ for Resid (all targets).}
\label{tab:real_regression}
\scriptsize
\setlength{\tabcolsep}{3.5pt}
\begin{tabular}{llrrrrrrr}
\toprule
Predictor & Variant & States & Slope & 95\% CI & Predicted & Intercept & 95\% CI & Corrected \\
\midrule
Resid & all targets          & 51 & -0.081 & $[-0.098,\,-0.064]$ & -0.119 & 0.0021 & $[-0.0009,\,0.0051]$ & -0.094 \\
      & excluding PR         & 50 & -0.060 & $[-0.080,\,-0.040]$ & -0.119 & 0.0012 & $[-0.0016,\,0.0039]$ & -0.077 \\
      & precision-weighted   & 51 & -0.077 & $[-0.093,\,-0.060]$ & -0.119 & 0.0025 & $[0.0004,\,0.0045]$  & -0.089 \\
      & $n_{\mathrm{eval}}\ge5\,000$ & 35 & -0.071 & $[-0.093,\,-0.049]$ & -0.119 & 0.0019 & $[-0.0008,\,0.0045]$ & -0.084 \\
\midrule
Resid$_\tau$ & all targets   & 51 & -0.034 & $[-0.041,\,-0.027]$ & -0.050 & 0.0009 & $[-0.0004,\,0.0021]$ & -0.039 \\
      & excluding PR         & 50 & -0.025 & $[-0.033,\,-0.017]$ & -0.050 & 0.0005 & $[-0.0007,\,0.0017]$ & -0.032 \\
      & precision-weighted   & 51 & -0.032 & $[-0.039,\,-0.025]$ & -0.050 & 0.0010 & $[0.0002,\,0.0019]$  & -0.037 \\
      & $n_{\mathrm{eval}}\ge5\,000$ & 35 & -0.030 & $[-0.039,\,-0.021]$ & -0.050 & 0.0008 & $[-0.0003,\,0.0019]$ & -0.035 \\
\bottomrule
\end{tabular}
\end{table}

\subsubsection{Guarantee Classification}
\label{app:real_guarantee}

A state is \emph{covered} if $|\Delta\hat\alpha_X^e|\le\delta$. A covered state
satisfies the guarantee by point estimate if $|x\textit{-IE}^e|\le\varepsilon$; it
is \emph{within tolerance at 95\%} if its 95\% interval lies inside
$[-\varepsilon,\varepsilon]$ (equivalent to two one-sided tests at level $2.5\%$
each) and a \emph{significant violation} if the interval lies entirely outside.
Table~\ref{tab:real_guarantee} adds a radius view, in which Resid is checked
against its own radius $r_\varepsilon=0.084$; Resid holds in 15 of the 23 states
covered there, again without a significant violation. No significant violation
occurs either when coverage additionally requires
$|\Delta\hat\alpha_X^e|+1.96\,\mathrm{SE}\le\delta$. The intervals are pointwise,
treat the California coefficients as fixed, and ignore the ACS survey design, so
they may be slightly too narrow.

\begin{table}[t]
\centering
\caption{Guarantee Classification for $\varepsilon=0.01$. Budget view: both
predictors against $\delta=0.2$. Radius view: Resid against its own radius.}
\label{tab:real_guarantee}
\small
\begin{tabular}{llrrrrrr}
\toprule
View & Predictor & $\delta$ & Covered & Holds & Within at 95\% & Inconclusive & Sig.\ viol. \\
\midrule
budget & Resid        & 0.200 & 43 & 30 & 7  & 36 & 0 \\
budget & Resid$_\tau$ & 0.200 & 43 & 43 & 31 & 12 & 0 \\
radius & Resid        & 0.084 & 23 & 15 & 5  & 18 & 0 \\
\bottomrule
\end{tabular}
\end{table}

\paragraph{Sensitivity to $(\varepsilon,\delta)$}
Table~\ref{tab:real_sensitivity} repeats the classification over a grid of
tolerances and budgets, with Resid$_\tau$ recomputed for each $\tau=\varepsilon/\delta$.
No configuration produces a significant violation. For $\varepsilon\ge0.025$,
already the least-squares coefficient satisfies the requirement
($\tau\ge|\hat\beta_{W^*}|$), so Resid and Resid$_\tau$ coincide and hold in every
covered state. At $(\varepsilon,\delta)=(0.01,0.1)$, the clipping is mild
($\tau=0.10$ vs.\ $0.12$), and Resid$_\tau$ misses the tolerance by point estimate
in 8 of 33 states, all within noise. The main-text configuration is thus the case
in which the requirement binds.

\begin{table}[t]
\centering
\caption{Guarantee Classification over $(\varepsilon,\delta)$; Resid$_\tau$ uses
$\tau=\varepsilon/\delta$.}
\label{tab:real_sensitivity}
\small
\begin{tabular}{rrrlrrrr}
\toprule
$\varepsilon$ & $\delta$ & $\tau$ & Predictor & Covered & Holds & Within at 95\% & Sig.\ viol. \\
\midrule
0.010 & 0.1 & 0.100 & Resid        & 33 & 24 & 6  & 0 \\
      &     &       & Resid$_\tau$ & 33 & 25 & 7  & 0 \\
0.010 & 0.2 & 0.050 & Resid        & 43 & 30 & 7  & 0 \\
      &     &       & Resid$_\tau$ & 43 & 43 & 31 & 0 \\
0.025 & 0.1 & 0.250 & both         & 33 & 33 & 24 & 0 \\
0.025 & 0.2 & 0.125 & both         & 43 & 43 & 32 & 0 \\
0.050 & 0.1 & 0.500 & both         & 33 & 33 & 33 & 0 \\
0.050 & 0.2 & 0.250 & both         & 43 & 43 & 43 & 0 \\
\bottomrule
\end{tabular}
\end{table}

\subsubsection{Linear Versus Nonparametric Contrast}
\label{app:real_linnp}

\begin{figure}[t]
    \centering
    \begin{subfigure}[t]{0.38\linewidth}
        \centering
        \includegraphics[width=\linewidth]{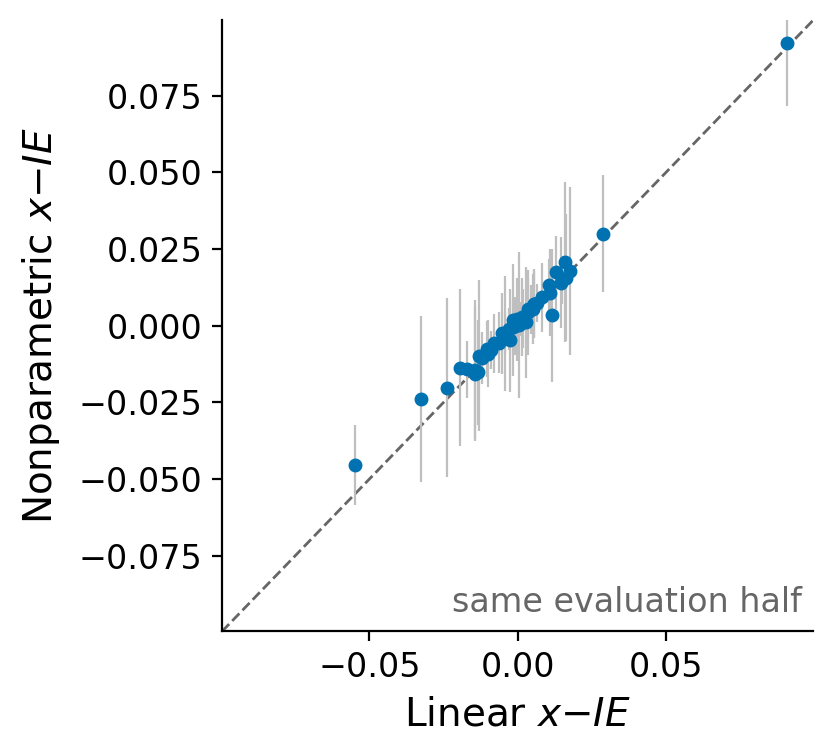}
        \caption{Linear vs.\ Nonparametric.}
        \label{fig:real_linnp}
    \end{subfigure}
    \hfill
    \begin{subfigure}[t]{0.6\linewidth}
        \centering
        \includegraphics[width=\linewidth]{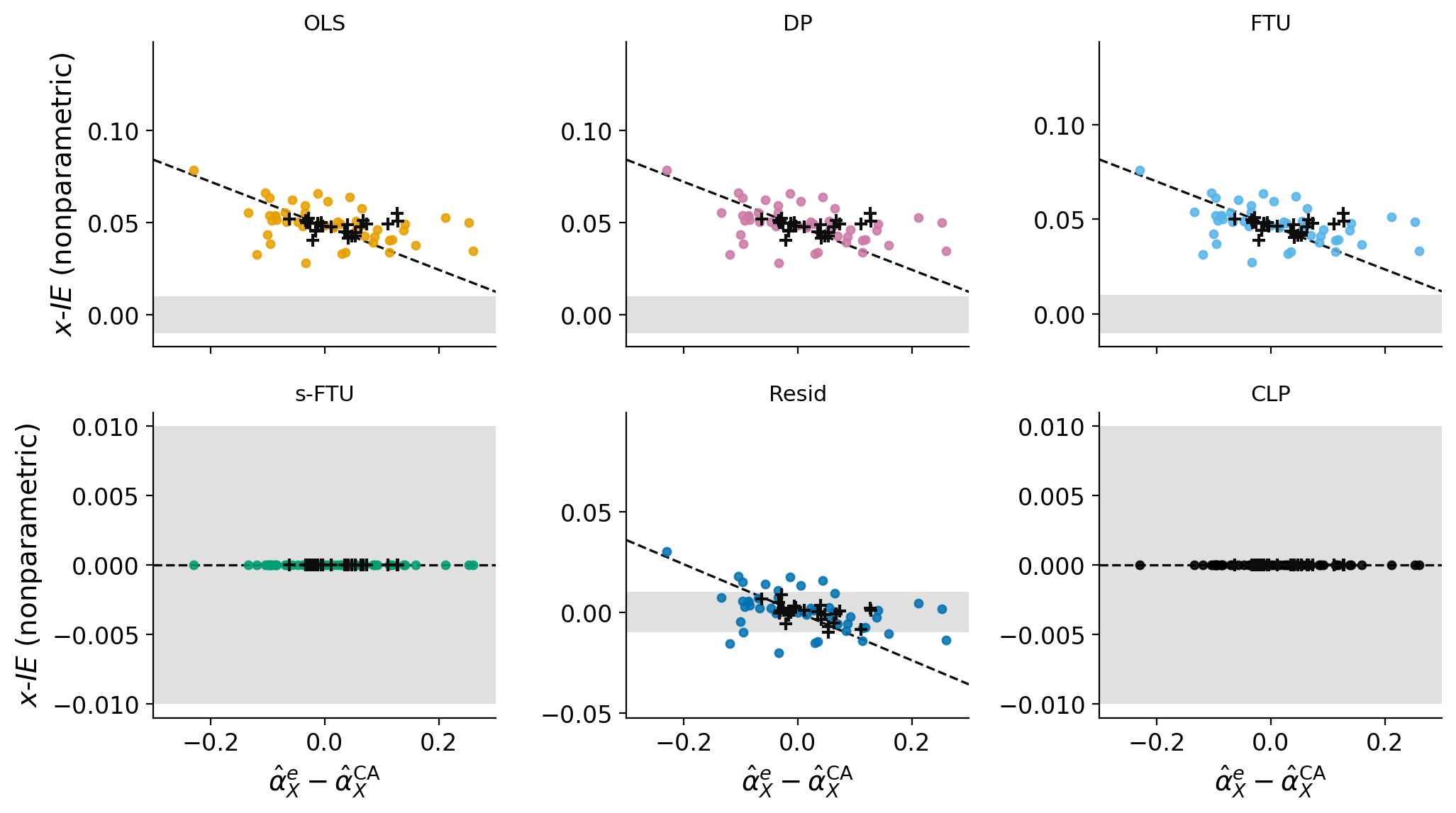}
        \caption{All Source Predictors.}  
        \label{fig:real_all_predictors}
    \end{subfigure}
    \caption{Additional Cross-State Results. (a) Indirect effect of Resid from the
    linear and the nonparametric contrast on the same evaluation half, with the
    identity line. (b) Indirect effect of all source predictors against the mechanism
    shift, with the lines predicted by Theorem~\ref{thm:fic}(ii).} 
    \label{fig:real_more}
\end{figure}

To separate estimation noise from misspecification of the linear mediator model,
we also compute the indirect effect of Resid with the linear $\hat\alpha_X^e$ on the
same evaluation half. Both versions correlate at $0.991$ across states
(Figure~\ref{fig:real_linnp}); the nonparametric one is larger by $0.0015$ on
average (95\% CI $[0.0008,0.0022]$). This misspecification is detectable but small,
about $15\%$ of $\varepsilon$, and explains the small positive intercepts in
Table~\ref{tab:real_regression}.

\paragraph{All Predictors}
Figure~\ref{fig:real_all_predictors} shows the indirect effect of all six source
predictors across states. OLS, DP, and FTU carry a positive indirect effect in every state (median $0.05$), and s-FTU and CLP are invariant.

\subsection{Re-Residualization in the Target}
\label{app:retarget}

If unlabeled data $(X,Z,W)$ from a target environment are available, the mediator
mechanism can be re-estimated there: the \emph{retargeted} predictor keeps the
source coefficients and replaces $W-\hat\alpha_X^{\mathrm{src}}X$ by
$W-\hat\alpha_X^{\mathrm{tgt}}X$, without needing target labels. We compare it with
the source predictors s-FTU, Resid, and Resid$_\tau$.

\begin{figure}[!t]
    \centering
    \begin{subfigure}[t]{0.75\linewidth}
        \centering
        \includegraphics[width=\linewidth]{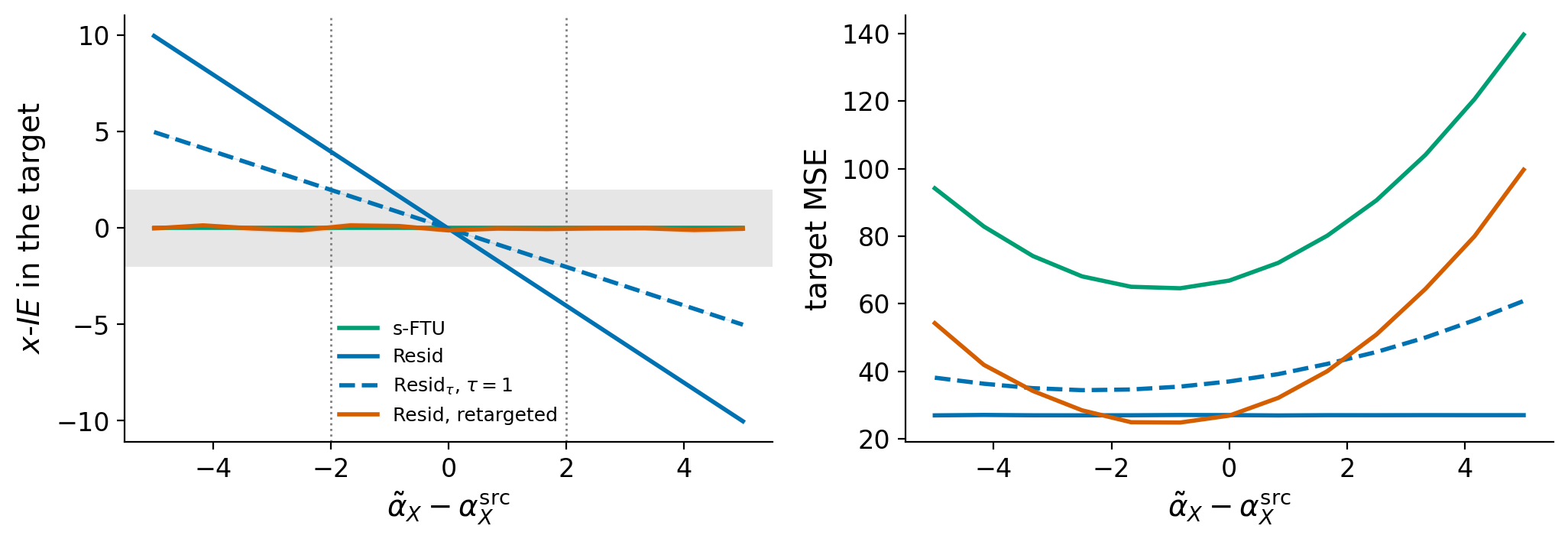}
        \caption{Indirect Effect (Left) and Target MSE (Right) under $\alpha_X$-Shifts.} 
        \label{fig:retarget_syn}
    \end{subfigure}\\[4pt]
    \begin{subfigure}[t]{0.75\linewidth}
        \centering
        \includegraphics[width=\linewidth]{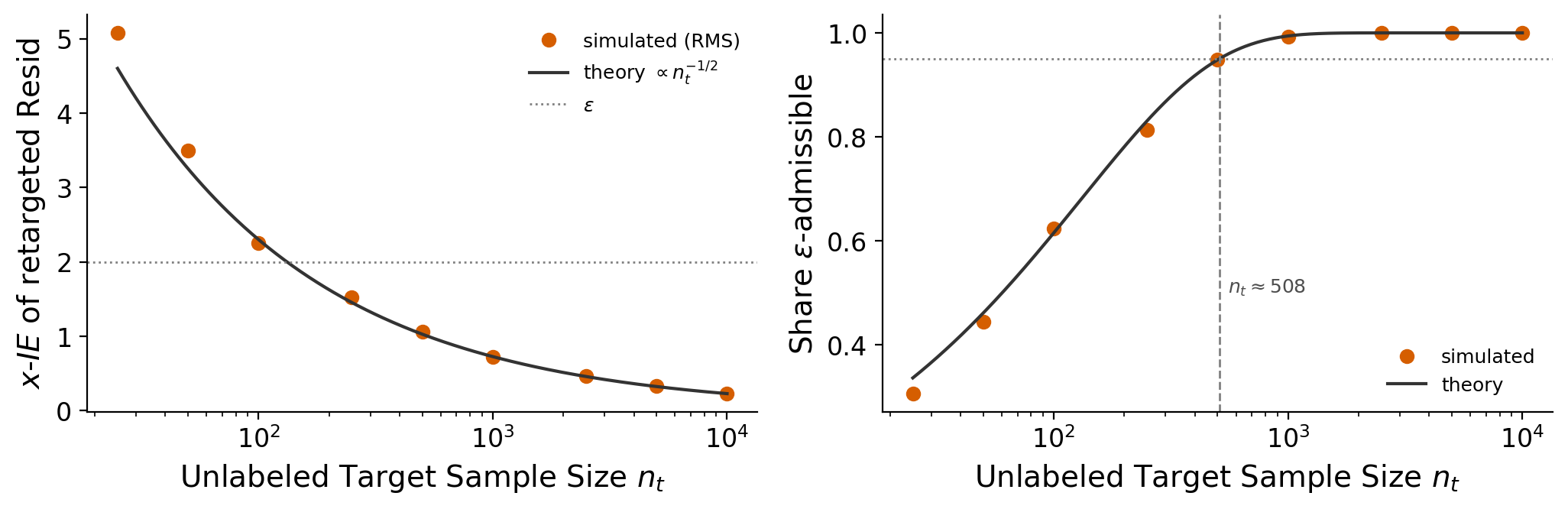}
        \caption{RMS Indirect Effect (Left) and Share of $\varepsilon$-Admissible Retargeted Predictors (Right) against the Unlabeled Sample Size.}   
        \label{fig:retarget_n}
    \end{subfigure}
    \caption{Re-Residualization in the Synthetic Setting (25 Seeds;
    $\varepsilon=\delta=2$).}  
    \label{fig:retarget}
\end{figure}

\paragraph{Fairness}
The retargeted indirect effect,
$-\hat\beta_{W^*}(\tilde\alpha_X-\hat\alpha_X^{\mathrm{tgt}})$, is pure estimation
error for every shift, so no invariance radius applies. On synthetic data with
$5\,000$ unlabeled target units, it averages $0.27$ in absolute value and never
exceeds $1.13<\varepsilon=2$ across shifts within $\pm5$
(Figure~\ref{fig:retarget_syn}, left).

\paragraph{Accuracy}
Retargeting is not uniformly more accurate (Figure~\ref{fig:retarget_syn}, right).
Relative to Resid, its prediction differs by $-\hat\beta_{W^*}\Delta X$ with
$\Delta=\hat\alpha_X^{\mathrm{tgt}}-\hat\alpha_X^{\mathrm{src}}$, so
\begin{equation*}
\mathrm{MSE}_{\mathrm{retarget}}
=\mathrm{MSE}_{\mathrm{Resid}}+\hat\beta_{W^*}^2\Delta^2\,\mathbb{E}[X^2]
+2\hat\beta_{W^*}\Delta\,\mathbb{E}[eX],
\end{equation*}
where $e=Y-\hat Y_{\mathrm{Resid}}$ is the target error of Resid. Resid stays accurate under shift only because
it passes the outcome variation transmitted through the shifted $X\rightarrow W$
mechanism into its predictions, which is exactly what makes it inadmissible; the
retargeted predictor forgoes this variation (the quadratic term). The cross term,
induced by the direct effect of $X$ that Resid omits, makes retargeting more
accurate than Resid for moderate negative shifts ($24.9$ vs.\ $26.9$ at
$\Delta=-1.67$) and less accurate for positive ones ($40.0$ vs.\ $27.0$ at
$\Delta=1.67$). Among admissible predictors, retargeting is more accurate than
Resid$_\tau$ within the budget ($24.9$ vs.\ $34.6$ and $40.0$ vs.\ $42.2$ at
$\Delta=\mp1.67$) and much more accurate than s-FTU ($65.0$ and $80.2$); beyond the
budget, Resid$_\tau$ is more accurate only where it is no longer
$\varepsilon$-admissible ($45.7$ vs.\ $50.9$ at $\Delta=2.5$).

\paragraph{Required Sample Size}
With $\hat\alpha_X^{\mathrm{tgt}}$ estimated by OLS from $n_t$ unlabeled units, the
retargeted indirect effect is approximately normal with standard deviation
$|\hat\beta_{W^*}|\,\sigma_W/\sqrt{n_t\,v_{X\cdot Z}}$, where $\sigma_W$ is the residual
standard deviation of the mediator and
$v_{X\cdot Z}=\mathrm{Var}(X)-\mathrm{Cov}(X,Z)^2/\mathrm{Var}(Z)$ is the residual
variance of $X$ after linear projection on $Z$. It is therefore
$\varepsilon$-admissible with probability of approximately $95\%$ once
\begin{equation*}
n_t \;\ge\; \frac{(1.96\,|\hat\beta_{W^*}|\,\sigma_W/\varepsilon)^2}{v_{X\cdot Z}} .
\end{equation*}
In the synthetic setting, $v_{X\cdot Z}=0.076$, so the requirement is $n_t\ge508$.  The simulation matches (Figure~\ref{fig:retarget_n}): the share of
$\varepsilon$-admissible retargeted predictors is $0.81$ at $n_t=250$ and $0.95$ at
$n_t=500$ (theory $0.83$ and $0.95$).

\paragraph{Real Data}
In the census data, the retargeted predictor uses each state's linear
$\hat\alpha_X^e$ from the mechanism half. To avoid a spurious slope from noise
shared with that half, Figure~\ref{fig:retarget_real} uses the full-sample shift,
estimated on both halves, on which 45 states are covered. On this axis, the slope
of the indirect effect is $-0.105$ for Resid and $-0.044$ for Resid$_\tau$, but only
$0.024$ (95\% CI $[0.002,0.045]$) for the retargeted predictor, of which $0.006$
($[0.002,0.010]$) reflects the linear approximation of the nonparametric contrast
(Appendix~\ref{app:real_linnp}) and $0.017$ ($[-0.004,0.038]$) is consistent with
estimation noise. Table~\ref{tab:retarget_real} shows that the retargeted indirect effect is centered
at zero and its MSE only $0.0005$ above that of Resid, but its 95\% interval lies
inside $\pm\varepsilon$ in only one covered state. The data requirement explains
the wide intervals: with $|\hat\beta_{W^*}|=0.119$ and $\varepsilon=0.01$, the
per-state requirement has a median of $15\,755$ unlabeled records, which only 30 of
the 51 states reach. With their full samples, the probability of
$\varepsilon$-admissibility is $0.98$ for the median state but only $0.66$ to
$0.86$ for the ten smallest. With 45 states each tested at level $2.5\%$, about one significant violation is expected by chance even if the guarantee holds everywhere, so the single violation (Connecticut) is consistent with chance.
\begin{table}[t!]
\centering
\caption{Re-Residualization for the Census Data: indirect effect across the 45
states covered on the full-sample shift ($\varepsilon=0.01$, $\delta=0.2$) and
target MSE relative to Resid; means with 95\% intervals across states.}
\label{tab:retarget_real}
\scriptsize
\setlength{\tabcolsep}{4pt}
\begin{tabular}{lrrrrrrr}
\toprule
Predictor & \begin{tabular}[b]{@{}c@{}}Mean\\$x$-IE\end{tabular} & 95\% CI & \begin{tabular}[b]{@{}c@{}}Within\\$\pm\varepsilon$\end{tabular} & \begin{tabular}[b]{@{}c@{}}Within\\at 95\%\end{tabular} & \begin{tabular}[b]{@{}c@{}}Sig.\\viol.\end{tabular} & \begin{tabular}[b]{@{}c@{}}MSE\\$-$ Resid\end{tabular} & 95\% CI \\
\midrule
s-FTU             & 0.0000 & --                    & 45 & 45 & 0 & 0.130  & $[0.121,\,0.139]$ \\
Resid             & 0.0006 & $[-0.0021,\,0.0033]$  & 32 & 7  & 0 & 0      & -- \\
Resid$_\tau$      & 0.0003 & $[-0.0009,\,0.0014]$  & 45 & 33 & 0 & 0.050  & $[0.045,\,0.055]$ \\
Resid, retargeted & 0.0019 & $[-0.0017,\,0.0056]$  & 31 & 1  & 1 & 0.0005 & $[0.0001,\,0.0008]$ \\
\bottomrule
\end{tabular}
\end{table}
\begin{center}
    \captionsetup{type=figure}
    \begin{subfigure}[t]{0.75\linewidth}
        \centering
        \includegraphics[width=\linewidth]{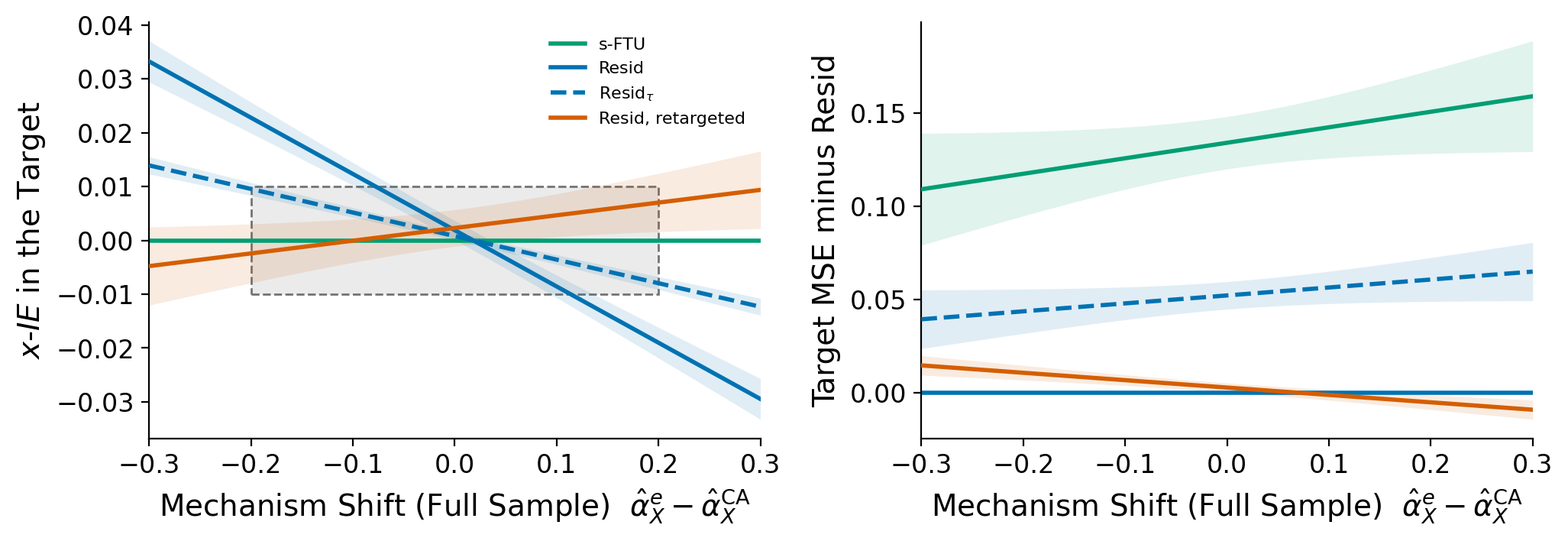}
        \caption{Indirect Effect (Left) and Target MSE Relative to Resid (Right) against
        the Full-Sample Shift.} 
    \end{subfigure}\\[4pt]
    \begin{subfigure}[t]{0.75\linewidth}
        \centering
        \includegraphics[width=\linewidth]{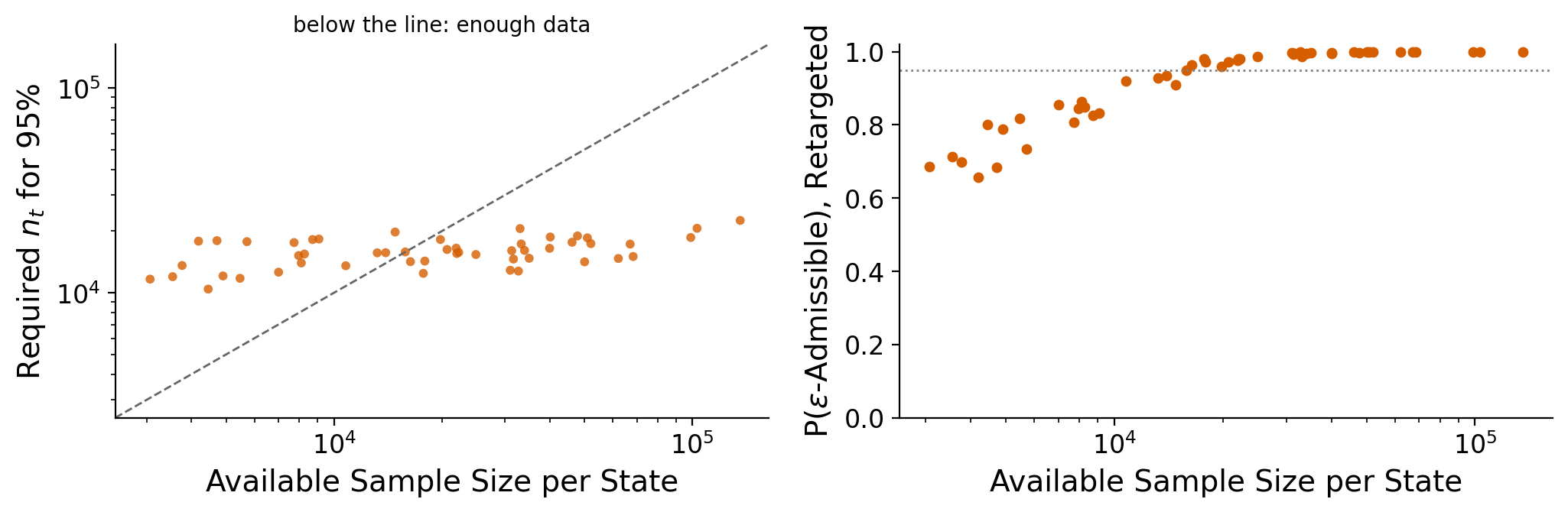}
        \caption{Required against Available Unlabeled Sample Size per State (Left) and
        Probability of $\varepsilon$-Admissibility (Right).}  
    \end{subfigure}
    \caption{Re-Residualization for the Census Data ($\varepsilon=0.01$,
    $\delta=0.2$).}
    \label{fig:retarget_real}
\end{center}
\paragraph{When to Prefer Which}
The two approaches serve different deployment models. A source predictor with a
clipped mediator coefficient (Proposition~\ref{prop:frontier}) needs no target data
and yields one model with a guarantee for all shifts up to $\delta$.
Re-residualization needs enough unlabeled data from every target and yields one
predictor per environment, but restores admissibility under arbitrary shifts up to
estimation error. In both cases, admissibility limits the use of outcome variation transmitted through the shifted $X\rightarrow W$ mechanism, so the invariance-accuracy trade-off is inherent to the problem rather than to deploying the predictor unchanged.

\subsection{Robustness to SFM Violations}
\label{app:robustness}

Our theoretical results are statements about the population SCM. Unmeasured confounding and selection matter only when applying them to data, and we analyze both here.

\paragraph{Where the assumptions enter.}
Under the SFM, the $x$-specific effects are identified through the independence restrictions that simplify $P(y_{x_1,w,z}\mid x_0, w_{x_0,z}, z)$ and $P(w_{x,z}\mid x_0, z)$. Any confounding involving $Y$ invalidates the first simplification, and any confounding of $W$ with $X$ or $Z$ the second. Under selection, the required conditional means are recoverable from the selected sample if the selection node $S$ is independent of the target variable given its conditioning set \citep[Thm.~1]{Bareinboim_Tian_Pearl_2014}.

\paragraph{Effects of the outcome.}
Under such violations, the $x$-specific effects of $Y$ are in general not identifiable, and the identification formulas yield biased estimates. The total variation is an observational quantity and remains unaffected. The biases of its components cancel in the decomposition, but the attribution of the disparity to individual paths is distorted. The same holds for selection on $W$ or $Y$, and on $Z$ (for the indirect effect only with nonlinear $g$). Selection on $X$ alone leaves all effects unchanged.

\paragraph{Effects of the predictor.}
The predictor $\hat Y$ is a deterministic function of its inputs and has no exogenous term. Its direct effect is therefore $\hat\beta_X$ under arbitrary confounding and selection, and its true indirect effect remains $-\hat\beta_{W'}(a\bar\alpha_X + b)$. What can be biased is the estimate of $\bar\alpha_X$ used to construct the residualized mediator. Confounding into $W$ biases it by
\begin{equation*}
\eta_W = \mathbb{E}\big[\mathbb{E}[U_W\mid x_1,Z]-\mathbb{E}[U_W\mid x_0,Z]\,\big|\,x_0\big],
\end{equation*}
which vanishes whenever $\mathbb{E}[U_W\mid X,Z]=\mathbb{E}[U_W\mid Z]$. Confounding between $Z$ and $W$ violates this only if $X$ and $Z$ are dependent, since $Z$ then acts as a collider. Selection on $W$, on $Y$ (via $W\to Y\to S$), or on $Z$ with nonlinear $g$ biases it by $\eta_S$, the difference between the gap in the selected and in the full population. In either case, a predictor residualized with the biased estimate has the population indirect effect $\hat\beta_{W^*}\eta$, with $\eta\in\{\eta_W,\eta_S\}$. s-FTU is unaffected by both.

\paragraph{Implications for the theory.}
Theorems~\ref{thm:characterization} and~\ref{thm:fic}, Proposition~\ref{prop:frontier}, and Corollary~\ref{cor:radius} hold as population statements. A predictor residualized with $\bar\alpha_X+\eta$ is admissible exactly in environments whose gap equals $\bar\alpha_X+\eta$, so its invariance class is shifted by $\eta$. Relative to the full source population, Corollary~\ref{cor:radius} becomes a tolerance, and the guarantee holds if and only if $|\eta|\le\varepsilon/|\hat\beta_{W^*}|$. On the frontier, the worst case over shifts within $\delta$ becomes $|\hat\beta_{W^*}|(\delta+|\eta|)$, so with a bound $|\eta|\le\bar\eta$ the clipping threshold tightens from $\varepsilon/\delta$ to $\varepsilon/(\delta+\bar\eta)$, and bias acts as an enlarged shift budget. If $\eta$ cannot be bounded, only s-FTU gives a guarantee. The one exception is Corollary~\ref{cor:lagrange_admissibility}, since the CLP penalty targets the spurious effect of $Y$, which confounding into $Y$ biases.
\begin{table}[t]
    \centering
    \begin{tabular}{lrccc}
        \toprule
        & & \multicolumn{3}{c}{Estimator} \\
        \cmidrule(lr){3-5}
        Sample & Records & Raw & OLS & Nonparametric \\
        \midrule
        \multicolumn{5}{l}{\emph{Age $>16$}} \\
        All adults (gap)    & 306{,}259 & $0.01$ & $0.00$ & $0.02$ \\
        Hours filter only   & 196{,}060 & $-0.41$ $(0.010)$ & $-0.39$ $(0.010)$ & $-0.43$ $(0.011)$ \\
        Income filter only  & 264{,}648 & $-0.10$ $(0.006)$ & $-0.11$ $(0.006)$ & $-0.12$ $(0.006)$ \\
        Both (ACSIncome)    & 195{,}733 & $-0.41$ $(0.011)$ & $-0.39$ $(0.011)$ & $-0.43$ $(0.012)$ \\
        \midrule
        \multicolumn{5}{l}{\emph{Age $\geq 25$}} \\
        All adults (gap)    & 266{,}618 & $0.07$ & $0.04$ & $0.06$ \\
        Hours filter only   & 170{,}935 & $-0.48$ $(0.011)$ & $-0.44$ $(0.011)$ & $-0.47$ $(0.012)$ \\
        Income filter only  & 237{,}844 & $-0.13$ $(0.007)$ & $-0.14$ $(0.007)$ & $-0.13$ $(0.007)$ \\
        Both (ACSIncome)    & 170{,}683 & $-0.48$ $(0.012)$ & $-0.44$ $(0.011)$ & $-0.47$ $(0.012)$ \\
        \bottomrule
    \end{tabular}
    \caption{Effect of the ACSIncome Filters on the Estimated Sex Gap in Schooling (California, Men $-$ Women, Years). The rows for all adults report the gap. The filter rows report the bias $\eta_S$ (selected minus all-adult gap) with bootstrap SEs in parentheses. The tolerance $\varepsilon/|\hat\beta_{W^*}|$ is $0.084$ years.}
    \label{tab:selection}
\end{table}
\paragraph{Census study, confounding.}
Confounding between education and income, e.g., through ability or occupation, leaves the estimated gap and hence the guarantees unaffected, since the estimate does not involve income. Since sex is assigned at birth, a dependence between sex and education beyond age can only arise through selection. Confounding between age and education, e.g., through region or immigration cohorts, is plausible, and FCI cannot rule it out without background knowledge. It biases the estimate only if sex and age are dependent, and FCI finds no $X$--$Z$ edge. The age-adjusted and raw sex gaps also nearly coincide ($-0.385$ vs.\ $-0.39$), which is consistent with this but only weakly informative given the small age coefficient ($0.0071$). Any remaining bias would have to exceed $\varepsilon/|\hat\beta_{W^*}|=0.084$ years, about $22\%$ of the gap, to break the guarantee at $\varepsilon=0.01$.

\paragraph{Census study, selection.}
ACSIncome keeps persons older than 16 who work at least one hour per week and earn at least \$100 per year. Passing these filters plausibly depends on both sex and education, e.g., through employment, which would violate $S\perp W\mid X,Z$. Among working adults, women have about $0.4$ more years of schooling than men, whereas among all adults aged 17 and over the gap is essentially zero, so the filters create almost the entire gap (Table~\ref{tab:selection}). The hours filter alone reproduces the bias ($\eta_S$ between $-0.39$ and $-0.43$) and selects nearly the same records as both filters together ($196{,}060$ vs.\ $195{,}733$). The income filter alone yields a much smaller bias ($-0.10$ to $-0.12$), because it removes almost only persons without work, who are already removed by the hours filter. Restricting to persons aged 25 and over, most of whom have completed their education, gives a slightly larger bias ($-0.44$ to $-0.48$). A likely explanation is that less-educated women are less often employed than less-educated men. For working adults, the population an income model is used for, the guarantees hold as reported. For all adults, $|\eta_S|$ is about five times the tolerance of $0.084$ years, and Theorem~\ref{thm:fic}(ii) predicts an indirect effect of $\hat\beta_{W^*}\eta_S\approx0.119\cdot(-0.39)\approx-0.05$ instead of zero. Since sex, age, and education are recorded for all adults, the gap can be estimated there and the mediator re-residualized (Appendix~\ref{app:retarget}). As female employment differs across states, part of the cross-state shifts reflects selection, so our transfer results concern working adults in each state.

\end{document}